\documentclass[lettersize,journal]{IEEEtran}

\usepackage{amsmath,amsfonts}
\allowdisplaybreaks
\usepackage{algorithm}
\usepackage{array}
\usepackage[caption=false,font=normalsize,labelfont=sf,textfont=sf]{subfig}
\usepackage{textcomp}
\usepackage{stfloats}
\usepackage{url}
\usepackage{verbatim}
\usepackage{graphicx}
\usepackage{cite}

\usepackage{amssymb}
\usepackage{booktabs}    
\usepackage{float}
\usepackage{multirow,multicol}
\usepackage{enumerate}
\usepackage{amsthm,mathtools}
\usepackage{enumitem}
\usepackage{color}
\usepackage{algpseudocode}
\usepackage{tikz}
\usetikzlibrary{positioning}
\usepackage{xcolor}
\usepackage{dsfont}

\newtheorem{theorem}{Theorem}[section]
\newtheorem*{theorem*}{Theorem}

\newtheorem{proposition}[theorem]{Proposition}
\newtheorem{corollary}[theorem]{Corollary}

\theoremstyle{definition}

\newtheorem*{remark*}{Remark}

\begin{document}

\title{Kernel Dispersing Diffusion Sampling}
\author{Sunkyung Lee, Heejin Kim, Sooyeon Kim, and Weonyoung Joo$^*$ \\ 
        {\small Department of Statistics, Ewha Womans University} \\
        {\small Seoul, Republic of Korea} \\
        {\small \texttt{\{sunkyunglee, kim.heejin, kim.sooyeon, weonyoungjoo\}@ewha.ac.kr}} \\   
}

\maketitle

\begin{abstract}
Deep generative models have achieved significant success in sample generation. 
In particular, diffusion models learn the Stein score of the perturbed data distribution at each noise level through denoising score matching and use the learned scores to generate high-quality samples. 
While diffusion models are known for their ability to generate diverse samples, independent sampling may yield incomplete coverage of the target modes under a limited sampling budget. 
This limitation motivates the use of particle-based density estimation, which aims to approximate the target density with a finite set of dispersed particles that evolve under a kernelized approximation of a probability flow. 
We propose Kernel Dispersing Diffusion Sampling (KDDS), which integrates particle-based density approximation into diffusion sampling through a time-dependent Wasserstein gradient flow formulation.
By approximating the probability flow direction in a reproducing kernel Hilbert space, the proposed KDDS derives kernel-based particle interactions to improve sample-efficient diversity.
By combining the advantages of both approaches, the proposed method can generate diverse high-fidelity samples under limited sampling budgets. 
Experiments on synthetic examples demonstrate that the kernel-dispersed samples efficiently represent the target distributions. 
Furthermore, unconditional and conditional image generation experiments validate the efficacy of the proposed method in practical image generation settings.
\end{abstract}


\section{Introduction}\label{sec:intro}

\IEEEPARstart{T}{he} advancement of deep generative models has led to a significant breakthrough in the field of generative artificial intelligence, merging generative modeling with deep neural networks. 
Traditionally, variational autoencoders (VAEs) \cite{kingma2014auto} have served as the foundation for probabilistic modeling by learning efficient latent representations. 
However, they often produce blurry outputs due to the limitations of their approximate inference; consequently, extensions of the VAE framework have explored more structured latent spaces \cite{joo2020dirichlet} and hierarchical inference architectures \cite{sonderby2016ladder}.
As another line of work, generative adversarial networks (GANs) \cite{goodfellow2014generative} introduced adversarial training and achieved state-of-the-art performance in generating realistic high-fidelity samples. 
Nevertheless, they suffer from the mode collapse problem, where the model fails to generate a diverse range of samples \cite{chen2016infogan}. 
Hence, despite their individual successes, each of these models has inherent limitations that have motivated the exploration of alternative generative approaches.

Compared to previous deep generative models, diffusion models have emerged as a promising alternative, addressing the limitations inherent in the previous models, such as VAEs or GANs. 
Diffusion models are based on a stochastic process in which data are progressively corrupted by noise, and the model learns to reverse this process.
To learn the reverse dynamics, the model can be trained through denoising score matching to estimate the Stein score of the perturbed data distribution at each noise level.
Sample generation then begins with random noise, which is iteratively denoised using the learned reverse process.
As a result, diffusion models have demonstrated state-of-the-art performance in generating diverse and high-quality samples, and have become dominant approaches in generative artificial intelligence, overcoming the disadvantages of VAEs and GANs.

Although diffusion models address some of the limitations of VAEs and GANs, questions remain about their sampling efficiency and sample diversity.
Despite the ability of diffusion models to generate diverse high-quality samples, obtaining each sample typically requires multiple denoising steps.
This computational cost can limit the number of samples that can be generated under a fixed budget.
Therefore, when only a few samples can be generated, independent sampling may yield incomplete coverage of the modes of the learned distribution.

\begin{figure*}[t]
    \centering
    \newcommand{\trajw}{0.2\textwidth}
    \newcommand{\trajh}{0.14\textwidth}
    \newcommand{\figgap}{\hfill}
    \newcommand{\topgraphics}[1]{%
        \vtop{\hbox{\includegraphics[height=\trajh,keepaspectratio]{#1}}}%
    }
    \newcommand{\topsubfloat}[3]{%
        \vtop{\hbox{%
            \subfloat[#1]{%
                \includegraphics[width=\trajw,height=\trajh]{#2}%
                \label{#3}%
            }%
        }}%
    }
    \makebox[\textwidth][c]{%
        \topgraphics{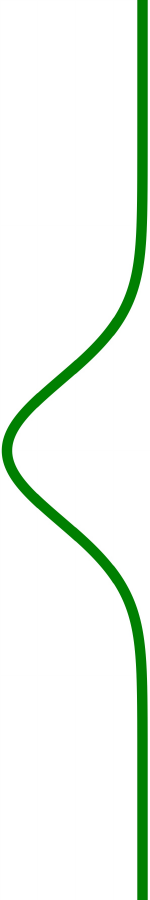}%
        \figgap
        \topsubfloat{SDE}
        {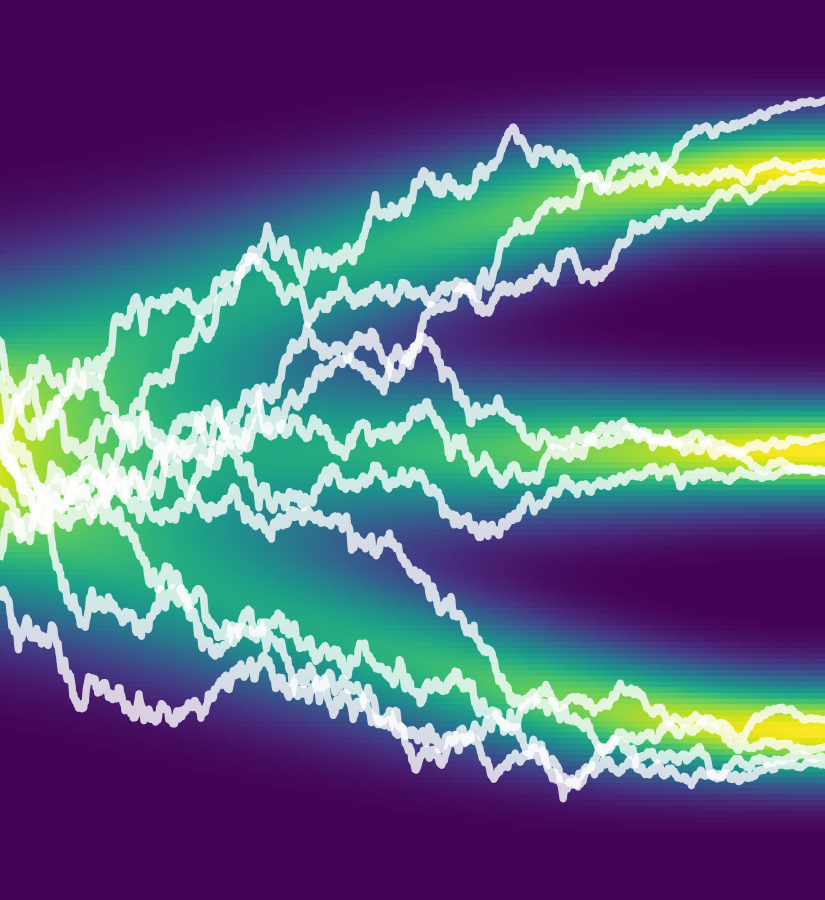}
        {fig:vp-sde}%
        \figgap
        \topsubfloat{ODE}
        {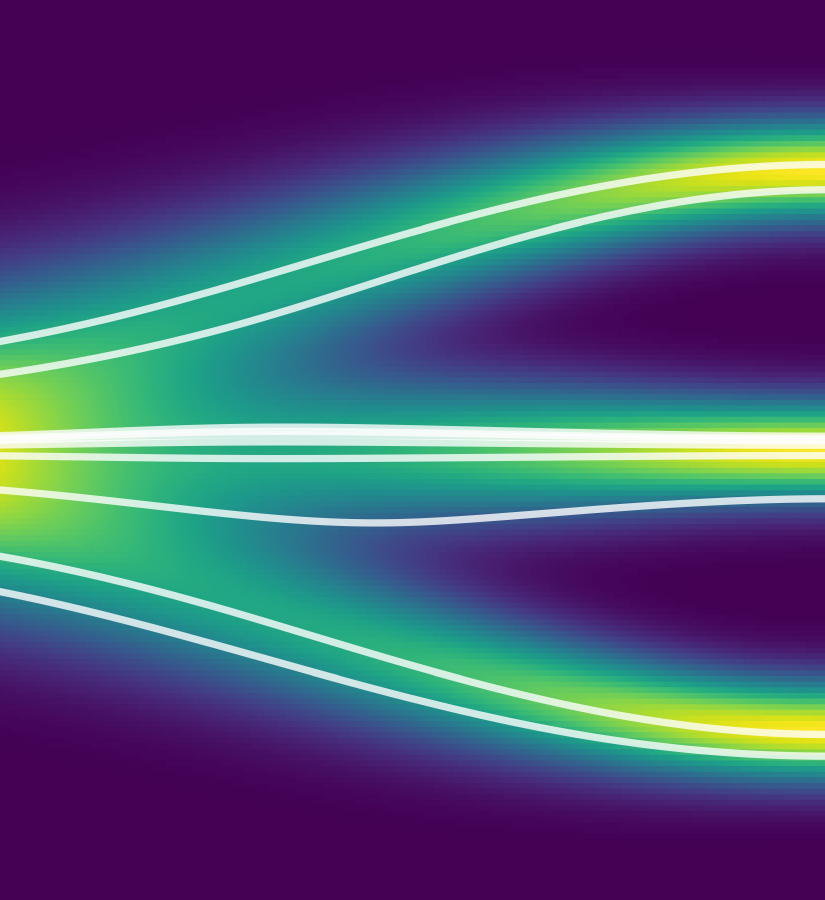}
        {fig:vp-ode}%
        \figgap
        \topsubfloat{PG}
        {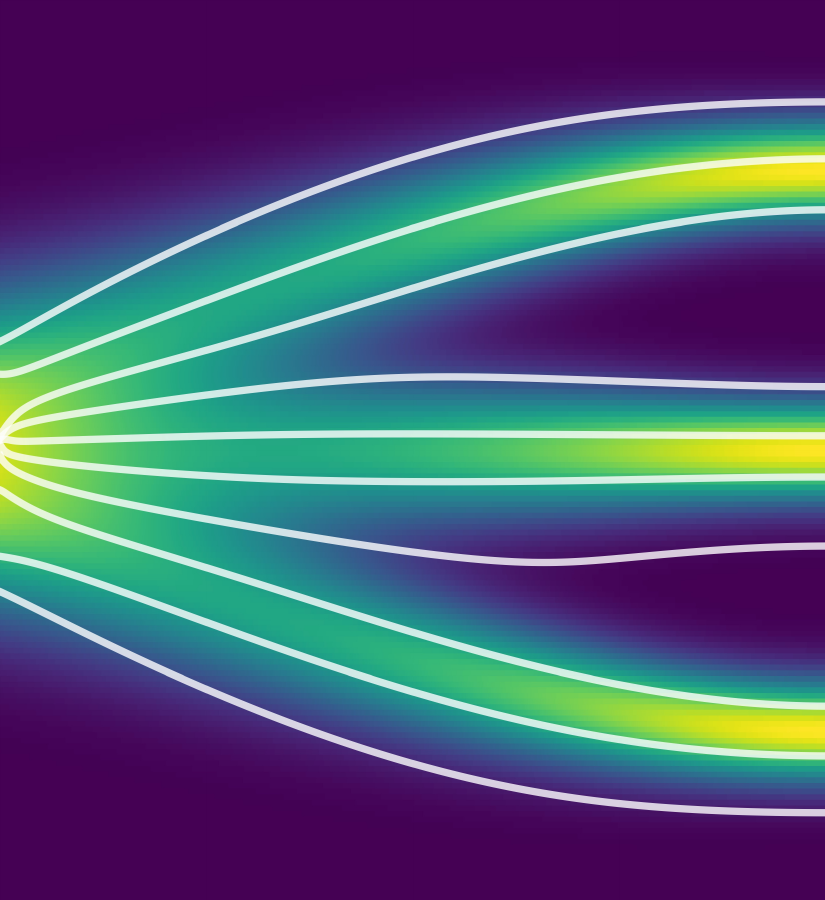}
        {fig:vp-pg}%
        \figgap
        \topsubfloat{DF}
        {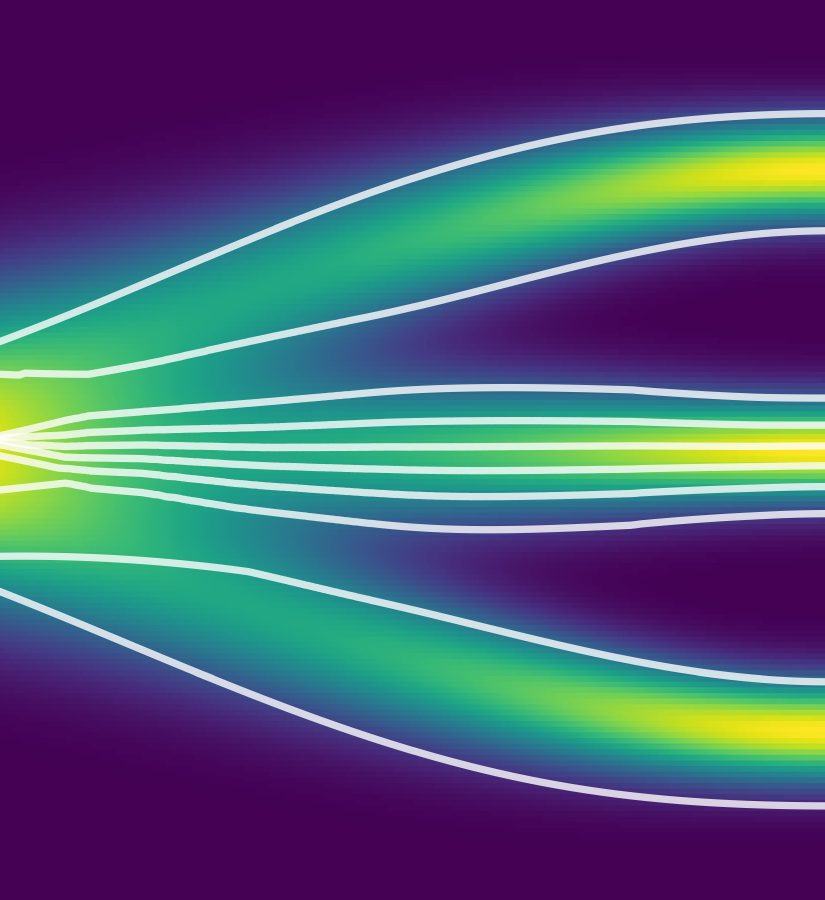}
        {fig:vp-df}%
        \figgap
        \topsubfloat{KD (Ours)}
        {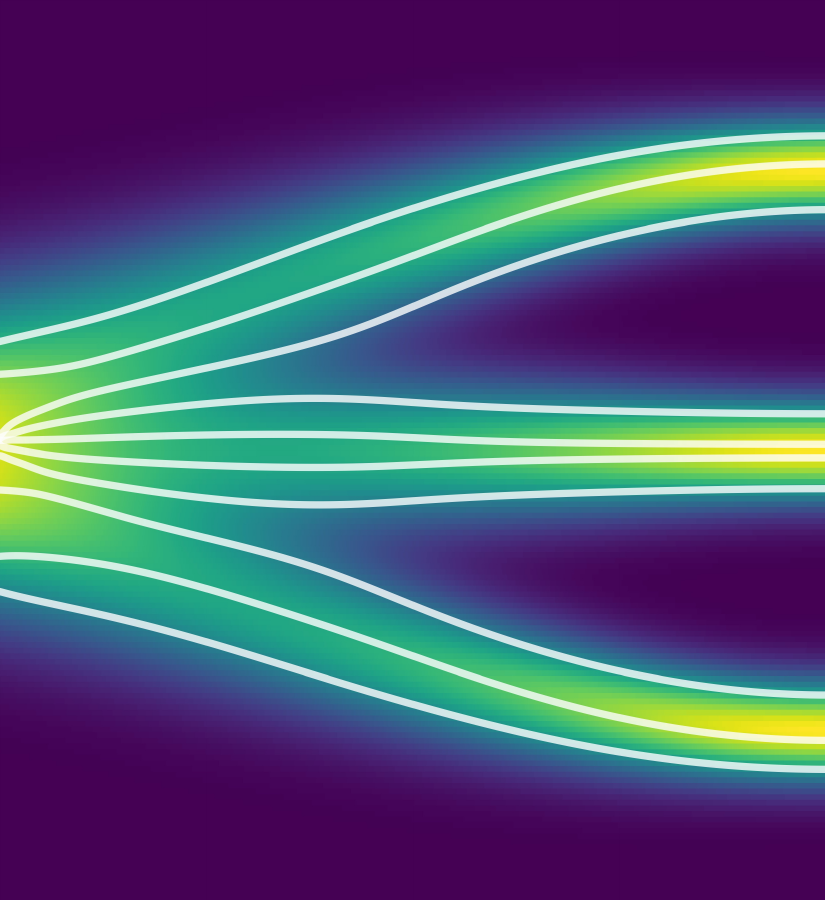}
        {fig:vp-kd}%
        \figgap
        \topgraphics{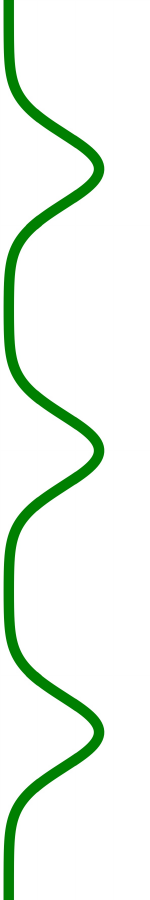}%
    }
    \caption{Sampling trajectories from an initial standard Gaussian distribution $\mathcal{N}(0,1)$ to a target tri-modal Gaussian mixture. From left to right, the figure shows trajectories generated by the reverse-time stochastic differential equation (SDE) sampler, the probability flow ordinary differential equation (ODE) sampler, the baseline methods (PG and DF), and the proposed method (KD).}
    \label{fig:vp-sampling-trajectories}
\end{figure*}

Several works have investigated the lack of \textit{sample-efficient diversity} in diffusion models by introducing interactions among jointly generated samples.
The authors of \cite{ICLR2024_612a7948} introduce a joint-particle diffusion framework in which a time-evolving potential induces interactions among samples to encourage diversity.
Building upon flow matching \cite{lipman2023flow}, the authors of \cite{morshed2025diverseflow} couple samples through a determinantal point process to improve mode coverage under a fixed sampling budget.
However, these approaches are limited in that they may fail to fully preserve the data distribution learned by the diffusion model during sample generation.
To illustrate the motivation for our work, Figure \ref{fig:vp-sampling-trajectories} compares these methods with independent sampling and our proposed sampler on a one-dimensional tri-modal Gaussian mixture target distribution, showing how the samples are distributed relative to the target modes.

To improve sample-efficient diversity in diffusion sampling, we leverage Stein variational gradient descent (SVGD) \cite{liu2016stein} from the literature on particle-based variational inference.
Specifically, SVGD provides an efficient way to approximate complex distributions by iteratively updating a set of particles (i.e., samples) via functional gradient descent in a vector-valued reproducing kernel Hilbert space (RKHS).
At each iteration, a kernel-smoothed score term guides the particles toward high-density regions of the target distribution, while a repulsive term encourages neighboring particles to spread apart.
The resulting particle set can thus represent different high-density regions of the target distribution.

In light of that, this paper proposes Kernel Dispersing Diffusion Sampling (KDDS), which incorporates SVGD particle interactions into the diffusion sampling process.
By jointly evolving a finite set of particles through kernel-based interactions, the proposed KDDS aims to improve sample-efficient diversity while retaining fidelity to the distribution learned by the diffusion model.
Unlike methods that introduce particle interactions through an explicit diversity objective, KDDS derives both the kernel-smoothed drift and the repulsive interaction from an RKHS approximation of the reverse-diffusion probability flow direction.
The main contributions of this work are summarized as follows.
\begin{itemize}[leftmargin=*]
    \item We derive a particle-based kernelized diffusion sampling formulation inspired by SVGD, introducing particle interactions into the reverse diffusion dynamics to encourage diversity among jointly generated samples. 
    \item We theoretically characterize the reverse-diffusion marginal evolution as a time-dependent Wasserstein gradient flow and derive an RKHS-restricted interacting-particle approximation of the corresponding probability flow velocity field.
    \item Experiments under limited sample budgets demonstrate that the proposed KDDS captures diverse modes while keeping samples close to the target modes in synthetic examples and produces diverse high-quality images in unconditional generation tasks. 
    \item Experiments on text-to-image generation validate that the proposed KDDS generates diverse images conditioned on the same text prompt while maintaining text-image alignment within limited sample budgets.
\end{itemize}

The remainder of this paper is organized as follows.
In Section \ref{sec:preliminary}, we briefly introduce score-based diffusion models and Stein variational gradient descent.
Section \ref{sec:wgf} provides a geometric interpretation of SVGD based on the Wasserstein gradient flow formulation of Langevin dynamics.
The proposed method, KDDS, is presented in Section \ref{sec:methodology} which includes the mathematical derivation of the update rule.
Experimental settings and results are presented in Section \ref{sec:experiments}.
Finally, Section \ref{sec:conclusion} concludes the paper.

\section{Preliminary}\label{sec:preliminary}

\subsection{Diffusion Model}\label{subsec:dm}

In this paper, we focus on the continuous-time formulation of score-based generative models in the work of \cite{Song2021}.
Diffusion models consist of two processes: the forward process and the reverse process. 
The continuous-time diffusion model defines the \textit{forward process} over forward-time $s$ evolving from $0$ to $T$ by the stochastic differential equation (SDE) 
\begin{equation}\label{eq:forward_sde}
    dx=f(x,s) ds + g(s) dW_s~,
\end{equation}
where $f(x,s)$ is the drift term of $x_s$, $W_s$ is the standard Wiener process, and $g(s)$ is a scalar diffusion coefficient of $x_s$.
During the forward process, the data is corrupted by Brownian noise, which gradually drives the distribution of $x_s$ towards isotropic Gaussian-like distribution at the terminal time $T$ \cite{ho2020denoising, song2019generative}.
Following from \cite{anderson1982reverse}, the corresponding reverse SDE from time $T$ to $0$ can be derived as 
\begin{equation}\label{eq:reverse_sde}
    dx = \big(f(x,s)-g(s)^2 \nabla\log p_s(x) \big)ds + g(s)d\bar{W}_s~,
\end{equation}
where $\bar{W}_s$ is the reverse-time Wiener process and $\nabla$ indicates differentiation with respect to $x$, i.e., $\nabla_x$.
Here, marginal probability density $p_s (x)$ evolves over time according to the forward SDE starting from true data distribution $p_{data} (x)$, and $\nabla\log p_s(x)$ denotes its Stein score function.

The \textit{reverse process} of a diffusion model generates probable samples by simulating the reverse-time SDE.
However, the Stein score function $\nabla\log p_s(x)$ is intractable since the true data density $p_{data} (x)$ is unknown.
Therefore, diffusion models introduce learnable time-conditional score networks $s_\theta (x,s)$ to approximate the unknown Stein score $\nabla\log p_s(x)$ during sampling.
The score network $s_\theta (x,s)$ is trained by minimizing the score matching loss
\begin{equation}
    \mathcal{L}(\theta)=\mathbb{E}_{s,x_0,x_s\mid x_0}\Big[\lambda_{\mathrm{SM}}(s)\big\|s_\theta(x,s)-\nabla_{x_s}\log p_{s|0}(x_s | x_0)\big\|_2^2 \Big] ~,
\end{equation}
where $\lambda_{\mathrm{SM}}(s) >0$ is a time-dependent weight, typically chosen as $\lambda_{\mathrm{SM}}(s) \propto 1/\mathbb{E}[\Vert \nabla_{x(s)}\log{p_{s|0}(x(s)|x(0))}\Vert^2_2]$.
Moreover, the authors of \cite{Song2021} showed that there exists a corresponding ordinary differential equation (ODE), referred to as the \textit{probability flow ODE},
\begin{equation}\label{eq:pf_ode}
    dx = \big(f(x,s)-\frac{1}{2}g(s)^2 \nabla\log p_s(x) \big)ds ~,
\end{equation}
which shares the same marginal probability densities $ \{ p_s \}_{s=0}^T$ as the reverse-time SDE in Equation \eqref{eq:reverse_sde}.
Given the learned score network $s_\theta(x,s)$, sample generation is initiated by independently sampling noise samples from the Gaussian prior at time $T$.
These initial noise samples are then progressively denoised from time $T$ to $0$ by numerically integrating the reverse-time SDE using stochastic solvers, such as Euler-Maruyama or stochastic Runge-Kutta, or the probability flow ODE using ODE solvers.

\subsection{Stein Variational Gradient Descent}\label{subsec:svgd}

From the perspective of variational inference, which aims to approximate target distribution $q(x)$, particle-based variational inference methods employ a set of finite non-i.i.d particles, i.e., samples.
One of the most popular methods is Stein variational gradient descent (SVGD) \cite{liu2016stein} which iteratively optimizes the representative particles of the target density.
In particular, SVGD first obtains an optimal direction that maximally decreases the Kullback-Leibler (KL) divergence $\text{KL}(\mu||q)$ by restricting the update direction to a reproducing kernel Hilbert space (RKHS).
Next, the evolution of the density $\mu$ is approximated via particles $\{x^i\}_{i=1}^N$ with empirical measure $\hat{q} = \frac{1}{N} \sum_{i=1}^N \delta_{x^i}$, where $\delta_{x^i}$ denotes the Dirac measure at $x^i$. 
The theoretical analysis of SVGD from the perspective of the probability measure is further discussed in Section \ref{sec:wgf}.

During the optimization, the SVGD algorithm applies an infinitesimal transport map $\mathcal{T}(x)=x+h\phi(x)$, which pushes forward the current set of particles along the direction constrained by the RKHS. 
At the $l^{\text{th}}$ iteration with the estimated empirical measure $\hat{q}_l$ represented by particles $\{x_l^i\}_{i=1}^N$, the particle update rule of SVGD is given by the following.
\begin{equation}
\begin{aligned}\label{eq:svgd} 
    \hspace{-1.em} x_{l+1}^i & = x_l^i + h_l \hat{\phi}_l^* (x_l^i) \quad \text{where} \\
    \hat{\phi}_l^* (x) & = \frac{1}{N} \sum_{j=1}^N [k(x_l^j,x) \nabla_{x_l^j} \log q(x_l^j) + \nabla_{x_l^j} k(x_l^j,x)] ~. 
\end{aligned} 
\end{equation}

The SVGD update rule in Equation \eqref{eq:svgd} consists of two components: (1) a smoothed gradient term $k(x_l^j,x) \nabla_{x_l^j} \log q(x_l^j)$, which incorporates the Stein scores of other particles; and (2) a repulsive force term $\nabla_{x_l^j} k(x_l^j,x)$, which encourages particle diversity through kernel-based dispersion.
In practice, a commonly used kernel is the radial basis function (RBF) kernel $k_{\mathrm{RBF}}(x,y)=\exp(-\Vert x-y\Vert^2/h_{\mathrm{ker}})$ for some $h_{\mathrm{ker}} >0$.

\section{Wasserstein Gradient Flows on $\mathcal P_2(\mathcal X)$}\label{sec:wgf}

Before introducing our proposed methodology, we begin by interpreting SVGD geometrically and comparing it with Langevin dynamics, as the key concepts underlying these methods are closely related to our work.
In particular, following the work of \cite{ambrosio2008gradient}, we review the gradient flows in the space of probability measures equipped with the $2$-Wasserstein distance, referred to as the Wasserstein space.
We first recall the tangent-space description of absolutely continuous curves and then explain its connection to Wasserstein gradient flows through the minimizing movement scheme and first variations.
We next use this formulation to compare the descent directions that Langevin dynamics and SVGD induce for the same KL functional, $\mu\mapsto\mathrm{KL}(\mu\|q)$.
Throughout this paper, we take $\mathcal{X}=\mathbb{R}^d$ as the underlying space.

\subsection{Absolutely Continuous Curves \& Tangent Spaces in $\mathcal P_2(\mathcal X)$}\label{subsec:ACcurve}
We revisit the continuity equation for absolutely continuous curves in $\mathcal P_2(\mathcal X)$ and the role of minimal velocity fields in describing tangent directions \cite{ambrosio2008gradient}. 
The Wasserstein space $\mathcal P_2(\mathcal X)$ is defined as the set of all Borel probability measures of finite second moment with $2$-Wasserstein distance
\begin{equation}
W_2^2(\mu,\nu)=\inf_{\pi\in\Pi(\mu,\nu)} \int_{\mathcal X\times\mathcal X}\|x-y\|^2d\pi(x,y)
\end{equation}
for probability measures $\mu ,\nu \in \mathcal{P}_2 (\mathcal{X})$, where $\Pi(\mu,\nu)$ denotes the set of all couplings between $\mu$ and $\nu$. 
Let $(\mu_t)_{t\in[0,T]}$ be an absolutely continuous curve in $\mathcal{P}_2(\mathcal{X})$.
Then, for almost every $t\in(0,T)$, the metric derivative is defined by
\begin{equation}
    |\mu_t'| \coloneqq \lim_{\varepsilon\rightarrow0} \frac{W_2(\mu_{t+\varepsilon},\mu_t)}{|\varepsilon|} ~,
\end{equation}
and there exists a Borel vector field $v_t : \mathcal{X} \rightarrow \mathcal{X}$ in $L^2$-space with probability measure $\mu_t \in \mathcal P_2(\mathcal X)$, i.e., $L^2(\mu_t; \mathcal{X})$, such that 
\begin{equation}
    \hspace{-.5em} \|v_t\|_{L^2(\mu_t;\mathcal{X})} \coloneqq \Big( \int_{\mathcal{X}}\langle v_t (x) , v_t (x) \rangle_{\mathcal{X}} d \mu_t (x) \Big)^{1/2} \le|\mu_t'| ~,
\end{equation}
which satisfies the continuity equation 
\begin{equation}\label{eq:cont_eq}
\partial_t\mu_t+\nabla\cdot( \mu_t v_t )=0 ~.
\end{equation}

Equivalently, for every $\varphi\in C_c^\infty(\mathcal X)$, the continuity equation can be expressed in weak form as
\begin{equation}\label{eq:cont_eq_weak} 
\frac{d}{dt}\int_{\mathcal{X}}\varphi d\mu_t=  \int_{\mathcal{X}} \langle \nabla\varphi(x) , v_t(x) \rangle_{\mathcal{X}} d\mu_t(x)
\end{equation}
for almost every $t\in[0,T]$, where $C_c^\infty(\mathcal{X})$ denotes the space of smooth real-valued functions with compact support in $\mathcal{X}$.
Conversely, among all possible vector fields which generates probability measure $\mu_t$ by satisfying the continuity equation in Equation \eqref{eq:cont_eq}, there exists a unique vector field which minimizes the $L^2(\mu_t;\mathcal{X})$-norm, and the optimal vector field $v_t$ satisfies $\|v_t\|_{L^2(\mu_t;\mathcal{X})} = |\mu_t'|$.

In fact, the minimal vector field $v^*_t$ becomes a tangent vector to the probability measure $\mu_t \in \mathcal{P}_2(\mathcal{X})$, which lies in the tangent space $T_{\mu_t}\mathcal P_2(\mathcal{X}) \subset L^2(\mu_t ; \mathcal{X})$  of $\mathcal P_2(\mathcal X)$ at $\mu_t$, i.e.,
\begin{equation}\label{eq:tangent}
v^*_t \in T_{\mu_t}\mathcal P_2(\mathcal{X}) \coloneqq \overline{\{\nabla\varphi: \varphi\in C_c^\infty(\mathcal{X})\}}^{L^2(\mu_t ; \mathcal{X})}~,
\end{equation} 
where the overline refers to the closure.
Given this tangent formulation, the Wasserstein space $\mathcal P_2(\mathcal{X})$ with $2$-Wasserstein metric $W_2$ can be interpreted as a Riemannian manifold with tangent space $T_{\mu_t}\mathcal P_2(\mathcal{X})$, where the inner product on the tangent space is induced by $L^2(\mu_t; \mathcal{X})$ space, i.e., 
\begin{equation}\label{eq:tangent_inner}
\langle v_t, w_t \rangle_{T_{\mu_t} \mathcal{P}_2(\mathcal{X})} \coloneqq \int_{\mathcal{X}} \langle v_t(x), w_t(x) \rangle_{\mathcal{X}} \,d\mu_t(x)
\end{equation}
for $v_t,w_t \in T_{\mu_t}\mathcal P_2(\mathcal{X})$.
This definition of the inner product in Equation \eqref{eq:tangent_inner} induces a Riemannian metric and endows the tangent space $T_{\mu_t}\mathcal P_2(\mathcal{X})$ with a Hilbert space structure.
Furthermore, for the curve $(\mu_t)_t$ in $\mathcal{P}_2(\mathcal{X})$ with minimal velocity field $v_t \in T_{\mu_t}\mathcal{P}_2(\mathcal{X})$, the tangent formulation describes the infinitesimal evolution of $\mu_t$ via push-forward maps in the sense that, for almost every $t\in(0,T)$, 
\begin{equation}\label{eq:pushfw_transport}
\lim_{\varepsilon \rightarrow 0}\frac{W_2\left(\mu_{t+\varepsilon},(\mathrm{id}+\varepsilon  v_t)_\#\mu_t\right)}{|\varepsilon|}=0~,
\end{equation}
i.e., $\mu_{t+\varepsilon} \approx (\mathrm{id}+\varepsilon v_t)_\# \mu_t$ as $\varepsilon \rightarrow 0$.

\subsection{Steepest Descent Dynamics on $\mathcal P_2(\mathcal X)$}\label{subsec:steepest}

Given an energy functional $\mathcal F : \mathcal P_2(\mathcal X) \rightarrow \mathbb R$ to be minimized over the probability measure $\mu$, the Wasserstein gradient flow associated with $\mathcal F$ can be viewed as a family of steepest descent curves $(\mu_\tau)_{\tau\in[0,T']}$ in the Wasserstein space $\mathcal{P}_2 (\mathcal{X})$.
A variational construction of such a gradient flow is given by the minimizing movement scheme \cite{jordan1998variational}, also known as the Jordan--Kinderlehrer--Otto (JKO) scheme, which discretizes the evolution into infinitesimal time steps as
\begin{equation}\label{eq:jko}
\mu_{\tau+\varepsilon}=\arg\min_{\mu \in \mathcal P_2(\mathcal X)} \left\{\mathcal F(\mu)+\frac{1}{2\varepsilon} W_2^2(\mu, \mu_\tau)\right\}~,
\end{equation}
where the continuous-time gradient flow is recovered in the limit $\varepsilon \rightarrow 0$.
Then, the first-order characterization of Wasserstein gradient flows is expressed in terms of the first variation (or variational derivative) $\frac{\delta \mathcal{F}}{\delta \mu}$, defined through 
\begin{equation}
\frac{d}{dh}\mathcal{F}(\mu+h\nu )\big|_{h=0}=\int_\mathcal{X}\frac{\delta \mathcal{F}}{\delta \mu}(x) d\nu(x)
\end{equation}
for a perturbation direction $\nu$ satisfying $\int d\nu = 0$ \cite{santambrogio2015optimal}.
Especially, along a Wasserstein curve $(\mu_\tau)_\tau$ with the minimal vector field $v_\tau$ satisfying Equations \eqref{eq:cont_eq} and \eqref{eq:cont_eq_weak}, the time derivative of energy functional $\mathcal F$ is given by
\begin{align}
\frac{d}{d\tau}\mathcal F(\mu_\tau)
& = \int_{\mathcal X} \Big\langle \nabla \frac{\delta \mathcal F}{\delta \mu}(x)\Big|_{\mu=\mu_\tau}, v_\tau(x) \Big\rangle_\mathcal{X} d\mu_\tau(x) \\
& = \Big\langle \nabla \frac{\delta \mathcal F}{\delta\mu}\Big|_{\mu=\mu_\tau}, v_\tau \Big\rangle_{T_{\mu_\tau}\mathcal P_2 (\mathcal{X})}~,
\end{align}
where the second equality follows from the inner product structure on the tangent space $T_{\mu_\tau}\mathcal P_2(\mathcal X)$ in Equation \eqref{eq:tangent_inner}.
Hence, the Wasserstein gradient of $\mathcal{F}$ at $\mu_\tau$ and the corresponding steepest descent vector field are given by
\begin{equation}\label{eq:wass_gf}
\mathrm{grad}_{W_2}\mathcal F(\mu_\tau) = \nabla \frac{\delta \mathcal F}{\delta \mu}\Big|_{\mu=\mu_\tau}~, \quad v_\tau=-\nabla \frac{\delta \mathcal F}{\delta \mu}\Big|_{\mu=\mu_\tau}~,
\end{equation} 
where $v_\tau$ induces the Wasserstein gradient flow via the continuity equation.

\subsection{Application: Geometry of Langevin Dynamics \& SVGD}\label{subsec:application}

In this subsection, we use the Wasserstein gradient flow formulation reviewed in the preceding subsections to compare the steepest descent directions of Langevin dynamics and SVGD for the same KL functional.
Both Langevin dynamics and SVGD can be understood as evolutions of probability measures driven by the KL functional, i.e., $\mathcal{F}(\mu) = \mathrm{KL}(\mu \| q)$ for some target distribution $q \in \mathcal{P}_2 (\mathcal X)$, while realizing the descent under different geometric constraints. 
Langevin dynamics corresponds to the Wasserstein gradient flow of $\mathcal{F}$ in the Wasserstein space $\mathcal{P}_2(\mathcal{X})$, whereas SVGD can be interpreted as an approximate gradient flow obtained by projecting the Wasserstein gradient field from $L^2(\mu_\tau;\mathcal X)$ onto the reproducing kernel Hilbert space $\mathcal{H}$ \cite{liu2017stein,liu2019understanding}, i.e., the RKHS projection in the variational sense.

\begin{figure*}[t]
    \centering
    \includegraphics[width=\linewidth]{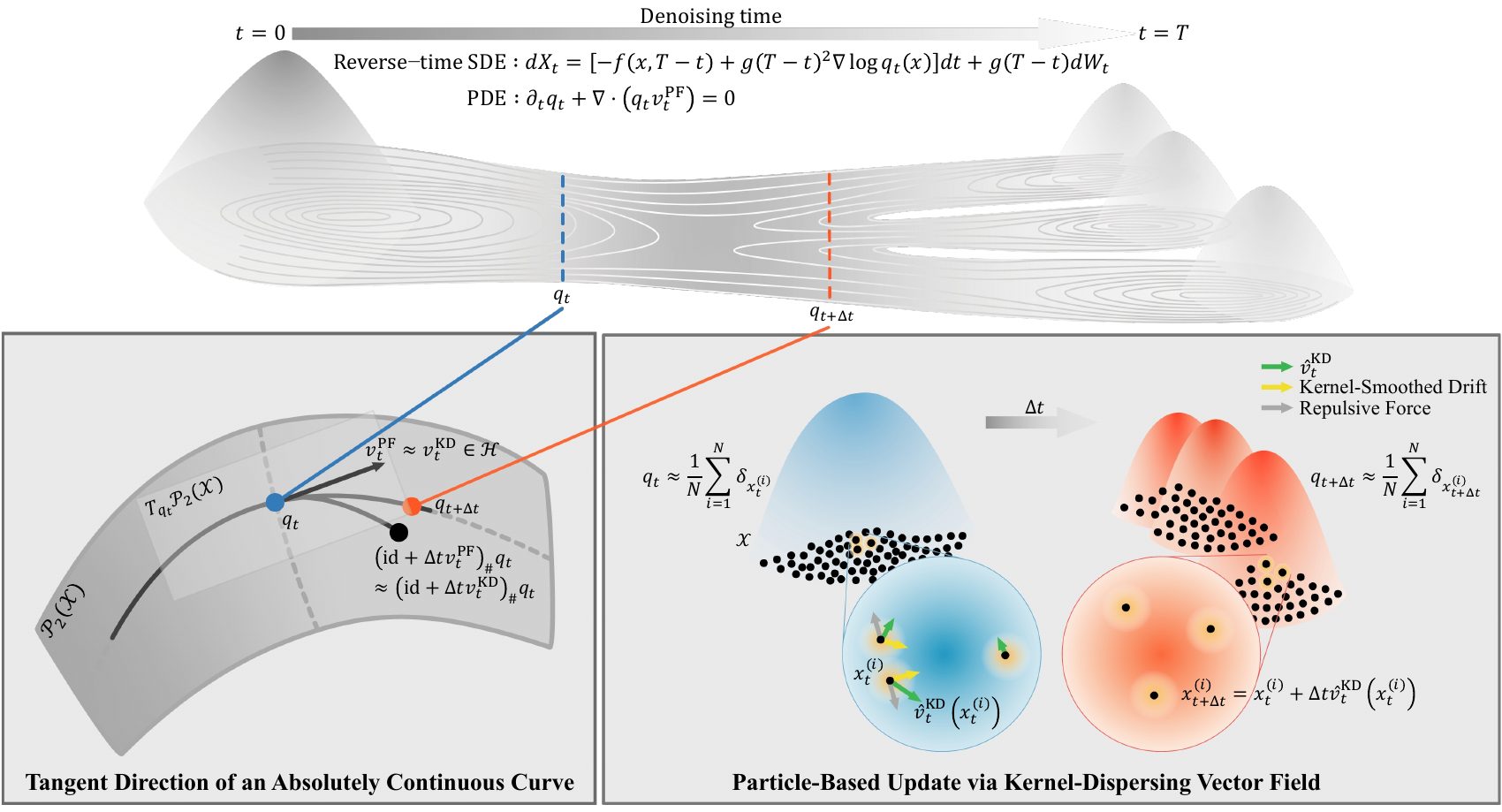}
    \caption{Overview of the proposed methodology. 
    (Top) Marginal density evolution during denoising process. 
    (Bottom Left) Geometric interpretation of the marginal density evolution in the space of probability measures. 
    (Bottom Right) Particle-based update of the proposed kernel dispersing diffusion sampler.
    }
    \label{fig:main-figure}
\end{figure*}

For the Langevin SDE with target density $q(x)$
\begin{equation}\label{eq:langevin_sde}
d x_\tau =  \nabla \log q(x_\tau) d\tau + \sqrt{2} dW_\tau \quad \text{where}~x_0\sim \mu_0~,
\end{equation}
the evolution of the marginal distribution $\mu_\tau$ of $x_\tau$ is governed by the following partial differential equation (PDE), also known as the Fokker–Planck equation, 
\begin{equation}\label{eq:fpe_pde}
\partial_\tau \mu_\tau = \nabla \cdot \bigl(\mu_\tau \nabla (\log \mu_\tau - \log q)\bigr)~.
\end{equation}
Equation \eqref{eq:fpe_pde} can be interpreted as the continuity equation for the Wasserstein gradient flow of the KL functional $\mathcal F(\mu)=\mathrm{KL}(\mu\Vert q)$, with vector field given by
\begin{equation}
 v_\tau = -\nabla \left(\log \mu_\tau - \log q\right) ~.
\end{equation}
In contrast to Langevin dynamics, SVGD updates particles deterministically through a transport map $x\mapsto x+\varepsilon v(x)$, where the velocity field $v$ is chosen to decrease the same KL functional. For $\mathcal F(\mu)=\mathrm{KL}(\mu\Vert q)$, the Wasserstein gradient flow vector field is given by
\begin{equation}
\label{eq:v_gf}
	\hspace{-.5em} v^\mathrm{GF}(\cdot) = -\operatorname{grad}_{W_2}\mathrm{KL}(\mu\Vert q) = \nabla\log q(\cdot)-\nabla\log\mu(\cdot)~. 
\end{equation} 
In particular, the non-zero Wasserstein gradient flow vector $v^\mathrm{GF}$ can be identified as
\begin{equation} 
\label{eq:gf_indentify}
    \frac{v^\mathrm{GF}}{\|v^\mathrm{GF}\|_{L^2(\mu;\mathcal{X})}} = \underset{\substack{ v\in L^2(\mu;\mathcal X)\\ \|v\|_{L^2(\mu;\mathcal X)} \leq 1 }}{\arg\max} \left\langle v^\mathrm{GF},v \right\rangle_{L^2(\mu;\mathcal{X})} .
\end{equation}

SVGD instead restricts the admissible velocity fields to a vector-valued RKHS $\mathcal{H}$ induced by a positive-definite kernel. 
Under the restriction on RKHS $\mathcal{H}$, the SVGD vector field $v^\mathrm{SVGD}$ can be characterized as
\begin{equation} 
	\frac{v^\mathrm{SVGD}}{\|v^\mathrm{SVGD}\|_{\mathcal{H}}} = \underset{\substack{ v\in \mathcal{H}\\ \|v\|_\mathcal{H} \leq 1 }}{\arg\max} \left\langle v^\mathrm{GF},v \right\rangle_{L^2(\mu;\mathcal{X})} . 
\end{equation}
The maximization problem above determines the normalized RKHS direction.
We fix its magnitude by choosing $v^\mathrm{SVGD}$ as the Riesz representer of the linear functional
$v\mapsto\langle v^\mathrm{GF},v\rangle_{L^2(\mu;\mathcal X)}$ restricted to $\mathcal H$.
Accordingly, we have $\langle v^\mathrm{SVGD},v\rangle_{\mathcal H} = \langle v^\mathrm{GF},v \rangle_{L^2(\mu;\mathcal X)}$ for all $v\in\mathcal H$, and 
\begin{equation}\label{eq:svgd_riesz}
v^\mathrm{SVGD}(\cdot) = \int_{\mathcal X} \left[ k(x,\cdot)\nabla\log q(x) + \nabla_x k(x,\cdot) \right]d\mu(x)~,
\end{equation}
where Equation~\eqref{eq:svgd_riesz} follows from Equation~\eqref{eq:v_gf}, the reproducing property, and integration by parts.

From this perspective, the key distinction between the two methods is both geometric and algorithmic.
Langevin dynamics provides a stochastic realization of the Wasserstein gradient flow that $-\nabla\log\mu$ term of $v^{\mathrm{GF}}$ in Equation \eqref{eq:v_gf} is realized through the stochastic diffusion term $\sqrt{2}dW_\tau$ in Equation \eqref{eq:langevin_sde}, yielding asymptotically correct samples from the target distribution at stationarity. 
In contrast, SVGD realizes a deterministic, RKHS-restricted descent of the same KL functional, where the aforementioned term takes the form of the kernel derivative term $\int_{\mathcal X}\nabla k(x,\cdot) d\mu(x)$ in Equation \eqref{eq:svgd_riesz}, empirically approximated by $\sum_{j=1}^N\nabla_{x^j}k(x^j,\cdot)/N$ in Equation \eqref{eq:svgd}. 
For kernels such as the RBF kernel, this term induces repulsive particle interactions and produces coordinated, typically non-i.i.d. particle trajectories.

\section{Methodology}\label{sec:methodology}

In this section, we reinterpret diffusion model sampling through an interacting particle system, in the spirit of particle-based variational methods such as SVGD.
Using the increasing denoising time $t=T-s$, where $s$ denotes the original time variable, and defining $q_t=p_{T-t}$, we re-write Equation \eqref{eq:reverse_sde} as
\begin{equation}\label{eq:reverse_sde_increasing_time}
\begin{aligned}
    dx_t = & \big[-f(x_t,T-t) + g(T-t)^2\nabla\log q_{t}(x_t)\big]dt \\
    & + g(T-t)dW_t ~,
\end{aligned}
\end{equation}
where $W_t$ is a standard Wiener process with respect to the increasing time variable $t\in[0,T]$.
Following standard convention in diffusion models, we use $t\in[0,T]$ throughout the main paper for notational convenience, whereas the rigorous analysis in Appendix A is restricted to $[0,T-s_\mathrm{min}]$.
We then derive the reverse-time Fokker--Planck equation and re-write it in continuity equation form. 
Invoking the Riemannian interpretation and WGF framework of $(\mathcal P_2(\mathcal X),W_2)$, which were discussed in the previous section, we characterize the probability flow vector field of the reverse-time dynamics (Proposition~\ref{prop1}) and approximate the vector field via an RKHS projection in the variational sense (Proposition~\ref{prop2}). 
The resulting representer (Theorem~\ref{thm3}) yields a sample-efficient particle update rule (Corollary~\ref{cor_update}), \textit{kernel dispersing diffusion sampler} (KDDS), which couples a kernel-smoothed drift with a kernel derivative repulsion term, encouraging exploration while preserving sample diversity.

Figure~\ref{fig:main-figure} provides an overview of KDDS.
The upper panel depicts the evolution of the marginal density $q_t$ from the initial noise distribution to the target distribution under the probability flow velocity field $v_t^{\mathrm{PF}}$.
The lower-left panel represents this evolution as an absolutely continuous curve in the Wasserstein space $\mathcal P_2(\mathcal X)$, with its local transport approximated by a kernel-dispersing (KD) vector field $v_t^{\mathrm{KD}}$ in a vector-valued RKHS. 
The lower-right panel illustrates the corresponding particle interactions, in which a finite set of particles is jointly updated through a kernel-smoothed drift and a kernel-based repulsive force.
These interactions are designed to encourage particle dispersion while enabling the empirical distribution of the particles to closely approximate the time-evolving marginal distribution during the reverse diffusion process.

\subsection{Probability Flow Vector Field of Reverse-time Diffusion}

The Fokker--Planck equation of the diffusion \textit{forward process} with isotropic Brownian noise in Equation \eqref{eq:forward_sde}, also known as the Kolmogorov forward equation, describes the evolution of the marginal probability density $p_s$ of particles over forward-time $s \in [0,T]$ as
\begin{align}\label{eq:fpe} 
    \hspace{-.5em} \frac{\partial p_s(x)}{\partial s} 
    & = -\nabla \cdot \big(f(x,s)p_s(x)\big)+\frac{g(s)^2}{2} (\nabla \cdot \nabla) p_s(x) \nonumber \\
    & = -\nabla \cdot \Big[ \big(f(x,s) - \frac{g(s)^2}{2} \nabla \log p_s(x) \big) p_s(x) \Big] ~.
\end{align}
Accordingly, the corresponding \textit{reverse-time} Fokker--Planck equation associated with Equation \eqref{eq:reverse_sde_increasing_time} can be written as
\begin{align}\label{eq:revFPE}
    \frac{\partial q_t(x)}{\partial t} &= \nabla\cdot\Big[\big(f(x,T-t)-\frac{g(T-t)^2}{2}\nabla\log q_t(x)\big)q_t(x)\Big]~.
\end{align}
Equation \eqref{eq:revFPE} admits an equivalent continuity equation form, introducing the probability flow vector field $v_t^\mathrm{PF}$, as
\begin{equation}\label{eq:revFPE-CEtype}
    \partial_t q_t(x) + \nabla \cdot \big( q_t(x) v_t^\mathrm{PF} (x) \big) = 0 ~,
\end{equation}
where the vector field $v_t^\mathrm{PF}$ governing the evolution of the reverse-time density $q_t$ is given by
\begin{align} \label{eq:PF_velocity}
    v_t^\mathrm{PF}(x) = & -f(x,T-t) + \frac{g(T-t)^2}{2}\nabla \log q_t(x)~. 
\end{align}

\subsection{Time-dependent Wasserstein Gradient Flow}\label{subsec:reverse-time-wgf}

At the same time, $v_t^\mathrm{PF}$ can be identified as a steepest descent vector in the Wasserstein space $\mathcal{P}_2(\mathcal{X})$, which we discuss below.
To do so, we first need to define an energy functional to be minimized.
If we introduce a potential $V(x,t)$ through
\begin{equation}
    \nabla V(x,t)\coloneqq f(x,T-t)-g(T-t)^2\nabla\log q_t(x)~,
\end{equation}
as in the standard score SDE-based diffusion models, we can define a free energy functional $\mathcal{F}_t^\mathrm{PF} : \mathcal{P}_2 (\mathcal{X}) \rightarrow \mathbb{R}$ as the sum of a potential energy and negative entropy terms: 
\begin{equation}\label{eq:pf_free_energy}
\begin{aligned}
    \mathcal{F}_t^\mathrm{PF} (\mu) & \coloneqq \int V(x,t) \mu (x) dx \\
    & \quad + \frac{g(T-t)^2}{2} \int \mu (x) \log \mu (x) dx ~.
\end{aligned}
\end{equation}

For each fixed denoising time $t$, we first consider the Wasserstein gradient flow of $\mathcal{F}_t^{\mathrm{PF}}$ with respect to an auxiliary variational time $\tau$, while keeping the reference density $q_t$ fixed.
Following the Wasserstein gradient formulation in Equation \eqref{eq:wass_gf}, the corresponding Wasserstein gradient and steepest descent vector field are given by
\begin{equation}\label{eq:wass_gf_denoising}
    \mathrm{grad}_{W_2}\mathcal{F}_t^{\mathrm{PF}}(\mu_\tau)=\nabla\frac{\delta\mathcal{F}_t^{\mathrm{PF}}}{\delta\mu}\Big|_{\mu=\mu_\tau}~, ~ v_{t,\tau}=-\nabla\frac{\delta\mathcal{F}_t^{\mathrm{PF}}}{\delta\mu}\Big|_{\mu=\mu_\tau}~.
\end{equation}
Then, the resulting Wasserstein gradient flow at fixed denoising time $t$ satisfies the continuity equation 
\begin{equation}\label{eq:fixed_wgf}
    \partial_\tau\mu_\tau(x)+\nabla\cdot\left(\mu_\tau(x) v_{t,\tau}(x)\right)=0~,
\end{equation}
and the corresponding steepest descent vector field 
\begin{equation}\label{eq:fixed_velocity}
\begin{aligned}
    v_{t,\tau}(x) = & -f(x,T-t)+g(T-t)^2\nabla\log q_t(x) \\
    & - \frac{g(T-t)^2}{2}\nabla\log\mu_\tau(x)
\end{aligned}
\end{equation}
can be derived from the definition of $\mathcal{F}_t^{\mathrm{PF}}$ in Equation \eqref{eq:pf_free_energy}.

The auxiliary variational time $\tau$ above characterizes the Wasserstein gradient flow dynamics of $\mathcal{F}_t^{\mathrm{PF}}$ for each fixed denoising time $t$.
However, unlike the time-independent functional considered in Sections \ref{subsec:steepest} and \ref{subsec:application}, $\mathcal{F}_t^{\mathrm{PF}}$ itself evolves with the denoising time $t$.
We follow the minimizing-movement framework for time-dependent functionals in the work of \cite{ferreira2018gradient}, whose applicability to our time-dependent functional $\mathcal{F}_t^{\mathrm{PF}}$ is established in Appendix A.
Accordingly, instead of introducing a separate variational time $\tau$ at each fixed denoising time $t$, we use $t$ as a common evolution parameter for both the probability measure $(\mu_t)_{t\in[0,T]}$ and the time-dependent functional $\mathcal{F}_t^{\mathrm{PF}}$.
See Appendix A for the detailed mathematical assumptions and constructions.

Under this formulation, the time-dependent Wasserstein gradient flow associated with the reverse-time density evolution satisfies the continuity equation
\begin{equation}\label{eq:time_dependent_wgf}
    \partial_t\mu_t(x)+\nabla\cdot\left(\mu_t(x) v_t^\mathrm{GF}(x)\right)=0 ~,
\end{equation}
together with the corresponding steepest descent vector field
\begin{align}\label{eq:time_dependent_velocity}
    v_t^\mathrm{GF}(x) =&  -\nabla\frac{\delta\mathcal{F}_t^{\mathrm{PF}}}{\delta\mu} \Big|_{\mu=\mu_t} \nonumber\\
    &\begin{aligned}
    = & -f(x,T-t)+g(T-t)^2\nabla\log q_t(x) \\
    & -\frac{g(T-t)^2}{2}\nabla\log\mu_t(x) ~.
    \end{aligned}
\end{align}
This continuous-time evolution can be obtained in the limit $\varepsilon\rightarrow0$ from the following time-dependent minimizing-movement scheme:
\begin{equation}\label{eq:time_dependent_jko}
    \mu_{t+\varepsilon} = \arg\min_{\mu\in\mathcal{P}_2(\mathcal{X})} \left\{ \mathcal{F}_{t+\varepsilon}^{\mathrm{PF}}(\mu) + \frac{1}{2\varepsilon}W_2^2(\mu,\mu_t) \right\} ~.
\end{equation}

As established in Appendix A, the minimizing-movement scheme in Equation \eqref{eq:time_dependent_jko} converges to a time-dependent Wasserstein gradient flow curve that solves the corresponding Fokker--Planck equation and is uniquely identified by its initial condition.
This leads to Proposition~\ref{prop1}, where the probability flow vector field $v_t^{\mathrm{PF}}$ can be identified with the Wasserstein gradient flow vector field associated with $\mathcal F_t^{\mathrm{PF}}$ in the reverse-time diffusion dynamics.
\begin{proposition}\label{prop1}
Let $(\mu_t)_{t\in[0,T]}$ be the Wasserstein gradient flow curve associated with $\mathcal{F}_t^{\mathrm{PF}}$, initialized by $\mu_0=q_0$.
The gradient flow curve coincides with the reverse-time marginal density, i.e., $\mu_t=q_t$ holds.
Consequently, the corresponding Wasserstein steepest descent vector field recovers the probability flow vector field, that means $v_t^{\mathrm{GF}}(x) = v_t^{\mathrm{PF}}(x)$.
\end{proposition}

\subsection{RKHS-restricted Tangent Direction \& Representation}

By Proposition~\ref{prop1}, the probability flow vector field $v_t^{\mathrm{PF}}$ coincides with the Wasserstein steepest descent vector field associated with $\mathcal{F}_t^{\mathrm{PF}}$ along the reverse diffusion marginal curve $(q_t)_{t\in[0,T]}$.
Therefore, $v_t^{\mathrm{PF}}$ can be interpreted as the instantaneous tangent direction of the curve at $q_t$ in the tangent space $T_{q_t}\mathcal{P}_2(\mathcal{X})$, as characterized in Equation \eqref{eq:tangent}.
Following the variational characterization of a steepest descent direction in Equation \eqref{eq:gf_indentify}, the probability flow vector field can be identified by optimizing over tangent directions in $L^2(q_t;\mathcal{X})$.
Motivated by the RKHS-restricted interpretation discussed in Section \ref{subsec:application}, we further restrict the candidate vector fields to the vector-valued RKHS $\mathcal{H}$, yielding a kernelized approximation of the probability flow tangent direction.
This construction is formally stated in Proposition~\ref{prop2}.

\begin{proposition}\label{prop2}
The optimization problem of non-zero $v_t^\mathrm{PF}(x)$ by identifying itself can be represented as 
\begin{equation}
    \frac{v_t^{\mathrm{PF}}}{\|v_t^{\mathrm{PF}}\|_{L^2(q_t;\mathcal{X})}} =
    \underset{\substack{ v\in {L^2(q_t;\mathcal{X})}\\ \|v\|_{L^2(q_t;\mathcal{X})} \leq 1 }}{\arg\max} \left\langle v_t^\mathrm{PF},v \right\rangle_{L^2(q_t;\mathcal{X})}  ~.
\end{equation}
Furthermore, we can approximate the optimal vector field $v_t^{\mathrm{PF}}$ with $v_t^{\mathrm{KD}}$ by restricting the search space to RKHS $\mathcal{H}$, i.e.,
\begin{equation}\label{eq:rkhs_projection}
    \frac{v_t^{\mathrm{KD}}}{\|v_t^{\mathrm{KD}}\|_{\mathcal{H}}} \coloneqq 
    \underset{\substack{ v\in \mathcal{H}\\ \|v\|_\mathcal{H} \leq 1 }}{\arg\max} \left\langle v_t^\mathrm{PF},v \right\rangle_{L^2(q_t;\mathcal{X})} 
    ~. 
\end{equation}
\end{proposition}

\begin{figure*}[!tp]
    \centering
    \subfloat[Target-1, Euclidean RBF]{
        \includegraphics[width=0.48\textwidth]{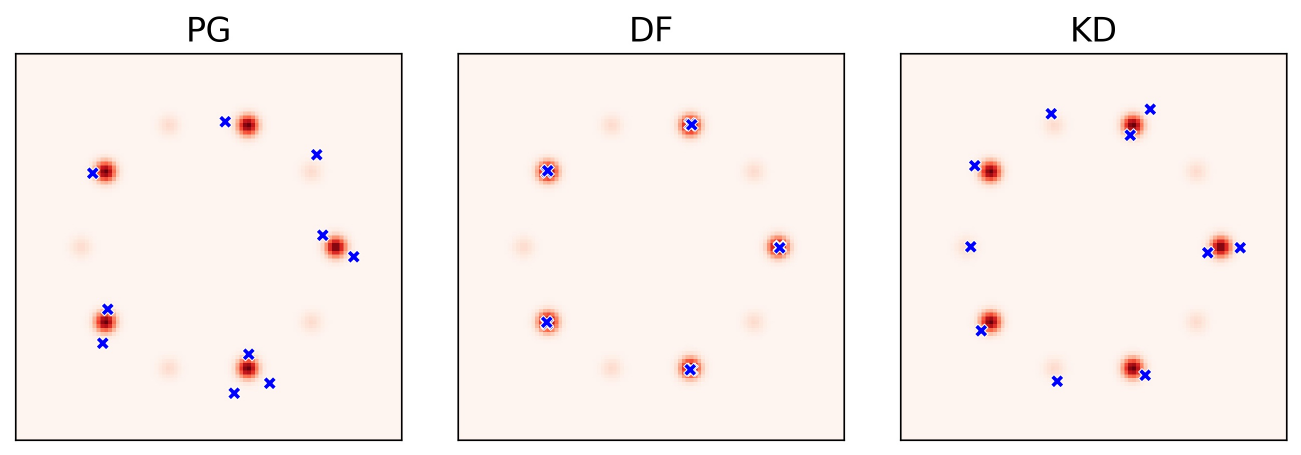}
        \label{fig:t1-eu-rbf-ve-mode-counting}
    }
    \hfill
    \subfloat[Target-1, Radial RBF]{
        \includegraphics[width=0.48\textwidth]{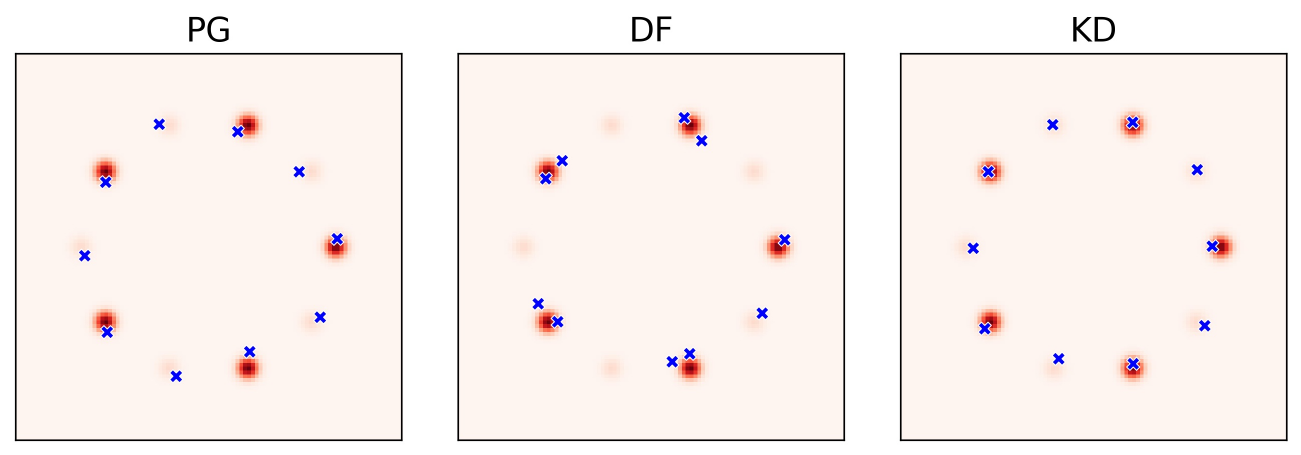}
        \label{fig:t1-rad-rbf-ve-mode-counting}
    }

    \vspace{-1.em}
    \subfloat[Target-2, Euclidean RBF]{
        \includegraphics[width=0.48\textwidth]{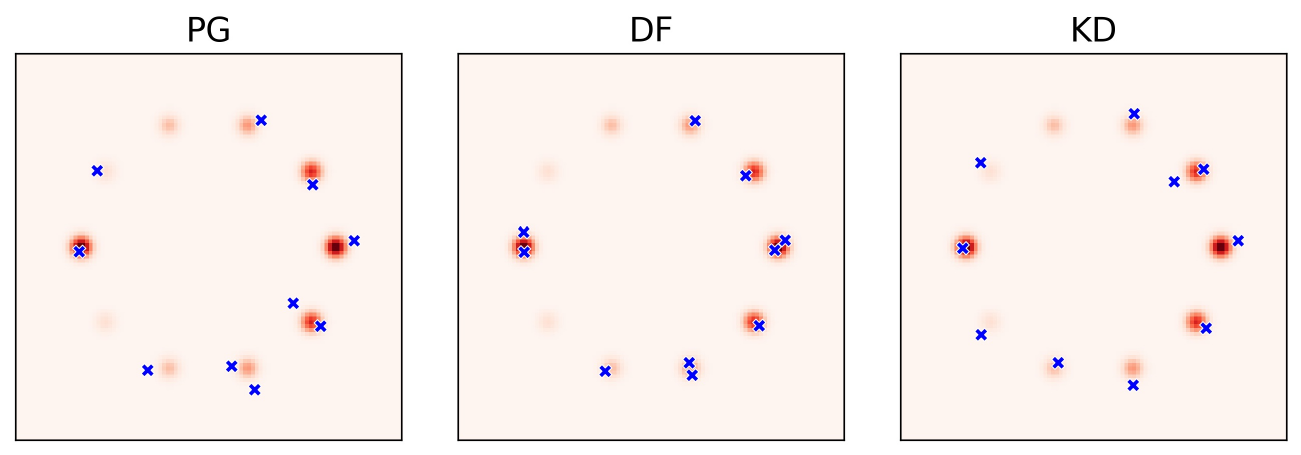}
        \label{fig:t2-eu-rbf-ve-mode-counting}
    }
    \hfill
    \subfloat[Target-2, Radial RBF]{
        \includegraphics[width=0.48\textwidth]{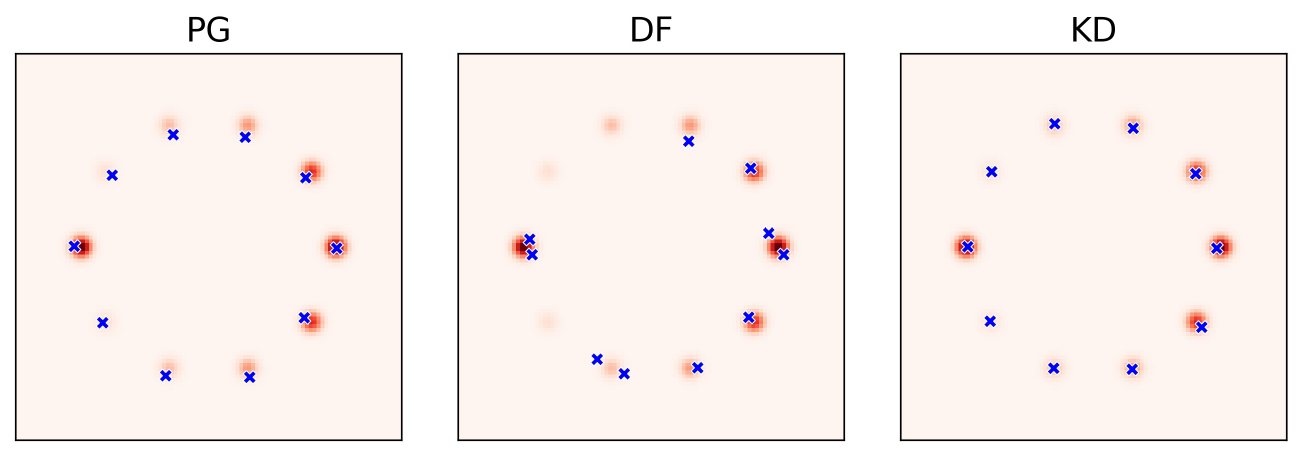}
        \label{fig:t2-rad-rbf-ve-mode-counting}
    }
    \caption{Qualitative mode coverage results in synthetic experiments. Backgrounds show target densities, and blue markers indicate final optimized particles.}
    \label{fig:mode-counting-2d-examples}
\end{figure*}

\begin{algorithm}[!tp]
\caption{Kernel Dispersing Diffusion Sampler}
\label{alg:kd-sampler}
\small
\begin{algorithmic}
\State \textbf{Initialize:} Choose a reverse-time grid
$0=t_0<t_1<\cdots<t_L=T$ and sample
$x^i_{t_0}\sim q_{t_0}$ for $i=1,\ldots,N$.
\State \textbf{Given:} A pretrained score network $s_\theta(x,T-t)\approx\nabla\log q_t(x)$.
\State \textbf{Define:} $r_t^\theta(x):=-f(x,T-t)+g(T-t)^2s_\theta(x,T-t) \approx r_t (x)$
    
\For{$\ell=0$ to $L-1$}
    \State $t\gets t_\ell$,
    $\Delta t_\ell\gets t_{\ell+1}-t_\ell$
    \For{$i=1$ to $N$}
        \State
        $
        \begin{aligned}
        &v_t^{\mathrm{KD}}(x_t^i)
        =\frac{1}{N}\sum_{j=1}^N\Big[
        k(x_t^j,x_t^i)r_t^\theta(x_t^j)
        +c_t\nabla_{x_t^j}k(x_t^j,x_t^i)
        \Big] \nonumber \\
        &x^i_{t_{\ell+1}}
        \gets x^i_t+\Delta t_\ell
        v_t^{\mathrm{KD}}(x_t^i) \nonumber
        \end{aligned}
        $
        \vspace{3pt}
    \EndFor
\EndFor
\State \textbf{Output:} Final particles
$\{x^i_{t_L}\}_{i=1}^N$.
\end{algorithmic}
\end{algorithm}

Proposition~\ref{prop2} restricts the search for the probability flow tangent direction from $L^2(q_t;\mathcal{X})$ to the vector-valued RKHS $\mathcal{H}$.
To obtain an explicit representation of the resulting RKHS-restricted direction, we first evaluate the objective $\langle v_t^{\mathrm{PF}},v\rangle_{L^2(q_t;\mathcal{X})}$ for an arbitrary vector field $v\in\mathcal{H}$.
Expressing $v_t^{\mathrm{PF}}$ in Equation \eqref{eq:PF_velocity} in terms of the reverse-SDE drift $r_t(x) \coloneqq -f(x,T-t)+g(T-t)^2\nabla\log q_t(x)$ and the entropy coefficient $c_t \coloneqq \frac{1}{2}g(T-t)^2$, we have the following.
\begin{align}
\langle v^{\mathrm{PF}}(\cdot\mid q_t),v\rangle_{L^2(q_t; \mathcal{X})} 
& =\mathbb E_{q_t}\Big[\big(r_t -c_t\nabla\log q_t\big)\cdot v\Big] \label{eq:kernelize1}  \\
& = \mathbb E_{q_t}\big[r_t\cdot v\big] +c_t \mathbb E_{q_t}[\nabla\cdot v] \label{eq:kernelize2} 
\end{align} 
Equation \eqref{eq:kernelize2} follows from the property $\mathbb E_{q_t}[\nabla\log q_t\cdot v]=\int \nabla q_t\cdot v dx$, together with integration by parts, which gives
\begin{equation}
\int_{\mathcal X}\nabla q_t(x)\cdot v(x)\,dx = -\int_{\mathcal X}q_t(x)\nabla\cdot v(x)\,dx~,
\end{equation}
assuming that the boundary term vanishes.

For $v\in\mathcal H$, we then apply the reproducing property of the vector-valued RKHS discussed in Section \ref{subsec:application}.
Specifically, the kernel $k(x,\cdot)$ reproduces the evaluation of $v(x)$, while each component of $\nabla k(x,\cdot)$ reproduces the corresponding partial derivative of $v$, with summation over the components yielding the divergence $\nabla\cdot v(x)$ \cite{ZHOU2008456}, as utilized in the works of \cite{liu2016stein, dilin2019matrix}. 
Therefore, the $L^2(q_t;\mathcal X)$ objective based on Equations \eqref{eq:rkhs_projection} and \eqref{eq:kernelize2} admits an equivalent inner-product representation in $\mathcal H$, as stated in Theorem~\ref{thm3}.

\begin{theorem}\label{thm3}
For any $v\in\mathcal H$, the objective in Proposition~\ref{prop2} admits the RKHS-representation
\begin{equation}
\begin{aligned}
& \langle v^{\mathrm{PF}}(\cdot\mid q_t), v\rangle_{L^2(q_t; \mathcal{X})} \\
& = \Big\langle \mathbb E_{x\sim q_t}\Big[k(x,\cdot)r_t(x) + c_t \nabla k(x,\cdot) \Big], v(\cdot) \Big\rangle_{\mathcal{H}} ~.
\end{aligned}
\end{equation}
\end{theorem}

\begin{table}[!tp]
\centering
\caption{Quantitative mode coverage results in synthetic experiments.}
\label{tab:t1-mode-counting}
\renewcommand{\arraystretch}{1.25}
\resizebox{\columnwidth}{!}{%
\begin{tabular}{c|c|c|ccc}
\hline
 Density & RBF Type & Sampler & \textit{Assigned} & \textit{95\%}  & \textit{99\%}  \\
\hline\hline
\multirow{6}{*}{Target-1}
& \multirow{3}{*}{Euclidean}
 & PG & $6.72 {\scriptstyle \pm 0.99}$ & $6.43 {\scriptstyle \pm 1.01}$ & $6.63 {\scriptstyle \pm 0.99}$ \\ 
 & & DF & $6.62 {\scriptstyle \pm 2.15}$ & $6.62 {\scriptstyle \pm 2.15}$ & $6.62 {\scriptstyle \pm 2.15}$ \\ 
 & & KD & $\textbf{7.43} {\scriptstyle \bf \pm 0.82}$ & $\textbf{7.42} {\scriptstyle \bf \pm 0.82}$ & $\textbf{7.43} {\scriptstyle\bf \pm 0.82}$ \\ \cline{2-6}

& \multirow{3}{*}{Radial}
 & PG & $\textbf{9.73} {\scriptstyle \bf \pm 1.07}$ & $8.56 {\scriptstyle \pm 2.80}$ & $9.33 {\scriptstyle \pm 2.19}$ \\ 
 & & DF & $6.64 {\scriptstyle \pm 1.04}$ & $6.56 {\scriptstyle \pm 1.07}$ & $6.60 {\scriptstyle \pm 1.05}$ \\ 
 & & KD & $9.64 {\scriptstyle \pm 0.99}$ & $\textbf{9.63} {\scriptstyle \bf \pm 1.03}$ & $\textbf{9.64} {\scriptstyle \bf \pm 0.99}$ \\
\hline
\multirow{6}{*}{Target-2}
& \multirow{3}{*}{Euclidean}
 & PG & $7.54 {\scriptstyle \pm 0.83}$ & $7.35 {\scriptstyle \pm 0.88}$ & $7.50 {\scriptstyle \pm 0.87}$ \\ 
 & & DF & $7.12 {\scriptstyle \pm 0.77}$ & $7.12 {\scriptstyle \pm 0.77}$ & $7.12 {\scriptstyle \pm 0.77}$ \\ 
 & & KD & $\textbf{8.08} {\scriptstyle \bf \pm 0.82}$ & $\textbf{8.06} {\scriptstyle \bf \pm 0.83}$ & $\textbf{8.07} {\scriptstyle \bf \pm 0.82}$ \\ \cline{2-6}

& \multirow{3}{*}{Radial}
 & PG & $\textbf{9.97} {\scriptstyle \bf \pm 0.22}$ & $9.40 {\scriptstyle \pm 1.59}$ & $9.82 {\scriptstyle \pm 0.70}$ \\ 
 & & DF & $7.59 {\scriptstyle \pm 0.99}$ & $7.49 {\scriptstyle \pm 1.03}$ & $7.59 {\scriptstyle \pm 0.99}$ \\ 
 & & KD & $9.85 {\scriptstyle \pm 0.48}$ & $\textbf{9.85} {\scriptstyle \bf \pm 0.48}$ & $\textbf{9.85} {\scriptstyle \bf \pm 0.48}$ \\
\hline

\end{tabular}%
}
\end{table}

\subsection{Particle-based Update Rule}

As shown in Equation \eqref{eq:pushfw_transport} in Section \ref{subsec:ACcurve}, the infinitesimal evolution of $q_t$ can be approximated to first order by the pushforward $(\mathrm{id}+\varepsilon \,v_t^{\mathrm{PF}})_\#q_t$. 
Motivated by this approximation, we construct an Euler transport map using the RKHS-restricted direction from Theorem~\ref{thm3}, where the RKHS representer of the probability flow tangent direction is given by
\begin{equation}\label{eq:v_kd}
v_t^{\mathrm{KD}}(\cdot)=\mathbb E_{x'\sim q_t}\!\Big[ k(x',\cdot) r_t(x')
+c_t\nabla k(x',\cdot)\Big]~.
\end{equation} 
Given $N$ particles $\{x^i_t\}_{i=1}^N$ approximating $q_t$, we replace the expectation with respect to $q_t$ by the empirical measure $\hat q_t=\frac{1}{N} \sum_{i=1}^N \delta (x - x_t^i)$. 
The resulting kernelized Euler transport map and particle update are summarized in Corollary~\ref{cor_update}.

\begin{table*}[!t]
\centering
\caption{Quantitative results of unconditional image generation on CelebAHQ, LSUN Bedroom, and LSUN Church.}
\label{tab:gen-metrics-celebahq-lsun-combined}
\renewcommand{\arraystretch}{1.25}
\resizebox{\linewidth}{!}{%
\begin{tabular}{c|c|c|cccc|cccccc}
\hline
\multicolumn{1}{c}{} & 
\multicolumn{2}{c|}{} & 
\multicolumn{1}{c}{\begin{tabular}[c]{@{}c@{}}FID ($\downarrow$)\\ (Inception)\end{tabular}} & 
\multicolumn{1}{c}{\begin{tabular}[c]{@{}c@{}}MMD ($\downarrow$)\\ (Inception)\end{tabular}} & 
\multicolumn{1}{c}{\begin{tabular}[c]{@{}c@{}}FID ($\downarrow$)\\ (DINO)\end{tabular}} & 
\multicolumn{1}{c|}{\begin{tabular}[c]{@{}c@{}}MMD ($\downarrow$)\\ (DINO)\end{tabular}} & 
\multicolumn{1}{c}{Precision ($\uparrow$)} & 
\multicolumn{1}{c}{Recall ($\uparrow$)} & 
\multicolumn{1}{c}{Density ($\uparrow$)} & 
\multicolumn{1}{c}{Coverage ($\uparrow$)} & 
\multicolumn{1}{c}{\begin{tabular}[c]{@{}c@{}}Diversity ($\uparrow$)\end{tabular}} & 
\multicolumn{1}{c}{Vendi ($\uparrow$)} \\ 
\hline\hline

\multirow{10}{*}{\begin{tabular}[c]{@{}c@{}}CelebAHQ\end{tabular}} 
& \multirow{5}{*}{$\mathcal{N}(0,\rm{I})$} 
& SDE & 82.463 & $0.071 {\scriptstyle \pm 0.034}$ & 766.916 & $2.711 {\scriptstyle \pm 0.260}$ & $0.928 {\scriptstyle \pm 0.066}$ & $0.689 {\scriptstyle \pm 0.117}$ & $0.698 {\scriptstyle \pm 0.142}$ & $0.906 {\scriptstyle \pm 0.097}$ & $0.623 {\scriptstyle \pm 0.030}$ & $8.430 {\scriptstyle \pm 0.610}$ \\ 
& & ODE & \underline{46.863} & $0.029 {\scriptstyle \pm 0.026}$ & \underline{538.185} & $\textbf{1.481} {\scriptstyle \bf \pm 0.229}$ & $\underline{0.941 {\scriptstyle \pm 0.067}}$ & $0.830 {\scriptstyle \pm 0.067}$ & $\underline{0.828 {\scriptstyle \pm 0.144}}$ & $0.939 {\scriptstyle \pm 0.079}$ & $0.659 {\scriptstyle \pm 0.031}$ & $9.007 {\scriptstyle \pm 0.670}$ \\ 
& & PG & 47.409 & $0.029 {\scriptstyle \pm 0.027}$ & 549.278 & $\underline{1.509 {\scriptstyle \pm 0.232}}$ & $0.936 {\scriptstyle \pm 0.072}$ & $\underline{0.837 {\scriptstyle \pm 0.061}}$ & $0.812 {\scriptstyle \pm 0.141}$ & $\textbf{0.941} {\scriptstyle \bf \pm 0.078}$ & $0.664 {\scriptstyle \pm 0.030}$ & $9.110 {\scriptstyle \pm 0.665}$ \\ 
& & DF & 48.412 & $\underline{0.028 {\scriptstyle \pm 0.027}}$ & 568.654 & $1.535 {\scriptstyle \pm 0.236}$ & $0.936 {\scriptstyle \pm 0.068}$ & $0.831 {\scriptstyle \pm 0.059}$ & $0.799 {\scriptstyle \pm 0.142}$ & $\underline{0.940 {\scriptstyle \pm 0.078}}$ & $\textbf{0.673} {\scriptstyle \bf \pm 0.029}$ & $\underline{9.319 {\scriptstyle \pm 0.623}}$ \\ 
& & KD & \textbf{39.708} & $\textbf{0.021} {\scriptstyle \bf \pm 0.023}$ & \textbf{512.693} & $1.530 {\scriptstyle \pm 0.242}$ & $\textbf{0.951} {\scriptstyle \bf \pm 0.058}$ & $\textbf{0.848} {\scriptstyle \bf \pm 0.058}$ & $\textbf{0.859} {\scriptstyle \bf \pm 0.128}$ & $0.923 {\scriptstyle \pm 0.092}$ & $\underline{0.671 {\scriptstyle \pm 0.028}}$ & $\textbf{9.332} {\scriptstyle \bf \pm 0.619}$ \\ 
\cline{2-13}

& \multirow{5}{*}{EPS} 
& SDE & 80.655 & $0.070 {\scriptstyle \pm 0.034}$ & \underline{780.857} & $2.792 {\scriptstyle \pm 0.269}$ & $0.923 {\scriptstyle \pm 0.069}$ & $\underline{0.646 {\scriptstyle \pm 0.140}}$ & $0.700 {\scriptstyle \pm 0.152}$ & $\underline{0.893 {\scriptstyle \pm 0.096}}$ & $\underline{0.611 {\scriptstyle \pm 0.035}}$ & $\underline{8.211 {\scriptstyle \pm 0.686}}$ \\ 
& & ODE & \underline{69.420} & $\underline{0.035 {\scriptstyle \pm 0.028}}$ & 790.390 & $\underline{1.826 {\scriptstyle \pm 0.247}}$ & $\underline{0.933 {\scriptstyle \pm 0.186}}$ & $0.008 {\scriptstyle \pm 0.032}$ & $\underline{0.741 {\scriptstyle \pm 0.443}}$ & $0.411 {\scriptstyle \pm 0.202}$ & $0.162 {\scriptstyle \pm 0.086}$ & $2.082 {\scriptstyle \pm 0.629}$ \\ 
& & PG & 77.279 & $0.047 {\scriptstyle \pm 0.037}$ & 864.395 & $2.419 {\scriptstyle \pm 0.272}$ & $0.906 {\scriptstyle \pm 0.164}$ & $0.036 {\scriptstyle \pm 0.092}$ & $0.615 {\scriptstyle \pm 0.364}$ & $0.469 {\scriptstyle \pm 0.224}$ & $0.322 {\scriptstyle \pm 0.094}$ & $3.633 {\scriptstyle \pm 0.989}$ \\ 
& & DF & 79.323 & $0.043 {\scriptstyle \pm 0.036}$ & 836.138 & $2.206 {\scriptstyle \pm 0.265}$ & $0.930 {\scriptstyle \pm 0.136}$ & $0.105 {\scriptstyle \pm 0.165}$ & $0.649 {\scriptstyle \pm 0.375}$ & $0.528 {\scriptstyle \pm 0.245}$ & $0.382 {\scriptstyle \pm 0.109}$ & $4.391 {\scriptstyle \pm 1.358}$ \\ 
& & KD & \textbf{32.489} & $\textbf{0.016} {\scriptstyle \bf \pm 0.020}$ & \textbf{392.336} & $\textbf{1.068} {\scriptstyle \bf \pm 0.202}$ & $\textbf{0.963} {\scriptstyle \bf \pm 0.052}$ & $\textbf{0.834} {\scriptstyle \bf \pm 0.058}$ & $\textbf{0.962} {\scriptstyle \bf \pm 0.180}$ & $\textbf{0.966} {\scriptstyle \bf \pm 0.046}$ & $\textbf{0.630} {\scriptstyle \bf \pm 0.045}$ & $\textbf{8.410} {\scriptstyle \bf \pm 0.934}$ \\ 
\hline

\multirow{10}{*}{\begin{tabular}[c]{@{}c@{}}LSUN\\Bedroom\end{tabular}} 
& \multirow{5}{*}{$\mathcal{N}(0,\rm{I})$} 
& SDE & 129.661 & $0.124 {\scriptstyle \pm 0.042}$ & 1158.029 & $3.681 {\scriptstyle \pm 0.197}$ & $0.981 {\scriptstyle \pm 0.030}$ & $0.393 {\scriptstyle \pm 0.148}$ & $0.751 {\scriptstyle \pm 0.116}$ & $0.868 {\scriptstyle \pm 0.101}$ & $0.605 {\scriptstyle \pm 0.027}$ & $8.189 {\scriptstyle \pm 0.474}$ \\ 
& & ODE & \underline{53.319} & $\underline{0.029 {\scriptstyle \pm 0.028}}$ & \underline{582.369} & $\underline{1.322 {\scriptstyle \pm 0.169}}$ & $0.995 {\scriptstyle \pm 0.019}$ & $\underline{0.739 {\scriptstyle \pm 0.113}}$ & $\underline{1.008 {\scriptstyle \pm 0.117}}$ & $\textbf{0.987} {\scriptstyle \bf \pm 0.029}$ & $0.689 {\scriptstyle \pm 0.028}$ & $9.791 {\scriptstyle \pm 0.559}$ \\ 
& & PG & 57.621 & $0.032 {\scriptstyle \pm 0.031}$ & 616.709 & $1.414 {\scriptstyle \pm 0.174}$ & $0.995 {\scriptstyle \pm 0.017}$ & $0.727 {\scriptstyle \pm 0.106}$ & $0.994 {\scriptstyle \pm 0.107}$ & $\underline{0.983 {\scriptstyle \pm 0.032}}$ & $0.687 {\scriptstyle \pm 0.026}$ & $9.784 {\scriptstyle \pm 0.529}$ \\ 
& & DF & 64.135 & $0.035 {\scriptstyle \pm 0.033}$ & 667.328 & $1.461 {\scriptstyle \pm 0.177}$ & $\underline{0.997 {\scriptstyle \pm 0.014}}$ & $0.732 {\scriptstyle \pm 0.119}$ & $0.961 {\scriptstyle \pm 0.102}$ & $0.976 {\scriptstyle \pm 0.038}$ & $\underline{0.698 {\scriptstyle \pm 0.027}}$ & $\underline{10.029 {\scriptstyle \pm 0.525}}$ \\ 
& & KD & \textbf{44.355} & $\textbf{0.021} {\scriptstyle \bf \pm 0.026}$ & \textbf{547.176} & $\textbf{1.150} {\scriptstyle \bf \pm 0.156}$ & $\textbf{0.999} {\scriptstyle \bf \pm 0.006}$ & $\textbf{0.787} {\scriptstyle \bf \pm 0.096}$ & $\textbf{1.011} {\scriptstyle \bf \pm 0.126}$ & $\underline{0.983 {\scriptstyle \pm 0.036}}$ & $\textbf{0.704} {\scriptstyle \bf \pm 0.026}$ & $\textbf{10.115} {\scriptstyle \bf \pm 0.595}$ \\ 
\cline{2-13}

& \multirow{5}{*}{EPS} 
& SDE & 131.653 & $0.126 {\scriptstyle \pm 0.042}$ & 1158.764 & $3.719 {\scriptstyle \pm 0.204}$ & $0.983 {\scriptstyle \pm 0.031}$ & $\underline{0.364 {\scriptstyle \pm 0.161}}$ & $0.762 {\scriptstyle \pm 0.140}$ & $\underline{0.855 {\scriptstyle \pm 0.113}}$ & $\underline{0.594 {\scriptstyle \pm 0.029}}$ & $\underline{8.016 {\scriptstyle \pm 0.505}}$ \\ 
& & ODE & \underline{68.845} & $\underline{0.033 {\scriptstyle \pm 0.033}}$ & 739.441 & $\underline{1.503 {\scriptstyle \pm 0.167}}$ & $\underline{0.997 {\scriptstyle \pm 0.016}}$ & $0.053 {\scriptstyle \pm 0.140}$ & $\underline{0.999 {\scriptstyle \pm 0.396}}$ & $0.623 {\scriptstyle \pm 0.189}$ & $0.291 {\scriptstyle \pm 0.110}$ & $3.290 {\scriptstyle \pm 1.108}$ \\ 
& & PG & 71.418 & $0.041 {\scriptstyle \pm 0.036}$ & \underline{735.096} & $1.713 {\scriptstyle \pm 0.178}$ & $0.993 {\scriptstyle \pm 0.025}$ & $0.114 {\scriptstyle \pm 0.169}$ & $0.956 {\scriptstyle \pm 0.351}$ & $0.732 {\scriptstyle \pm 0.171}$ & $0.411 {\scriptstyle \pm 0.102}$ & $4.745 {\scriptstyle \pm 1.316}$ \\ 
& & DF & 72.618 & $0.039 {\scriptstyle \pm 0.037}$ & 752.072 & $1.618 {\scriptstyle \pm 0.179}$ & $0.994 {\scriptstyle \pm 0.024}$ & $0.184 {\scriptstyle \pm 0.205}$ & $0.924 {\scriptstyle \pm 0.337}$ & $0.741 {\scriptstyle \pm 0.197}$ & $0.491 {\scriptstyle \pm 0.094}$ & $5.936 {\scriptstyle \pm 1.423}$ \\ 
& & KD & \textbf{37.958} & $\textbf{0.017} {\scriptstyle \bf \pm 0.023}$ & \textbf{534.631} & $\textbf{1.193} {\scriptstyle \bf \pm 0.157}$ & $\textbf{0.998} {\scriptstyle \bf \pm 0.015}$ & $\textbf{0.756} {\scriptstyle \bf \pm 0.117}$ & $\textbf{1.072} {\scriptstyle \bf \pm 0.140}$ & $\textbf{0.985} {\scriptstyle \bf \pm 0.037}$ & $\textbf{0.688} {\scriptstyle \bf \pm 0.028}$ & $\textbf{9.746} {\scriptstyle \bf \pm 0.593}$ \\ 
\hline

\multirow{10}{*}{\begin{tabular}[c]{@{}c@{}}LSUN\\Church\end{tabular}} 
& \multirow{5}{*}{$\mathcal{N}(0,\rm{I})$} 
& SDE & 130.170 & $0.125 {\scriptstyle \pm 0.043}$ & 1325.719 & $2.328 {\scriptstyle \pm 0.162}$ & $0.950 {\scriptstyle \pm 0.058}$ & $0.148 {\scriptstyle \pm 0.139}$ & $0.803 {\scriptstyle \pm 0.147}$ & $0.857 {\scriptstyle \pm 0.092}$ & $0.747 {\scriptstyle \pm 0.025}$ & $11.378 {\scriptstyle \pm 0.531}$ \\ 
& & ODE & \underline{45.211} & $\underline{0.022 {\scriptstyle \pm 0.027}}$ & \underline{951.505} & $1.156 {\scriptstyle \pm 0.134}$ & $0.983 {\scriptstyle \pm 0.038}$ & $\underline{0.632 {\scriptstyle \pm 0.204}}$ & $1.069 {\scriptstyle \pm 0.162}$ & $\underline{0.960 {\scriptstyle \pm 0.051}}$ & $0.826 {\scriptstyle \pm 0.020}$ & $13.138 {\scriptstyle \pm 0.384}$ \\ 
& & PG & 48.294 & $0.024 {\scriptstyle \pm 0.029}$ & 972.953 & $1.182 {\scriptstyle \pm 0.135}$ & $0.982 {\scriptstyle \pm 0.035}$ & $0.599 {\scriptstyle \pm 0.208}$ & $1.067 {\scriptstyle \pm 0.157}$ & $0.958 {\scriptstyle \pm 0.054}$ & $0.825 {\scriptstyle \pm 0.021}$ & $13.121 {\scriptstyle \pm 0.398}$ \\ 
& & DF & 48.542 & $0.023 {\scriptstyle \pm 0.028}$ & 968.826 & $\underline{1.153 {\scriptstyle \pm 0.138}}$ & $\underline{0.984 {\scriptstyle \pm 0.037}}$ & $0.615 {\scriptstyle \pm 0.214}$ & $\underline{1.080 {\scriptstyle \pm 0.160}}$ & $\underline{0.960 {\scriptstyle \pm 0.050}}$ & $\underline{0.828 {\scriptstyle \pm 0.022}}$ & $\underline{13.175 {\scriptstyle \pm 0.417}}$ \\ 
& & KD & \textbf{27.444} & $\textbf{0.009} {\scriptstyle \bf \pm 0.019}$ & \textbf{868.711} & $\textbf{1.009} {\scriptstyle \bf \pm 0.128}$ & $\textbf{0.993} {\scriptstyle \bf \pm 0.022}$ & $\textbf{0.729} {\scriptstyle \bf \pm 0.165}$ & $\textbf{1.121} {\scriptstyle \bf \pm 0.164}$ & $\textbf{0.978} {\scriptstyle \bf \pm 0.035}$ & $\textbf{0.832} {\scriptstyle \bf \pm 0.020}$ & $\textbf{13.301} {\scriptstyle \bf \pm 0.383}$ \\ 
\cline{2-13}

& \multirow{5}{*}{EPS} 
& SDE & 133.255 & $0.129 {\scriptstyle \pm 0.043}$ & 1330.279 & $2.322 {\scriptstyle \pm 0.159}$ & $0.953 {\scriptstyle \pm 0.050}$ & $\underline{0.139 {\scriptstyle \pm 0.126}}$ & $0.780 {\scriptstyle \pm 0.140}$ & $\underline{0.835 {\scriptstyle \pm 0.107}}$ & $\underline{0.743 {\scriptstyle \pm 0.026}}$ & $\underline{11.278 {\scriptstyle \pm 0.559}}$ \\ 
& & ODE & \underline{60.808} & $\underline{0.025 {\scriptstyle \pm 0.030}}$ & 1200.247 & $\underline{1.185 {\scriptstyle \pm 0.135}}$ & $0.973 {\scriptstyle \pm 0.095}$ & $0.003 {\scriptstyle \pm 0.020}$ & $\textbf{1.112} {\scriptstyle \bf \pm 0.562}$ & $0.678 {\scriptstyle \pm 0.227}$ & $0.360 {\scriptstyle \pm 0.112}$ & $4.136 {\scriptstyle \pm 1.302}$ \\ 
& & PG & 63.479 & $0.032 {\scriptstyle \pm 0.033}$ & 1125.040 & $1.279 {\scriptstyle \pm 0.142}$ & $0.979 {\scriptstyle \pm 0.064}$ & $0.038 {\scriptstyle \pm 0.118}$ & $1.090 {\scriptstyle \pm 0.468}$ & $0.756 {\scriptstyle \pm 0.195}$ & $0.504 {\scriptstyle \pm 0.119}$ & $6.234 {\scriptstyle \pm 1.803}$ \\ 
& & DF & 65.342 & $0.031 {\scriptstyle \pm 0.033}$ & \underline{1093.307} & $1.249 {\scriptstyle \pm 0.142}$ & $\underline{0.981 {\scriptstyle \pm 0.048}}$ & $0.068 {\scriptstyle \pm 0.135}$ & $\underline{1.098 {\scriptstyle \pm 0.363}}$ & $0.826 {\scriptstyle \pm 0.142}$ & $0.613 {\scriptstyle \pm 0.084}$ & $8.128 {\scriptstyle \pm 1.451}$ \\ 
& & KD & \textbf{27.237} & $\textbf{0.010} {\scriptstyle \bf \pm 0.021}$ & \textbf{876.415} & $\textbf{1.036} {\scriptstyle \bf \pm 0.128}$ & $\textbf{0.988} {\scriptstyle \bf \pm 0.026}$ & $\textbf{0.658} {\scriptstyle \bf \pm 0.169}$ & $1.089 {\scriptstyle \pm 0.165}$ & $\textbf{0.968} {\scriptstyle \bf \pm 0.049}$ & $\textbf{0.826} {\scriptstyle \bf \pm 0.017}$ & $\textbf{13.190} {\scriptstyle \bf \pm 0.319}$ \\ 
\hline
\end{tabular}%
}
\end{table*}

\begin{corollary}\label{cor_update}
For a small time increment $\Delta t>0$, the Euler transport map $T_t(x)=x+\Delta t\, v_t^{\mathrm{KD}}(x)$ approximated with the empirical RKHS-restricted direction $\hat{v}_t^{\mathrm{KD}}$ induces the discretized particle update 
\begin{equation}
\begin{aligned}
\label{eq:kd_update}
    x^i_{t+\Delta t} & = x^i_t + \Delta t\,\hat{v}_t^{\mathrm{KD}}(x^i_t)~, \quad \text{where} \\
    \hspace{-.5em} \hat{v}_t^{\mathrm{KD}}(x^i_t) & = \frac{1}{N}\sum_{j=1}^N\Big[k(x^j_t,x^i_t)r_t(x^j_t) + c_t\nabla_{x^j} k(x^j_t, x^i_t) \Big]~. 
\end{aligned}
\end{equation}
The resulting particle update transports the empirical distribution according to $\hat q_{t+\Delta t}= (\mathrm{id}+\Delta t\,\hat{v}_t^{\mathrm{KD}})_\#\hat q_t$, yielding a deterministic particle-based approximation of the marginal density evolution of the reverse-time diffusion.
\end{corollary}

As in SVGD, the kernel derivative term $c_t\nabla k(x',\cdot)$ in Equation~\eqref{eq:v_kd} provides a deterministic RKHS representation of $-c_t\nabla\log q_t$ in Equation \eqref{eq:kernelize1}.
From the perspective of reverse-time SDE, the vector field $-c_t\nabla\log q_t$ corresponds to the diffusion term in Equation \eqref{eq:reverse_sde_increasing_time}. 
In the Euler–Maruyama discretization, the diffusion term is realized through the stochastic increment $g(T-t)\sqrt{\Delta t} \xi^i$ where $\xi^i\sim\mathcal{N}(0,\rm{I})$.
In contrast, the proposed KD update introduces the deterministic kernel derivative increment $\frac{c_t}{N}\sum_{j=1}^N\nabla_{x_t^j}k(x_t^j,x_t^i)\Delta t$ in Equation \eqref{eq:kd_update}, which promotes particle dispersion through repulsive interactions for kernels such as the RBF kernel. 
This allows particles to evolve through coordinated deterministic interactions without injecting additional noise during sampling.
The KD sampling procedure for pretrained diffusion models is presented in Algorithm~\ref{alg:kd-sampler}.

\section{Experiments}\label{sec:experiments}

We compare the proposed method (KD) with the standard samplers (SDE, ODE) and two representative particle-based methods for improving sample-efficient diversity: Particle Guidance (PG) \cite{ICLR2024_612a7948}, which introduces a time-dependent joint-particle potential into diffusion sampling, and DiverseFlow (DF) \cite{morshed2025diverseflow}, which couples flow trajectories through a determinantal point process (DPP)-based diversity objective.
These comparisons allow us to examine how different particle-interaction mechanisms affect sample diversity and distributional fidelity under limited sample budgets.
Our evaluation focuses on \textit{within-batch} trajectory coupling, rather than initial-noise optimization or sample selection. 
Detailed experimental settings, ablation studies, and additional results are provided in Appendix B.

\begin{figure*}[!tp]
    \centering
    \setlength{\tabcolsep}{2pt}
    \begin{tabular}{
        @{}
        >{\centering\arraybackslash}m{0.035\textwidth}
        @{\hspace{0.5em}}
        *{4}{>{\centering\arraybackslash}m{0.225\textwidth}}
        @{}
    }
        & \text{ODE}
        & \text{PG}
        & \text{DF}
        & \text{KD}
        \\[0.4em]
        \rotatebox{90}{\text{CelebAHQ}}
        & \includegraphics[width=\linewidth]{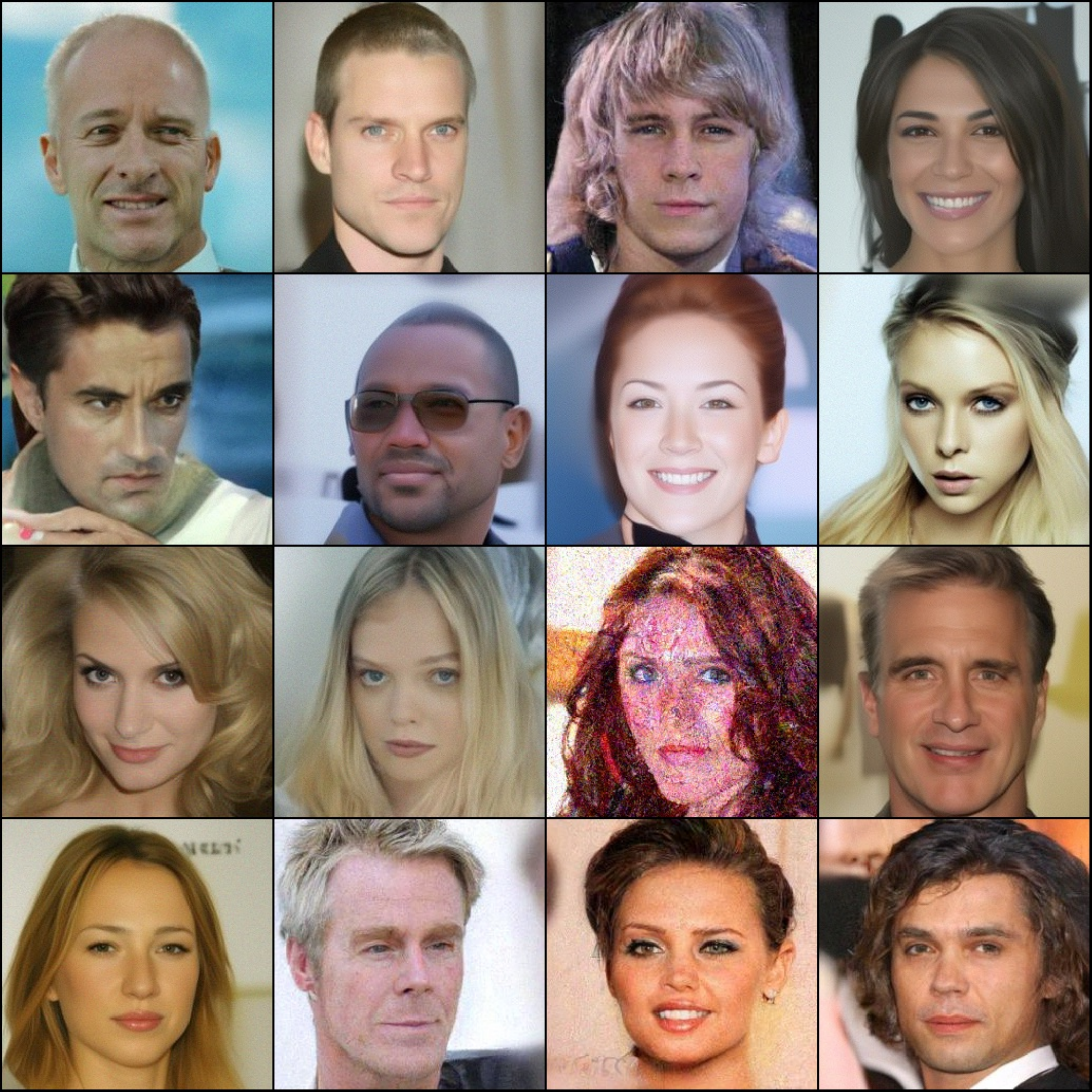}
        & \includegraphics[width=\linewidth]{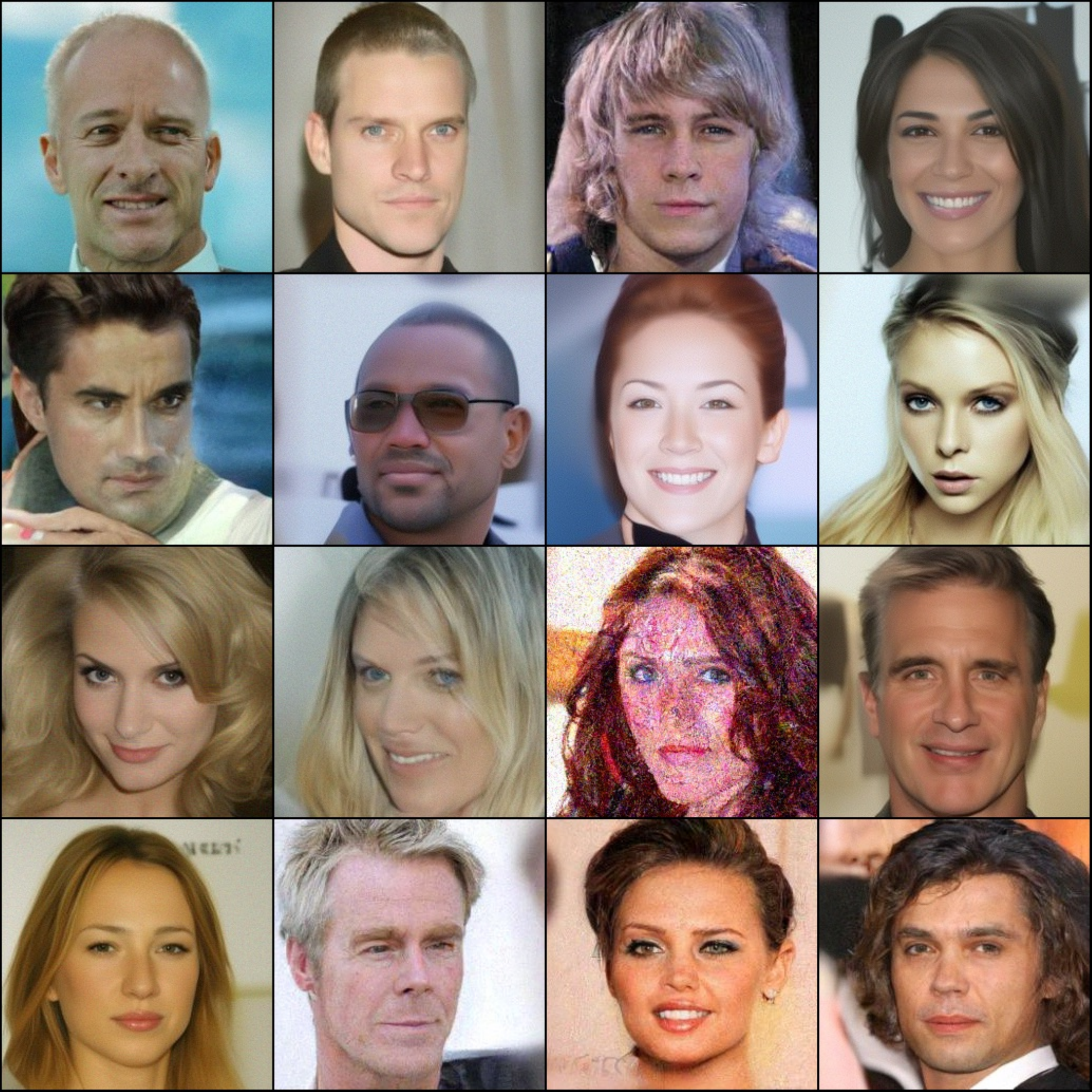}
        & \includegraphics[width=\linewidth]{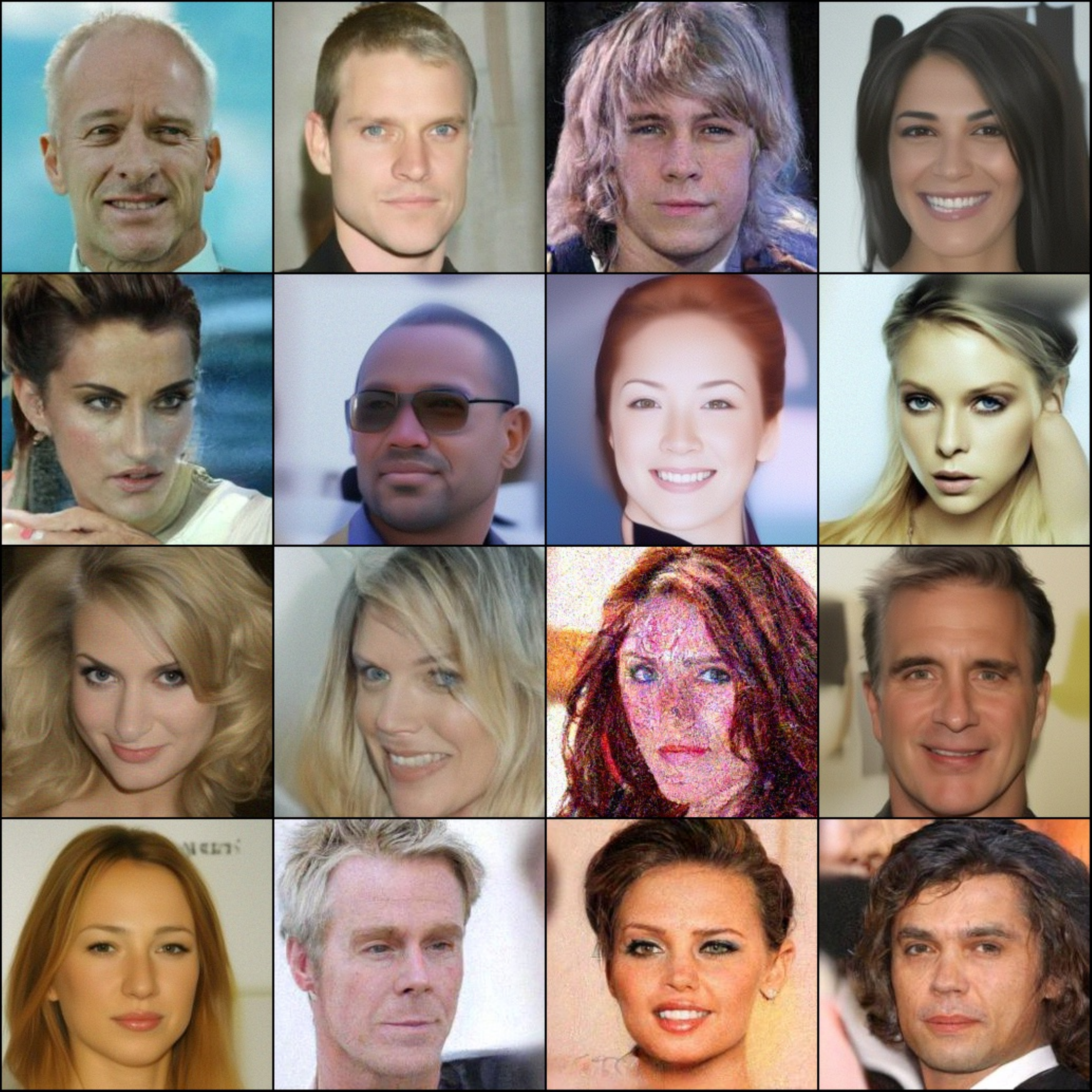}
        & \includegraphics[width=\linewidth]{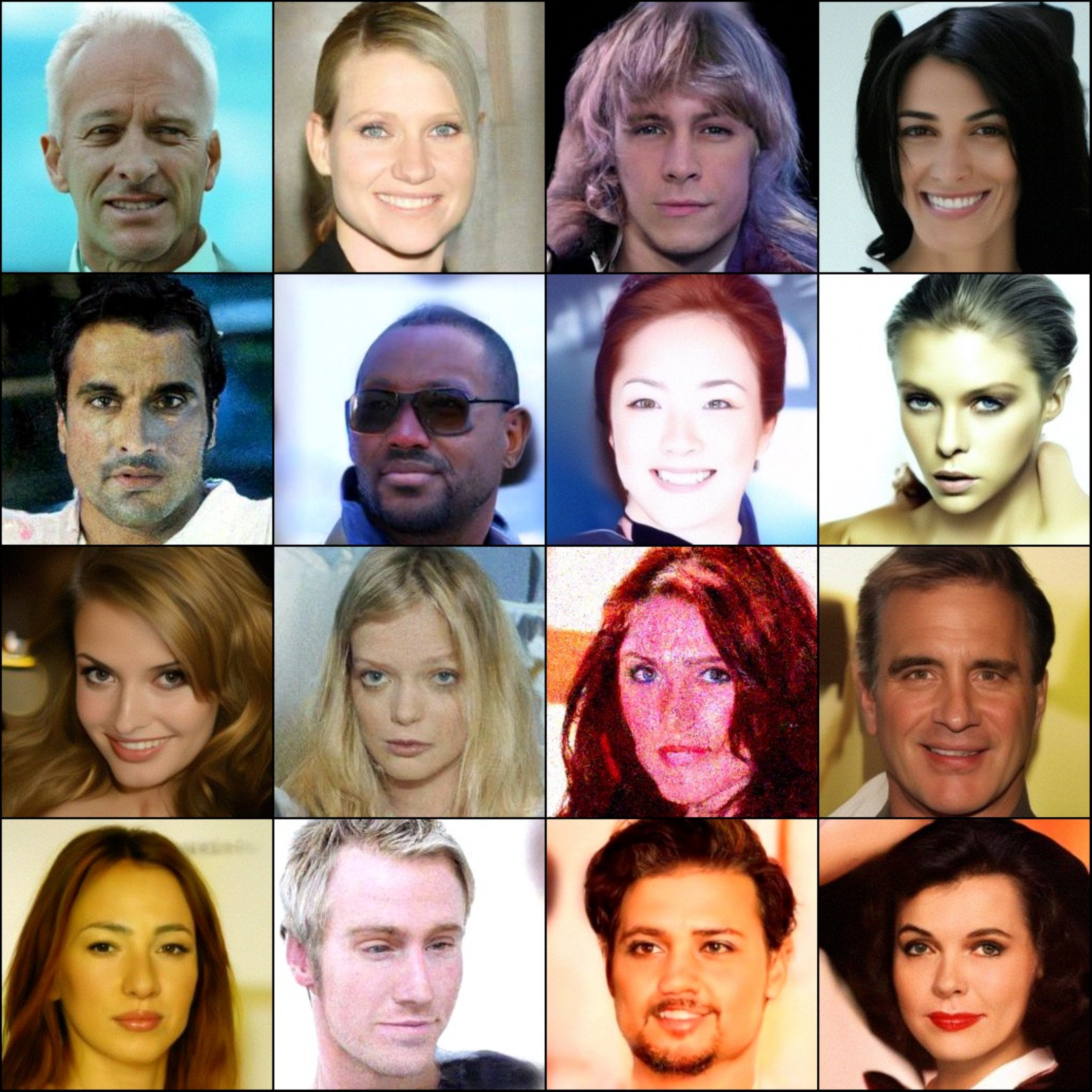}
        \\[0.6em]
        \rotatebox{90}{\text{LSUN Bedroom}}
        & \includegraphics[width=\linewidth]{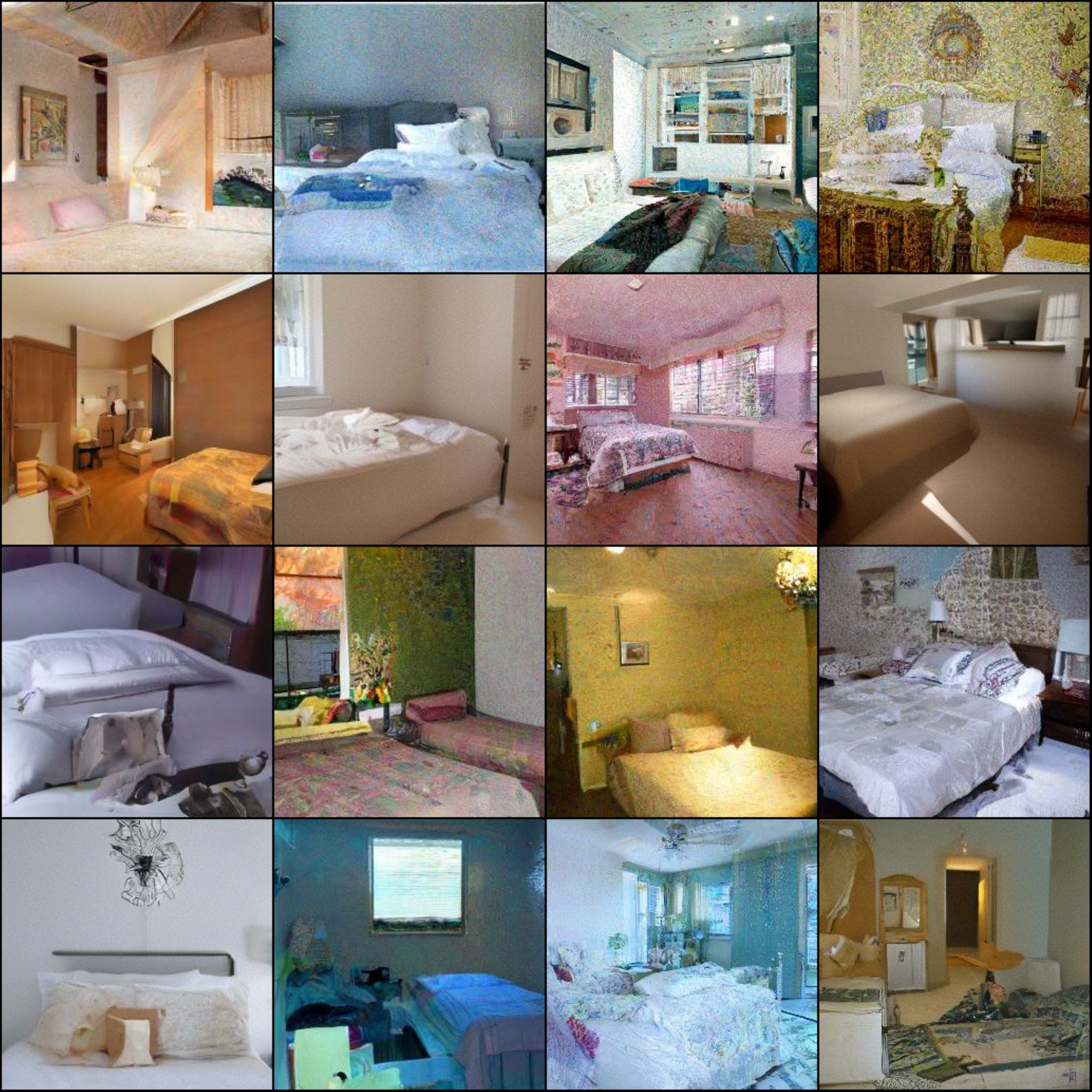}
        & \includegraphics[width=\linewidth]{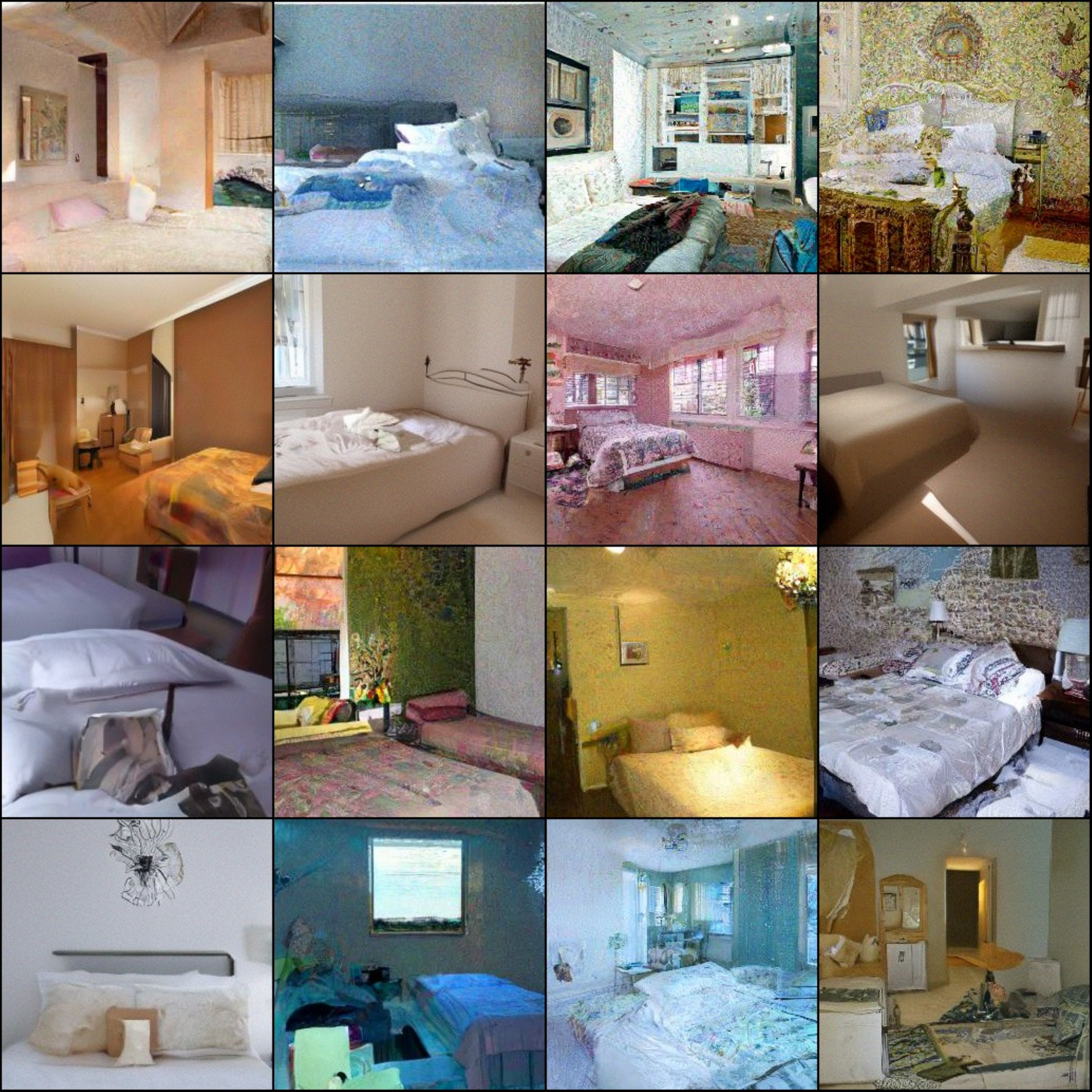}
        & \includegraphics[width=\linewidth]{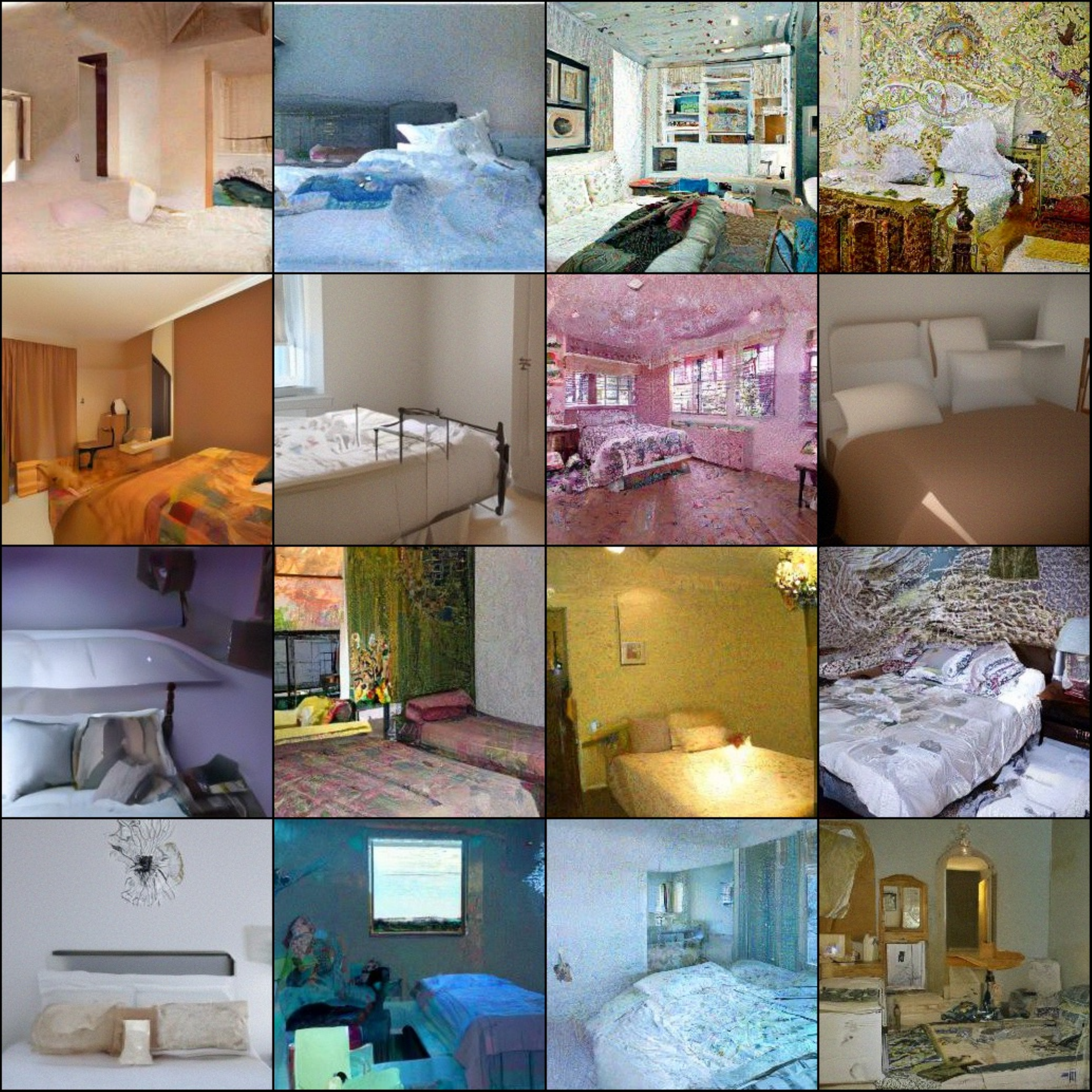}
        & \includegraphics[width=\linewidth]{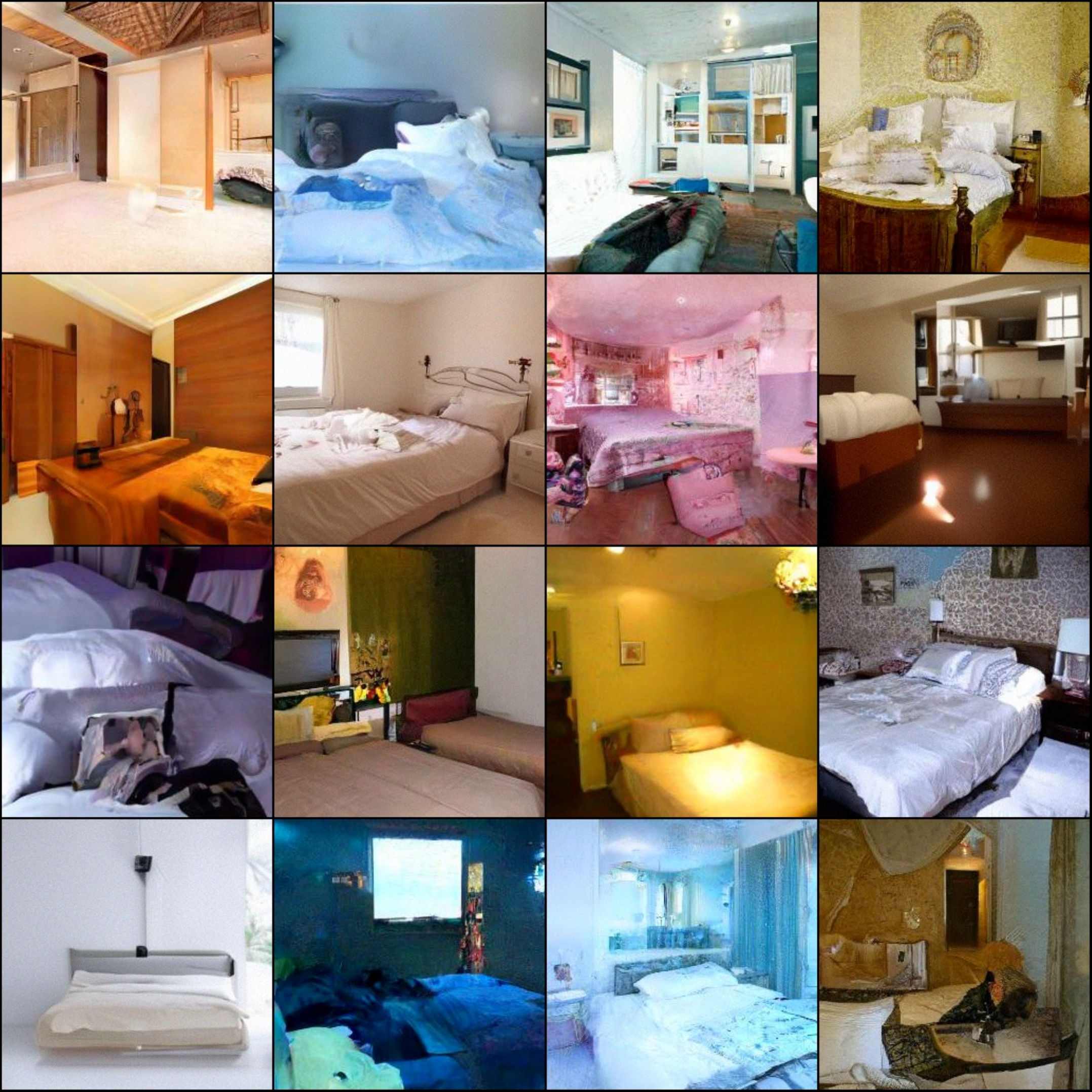}
        \\[0.6em]
        \rotatebox{90}{\text{LSUN Church}}
        & \includegraphics[width=\linewidth]{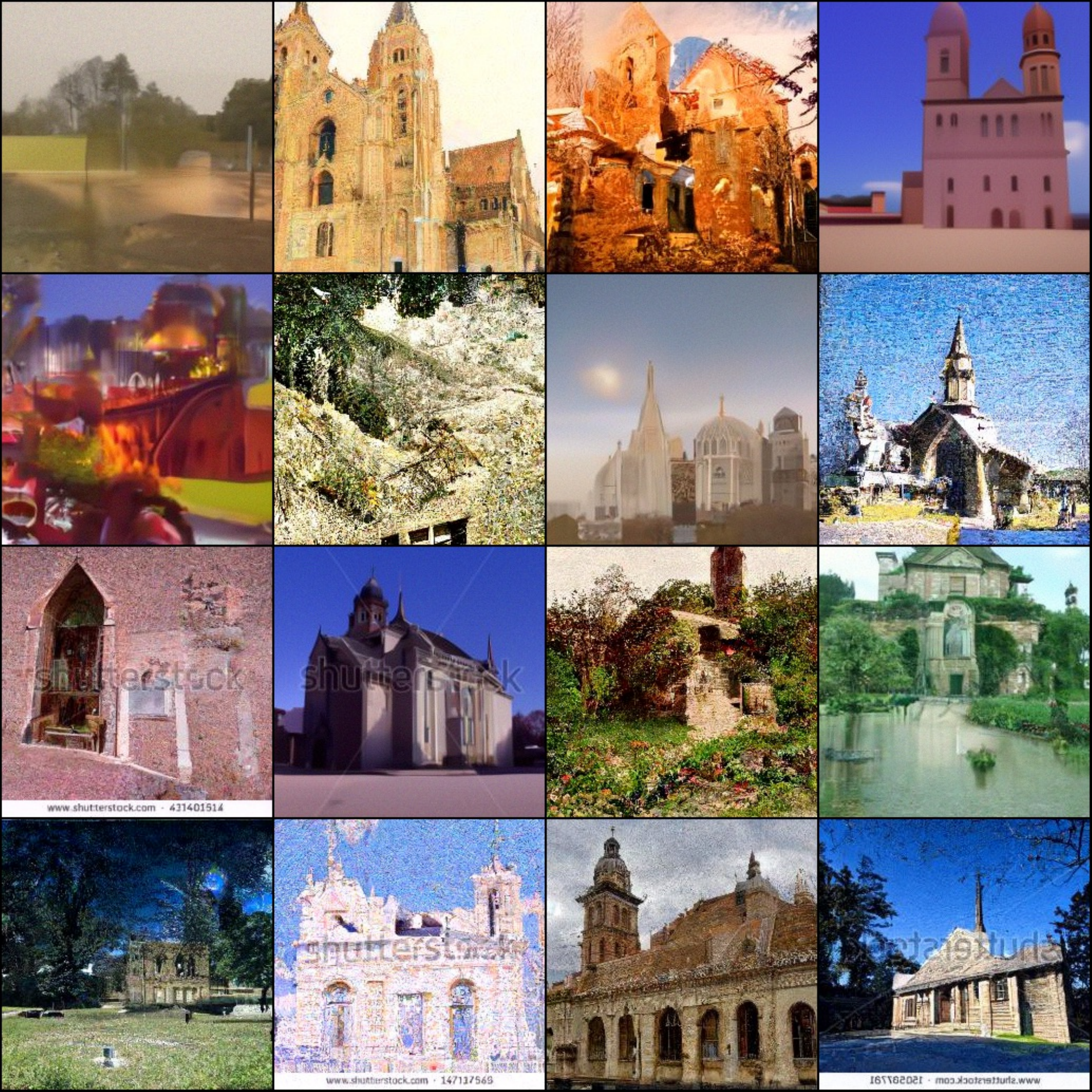}
        & \includegraphics[width=\linewidth]{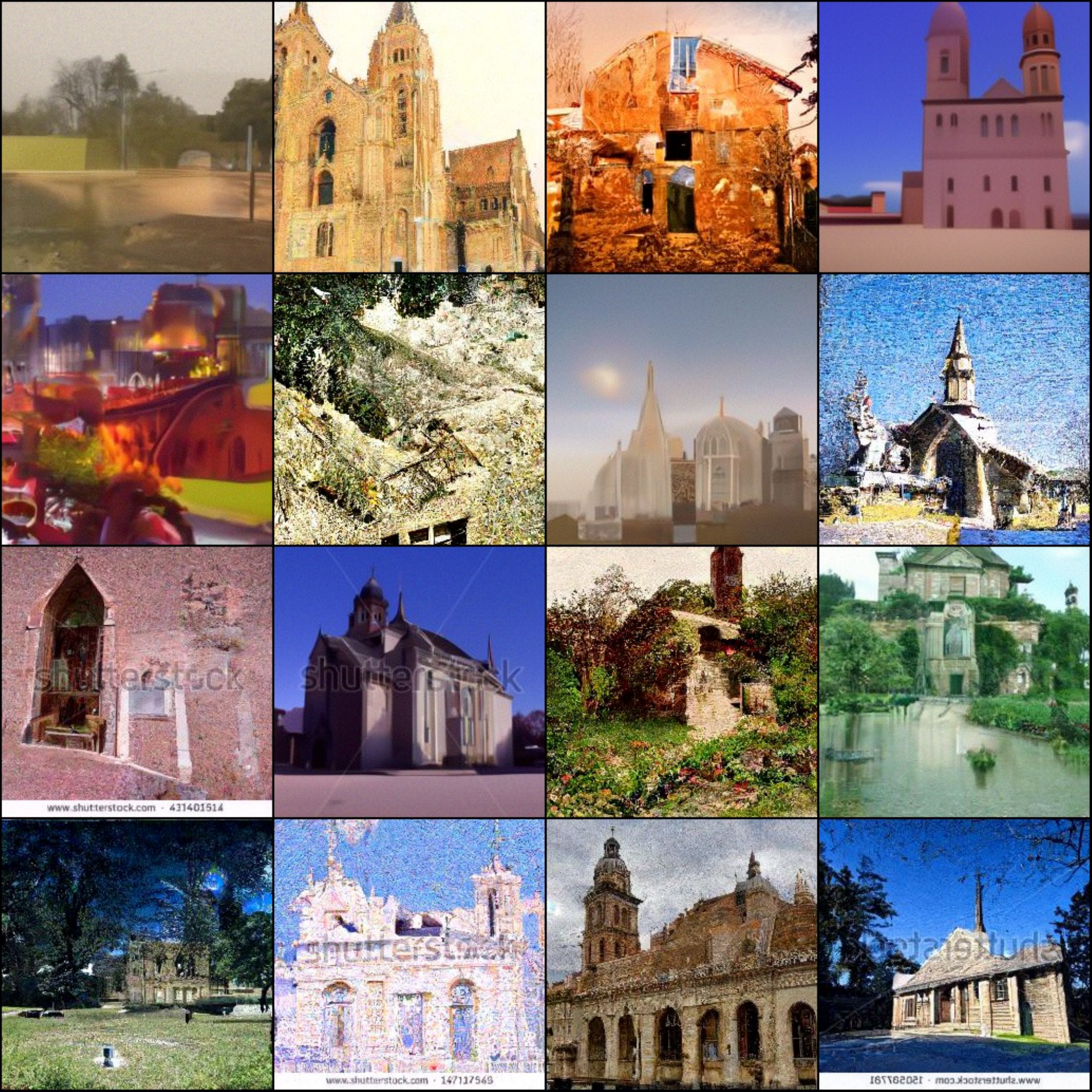}
        & \includegraphics[width=\linewidth]{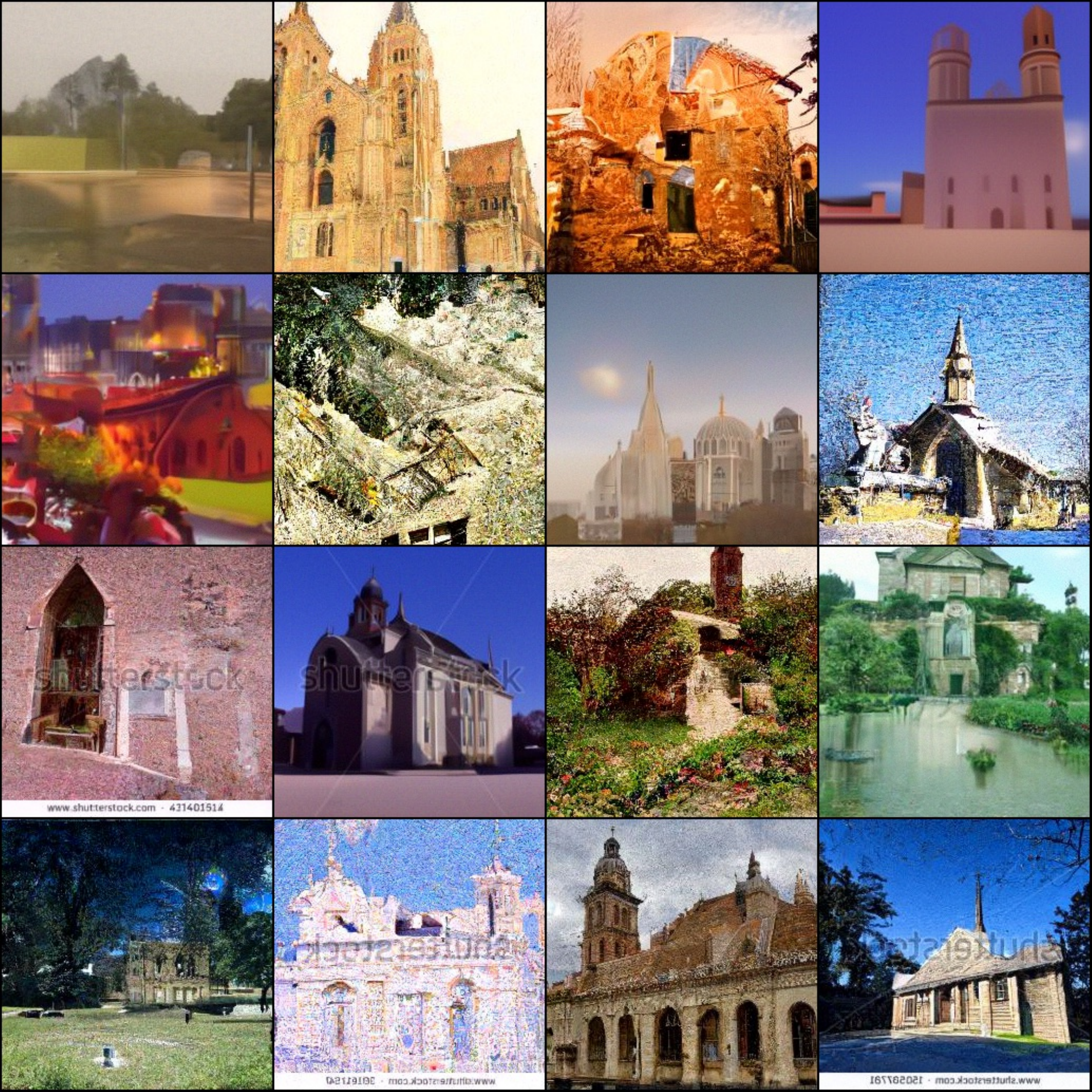}
        & \includegraphics[width=\linewidth]{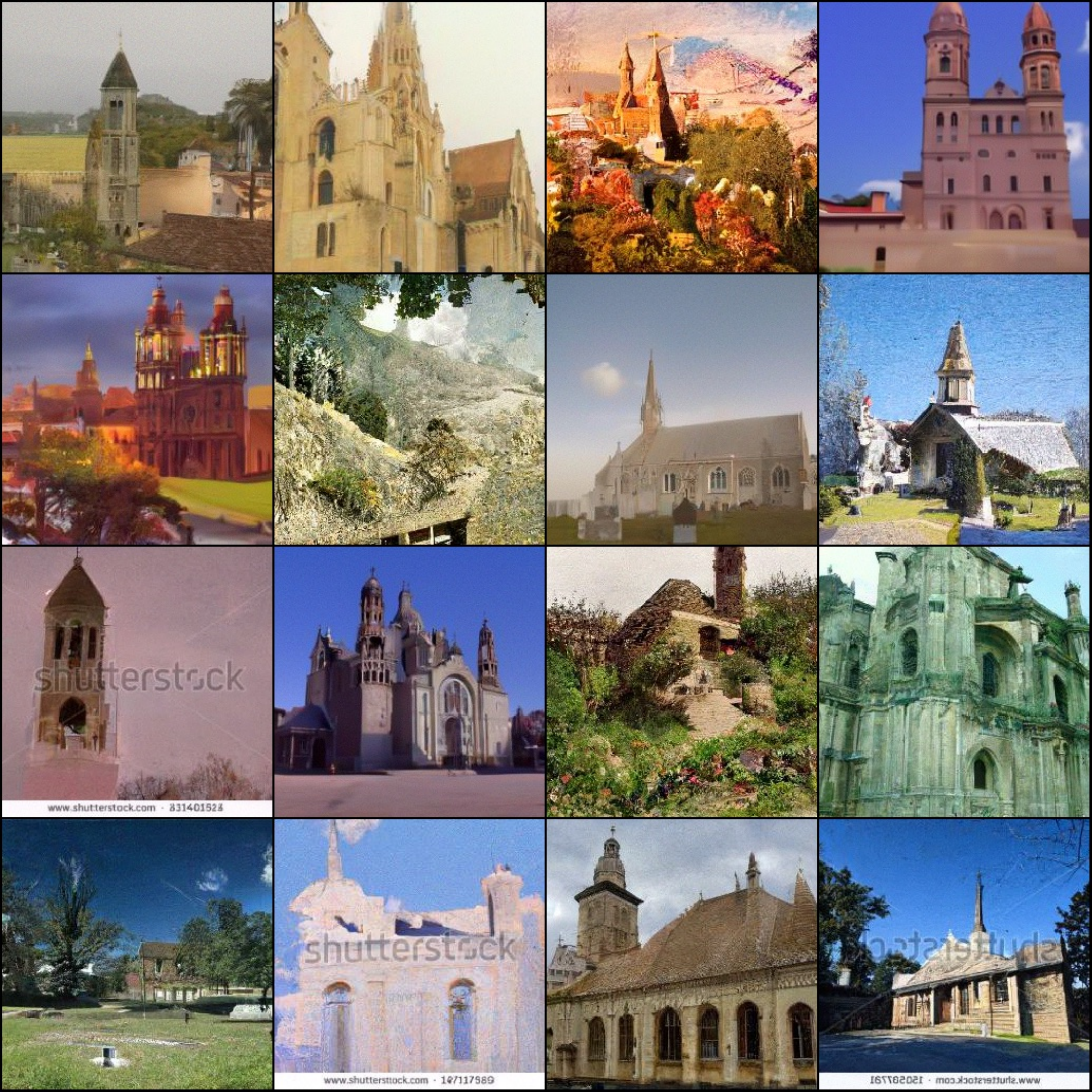}
    \end{tabular}
    \caption{Unconditional generation samples with the standard initialization setting $\mathcal{N}(0,\rm{I})$ on CelebAHQ, LSUN Bedroom, and LSUN Church.}
    \label{fig:init-uncond-generation-samples}
\end{figure*}

\subsection{Synthetic Experiment}\label{subsec:synthetic}

To evaluate whether the sampling methods produce representative samples from complex multi-modal distributions, we follow the synthetic experiments \cite{ICLR2024_612a7948} and \cite{morshed2025diverseflow}.
We consider Gaussian mixtures with ten Gaussians and non-uniform mixture weights to examine whether the sampling methods can effectively capture both dominant and weak modes under limited sampling budgets.
Following the kernel setting of \cite{ICLR2024_612a7948}, we employ two types of RBF kernels, namely Euclidean RBF and Radial RBF, with kernel hyper-parameters tuned separately for each setting.
We adopt the variance-exploding diffusion formulation of \cite{Song2021}, with the exact score at each noise level computed analytically from the known target distribution.

Figure~\ref{fig:mode-counting-2d-examples} qualitatively illustrates the mode-capturing behavior of the sample-efficient samplers, together with the target distributions.
The first target distribution, denoted as \textit{Target-1}, consists of alternating dominant and weak modes.
For this distribution, DF fails to adequately capture the weak modes under both kernels, while PG misses several modes with the Euclidean RBF kernel.
In contrast, the proposed KD covers more modes under the Euclidean RBF kernel and achieves strong mode coverage with the Radial RBF kernel.
The second target distribution, referred to as \textit{Target-2}, contains dominant modes concentrated in one region.
For this distribution, KD again demonstrates superior mode coverage compared to PG and DF under the Euclidean RBF kernel.
With the Radial RBF kernel, both PG and KD exhibit substantial improvements, achieving nearly complete mode coverage, whereas DF continues to miss several modes.

Table~\ref{tab:t1-mode-counting} provides quantitative results for the synthetic experiments.
For a more detailed analysis, we introduce two types of performance metrics: (1) \textit{assigned modes}, which counts the number of distinct modes by assigning each generated sample to its closest mode; and (2) \textit{$p$\%-mode}, which counts the number of modes for which at least one generated sample lies within the region defined by the $p$\% chi-squared threshold around the mode.
The second metric distinguishes actual mode coverage from nearest-mode assignment, which may count modes even when the assigned samples lie far from them.
Consistent with the qualitative results, KD achieves the highest mean mode counts under the Euclidean RBF kernel, while both PG and KD exhibit substantial improvements with the Radial RBF kernel.
Although PG achieves slightly higher assigned-mode counts with the Radial RBF kernel, its mode counts decrease under the proximity criteria, whereas those of KD remain nearly unchanged.
This stability is consistent with the complementary roles of the two terms in Equation \eqref{eq:kd_update}, where the kernel derivative encourages sample dispersion while the kernel-smoothed drift guides samples toward high-density regions. 
Notably, KD achieves the highest mean mode counts under both the 95\% and 99\% criteria across all target distributions and kernel settings.
These results demonstrate the effectiveness of KD in capturing diverse modes while keeping samples close to the target modes.

\begin{figure*}[!tp]
    \centering
    \setlength{\tabcolsep}{2pt}
    \begin{tabular}{
        @{}
        >{\centering\arraybackslash}m{0.035\textwidth}
        @{\hspace{0.5em}}
        *{4}{>{\centering\arraybackslash}m{0.225\textwidth}}
        @{}
    }
        & \text{ODE}
        & \text{PG}
        & \text{DF}
        & \text{KD}
        \\[0.4em]
        \rotatebox{90}{\text{CelebAHQ}}
        & \includegraphics[width=\linewidth]{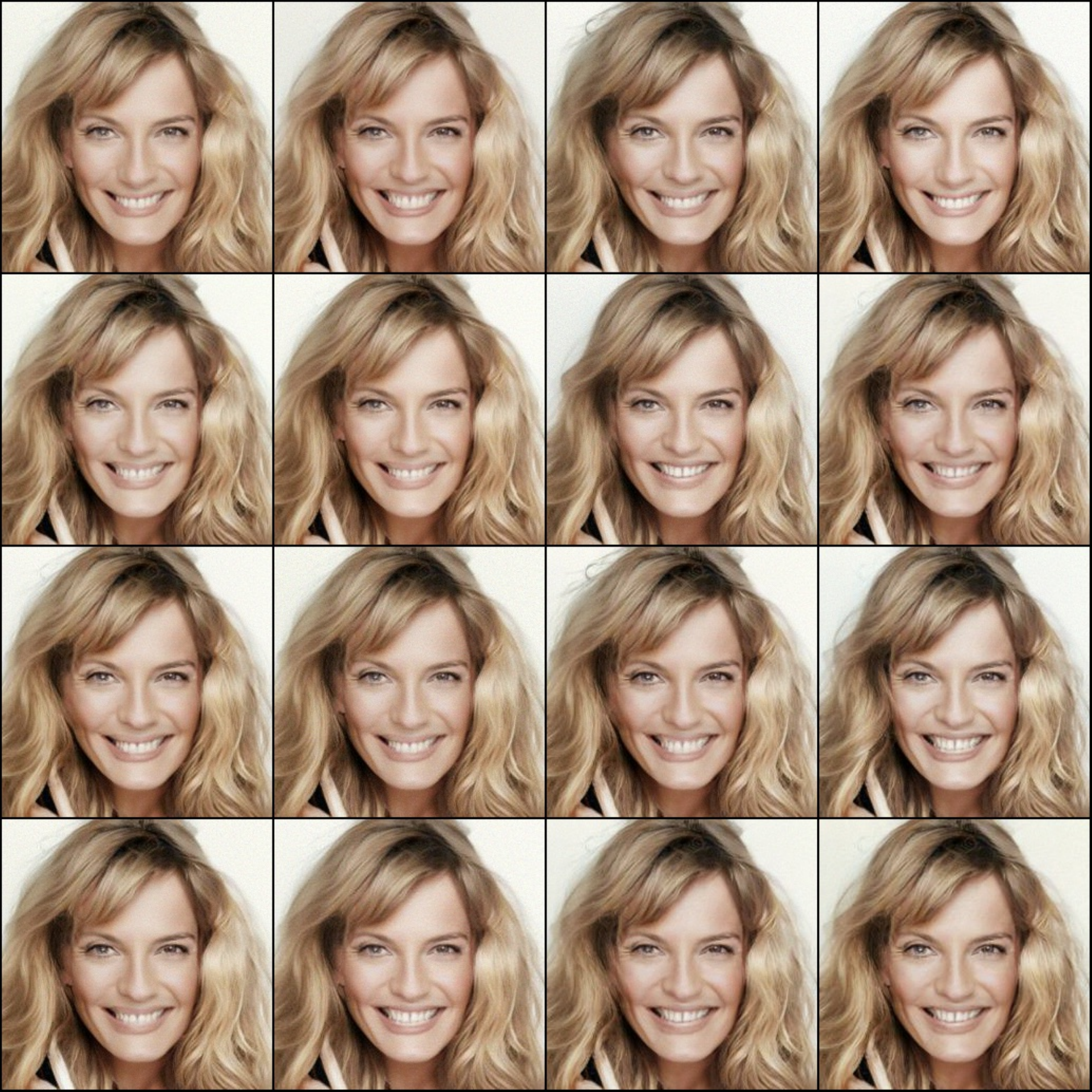}
        & \includegraphics[width=\linewidth]{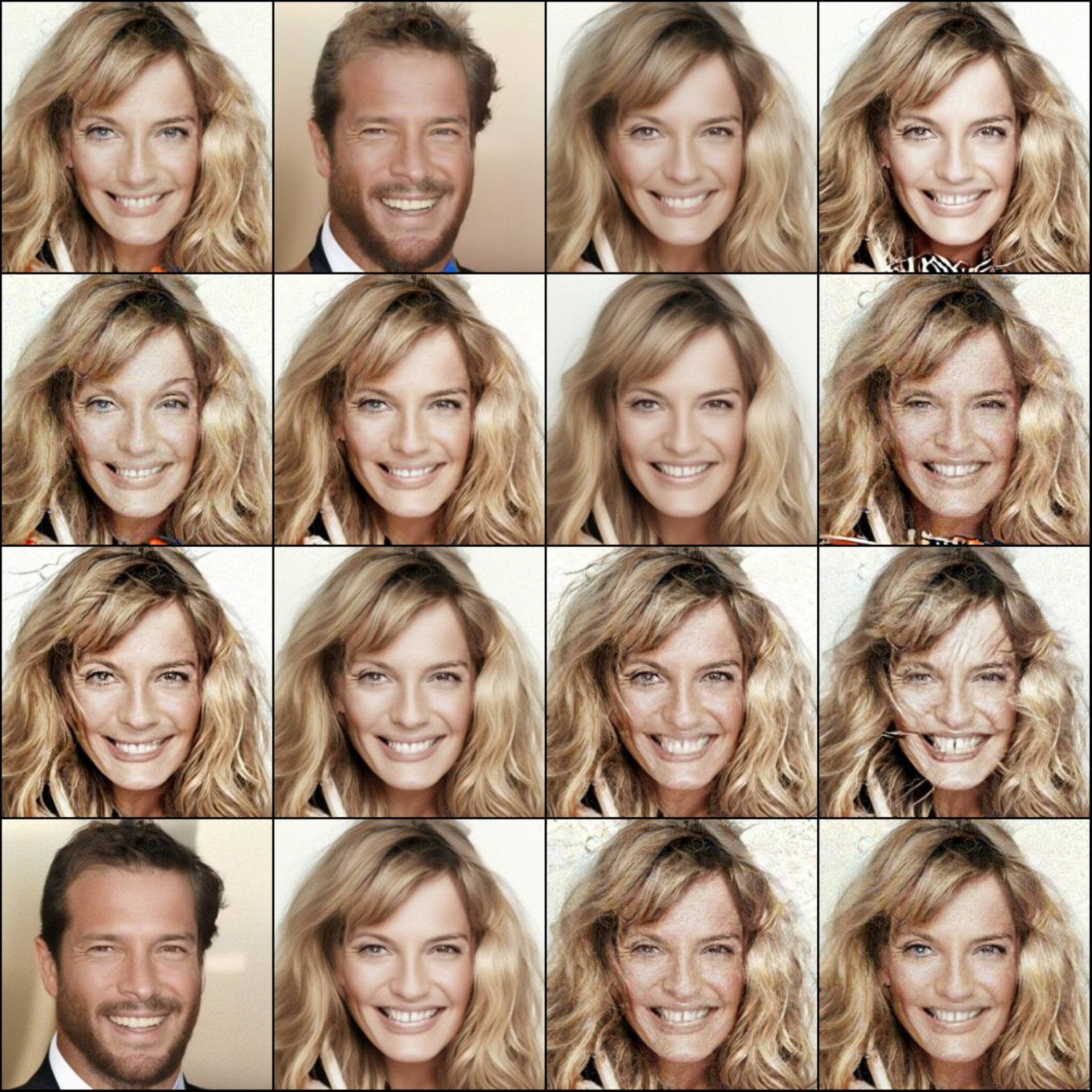}
        & \includegraphics[width=\linewidth]{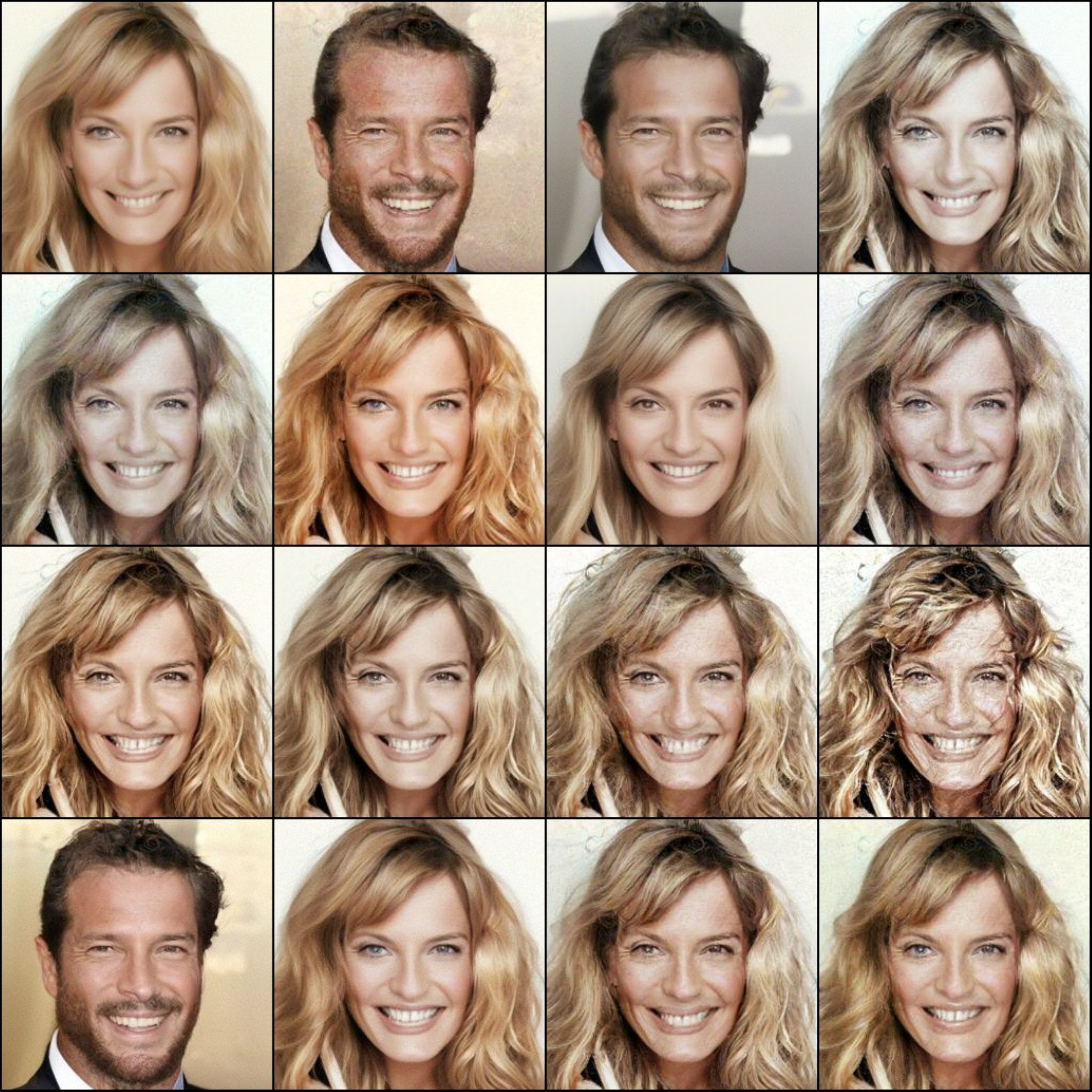}
        & \includegraphics[width=\linewidth]{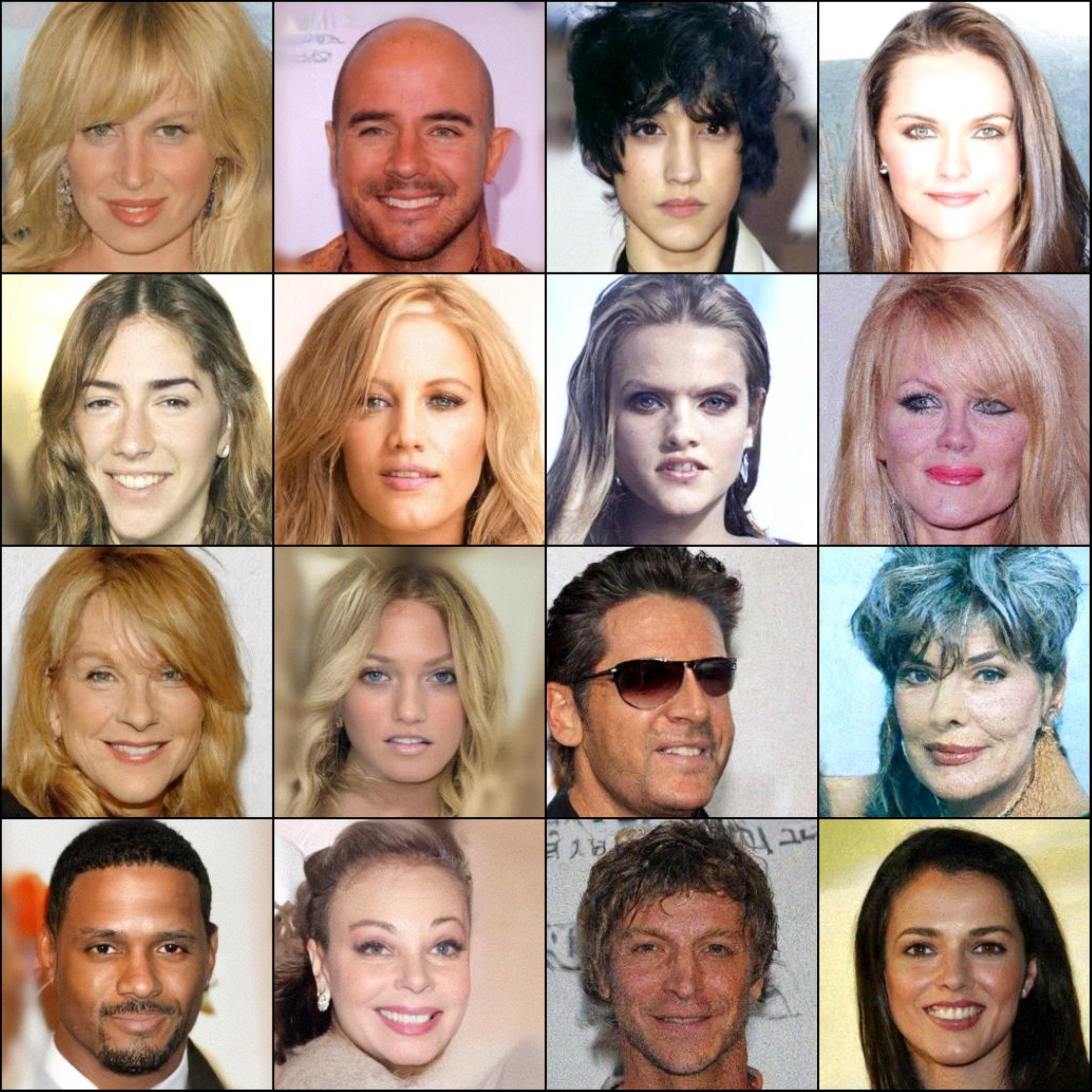}
        \\[0.6em]
        \rotatebox{90}{\text{LSUN Bedroom}}
        & \includegraphics[width=\linewidth]{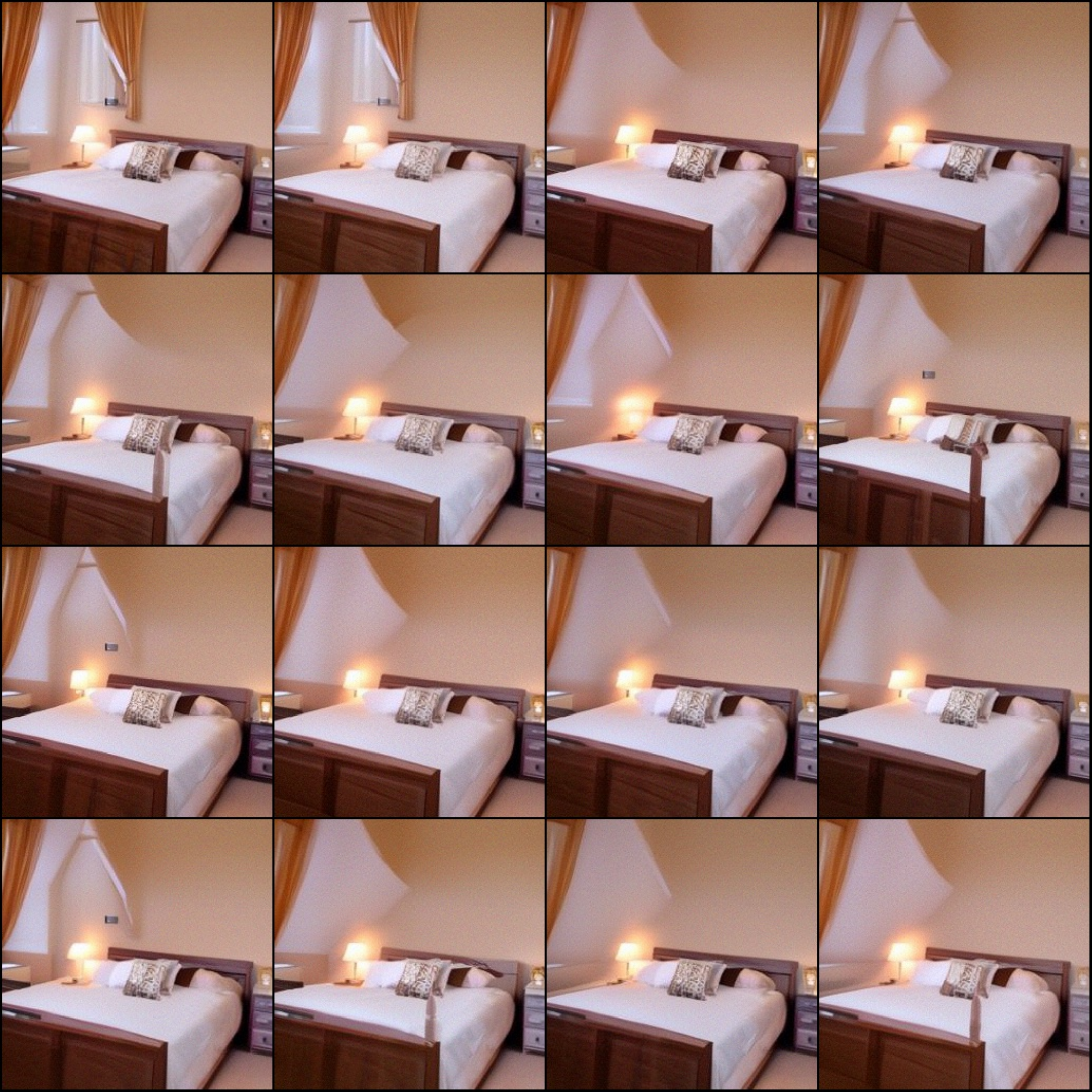}
        & \includegraphics[width=\linewidth]{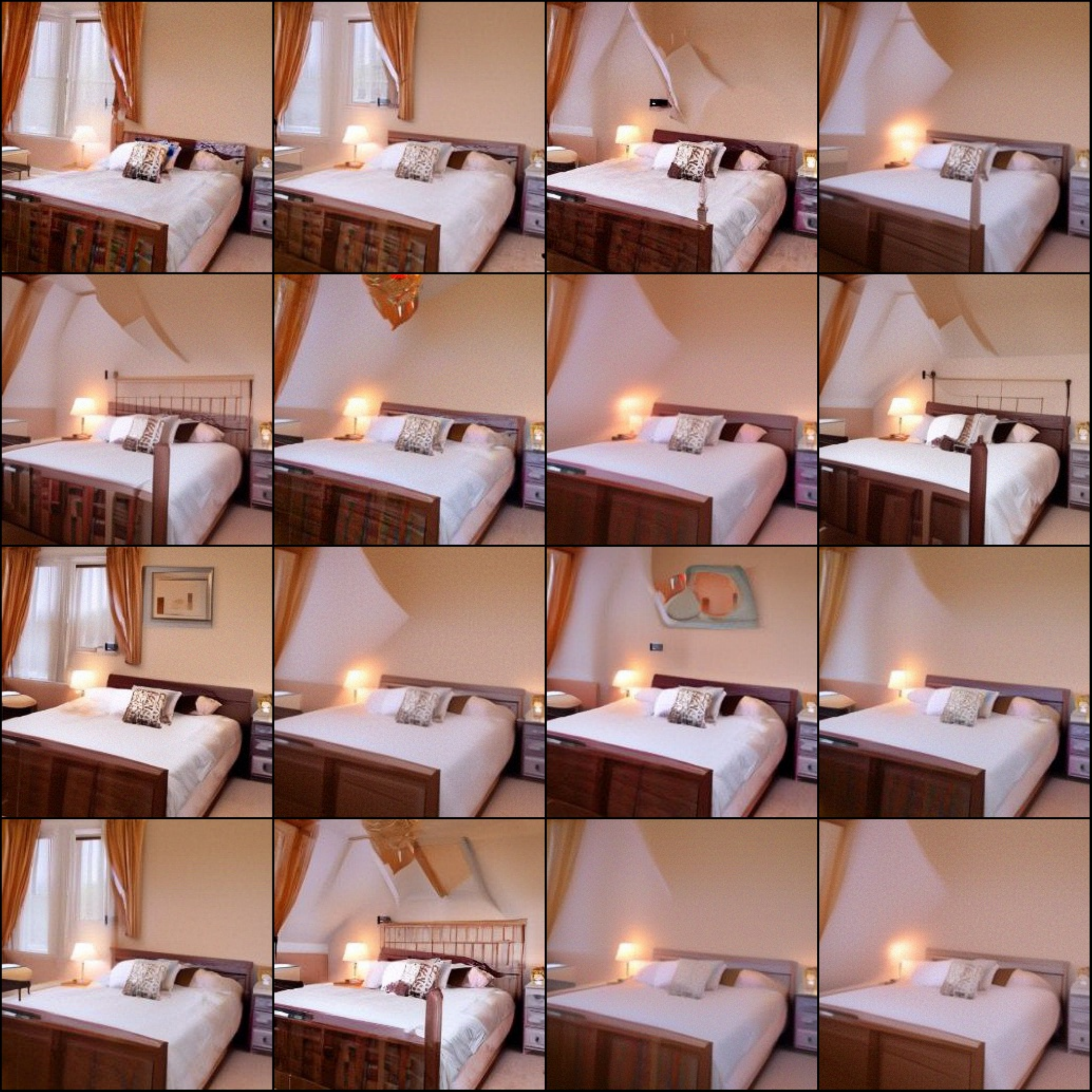}
        & \includegraphics[width=\linewidth]{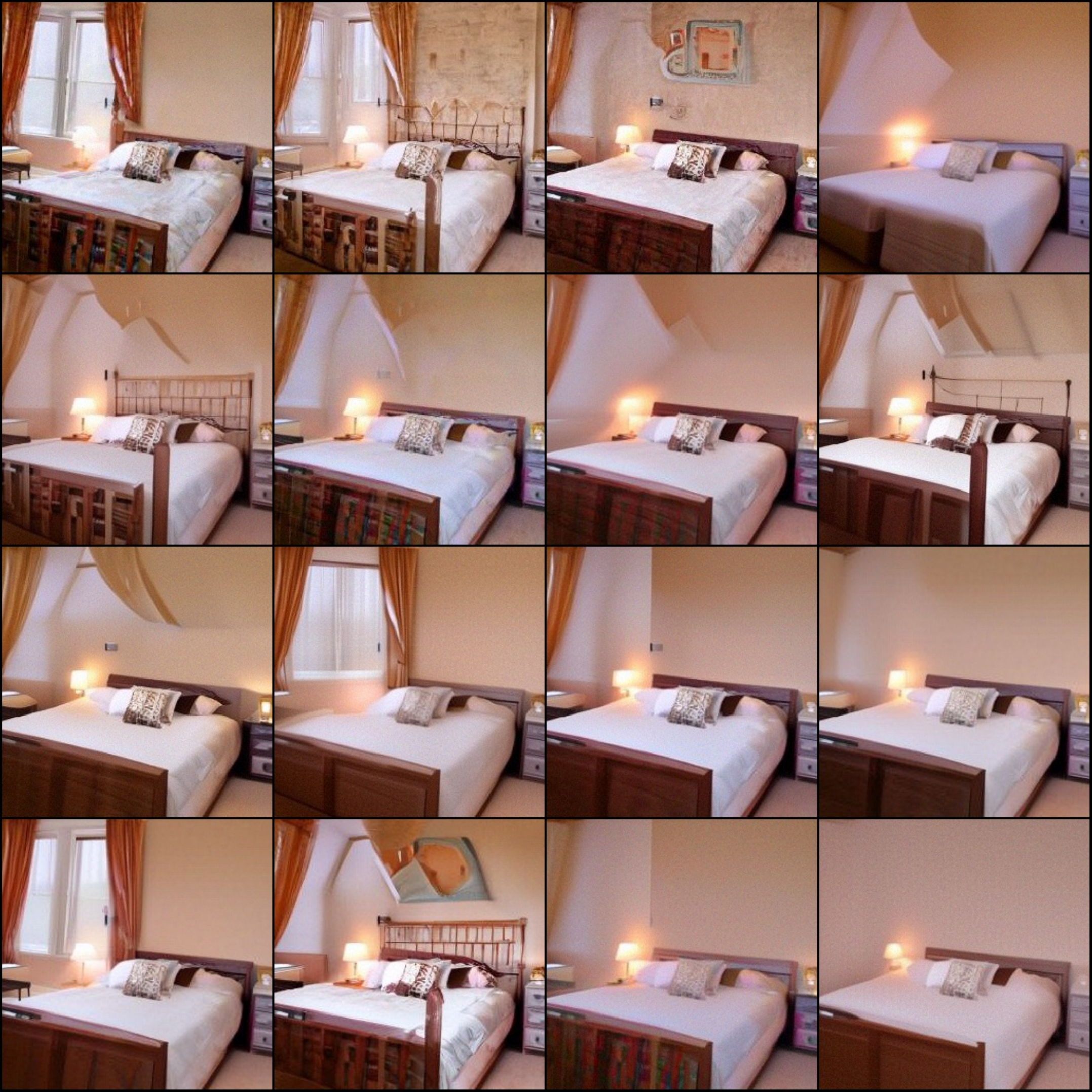}
        & \includegraphics[width=\linewidth]{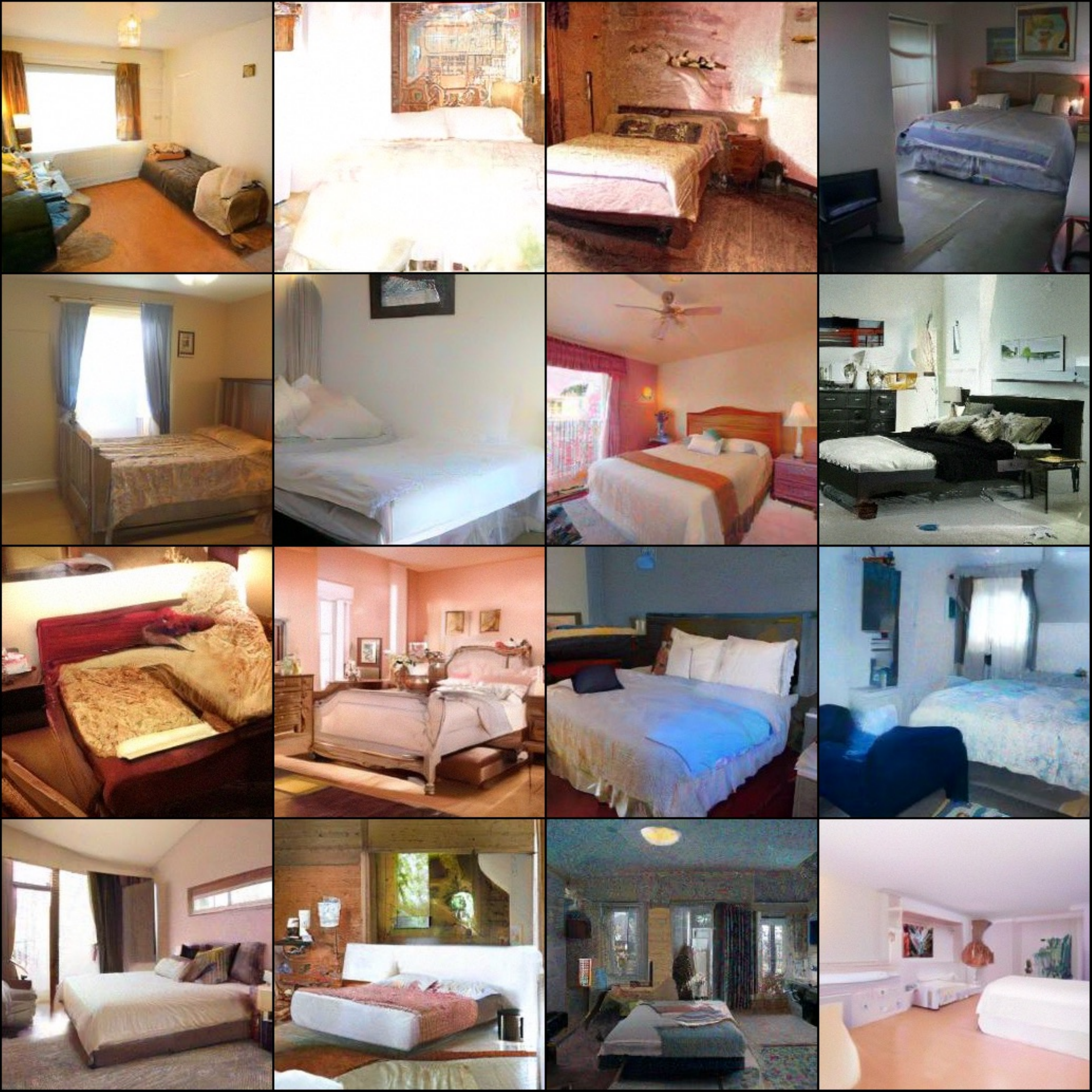}
        \\[0.6em]
        \rotatebox{90}{\text{LSUN Church}}
        & \includegraphics[width=\linewidth]{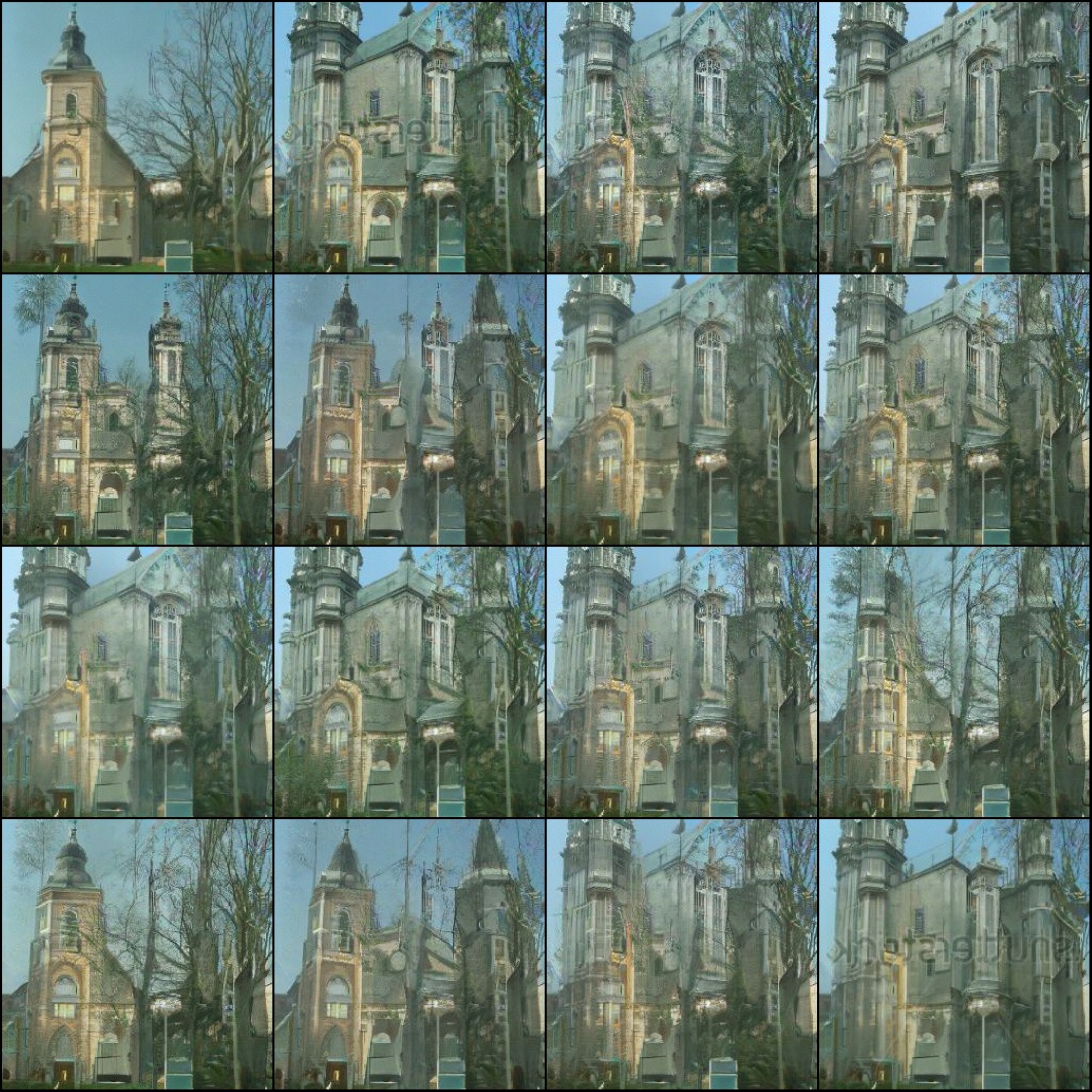}
        & \includegraphics[width=\linewidth]{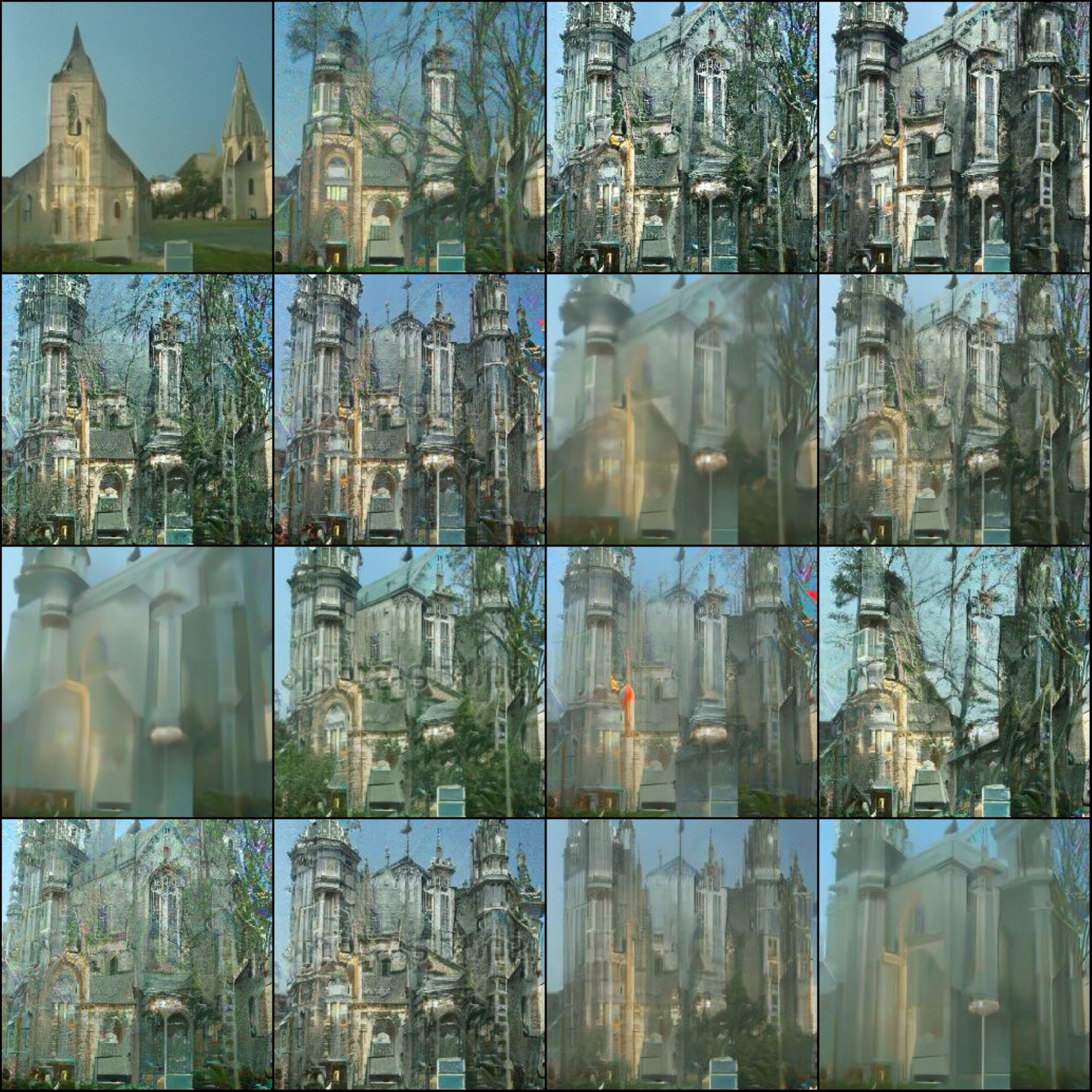}
        & \includegraphics[width=\linewidth]{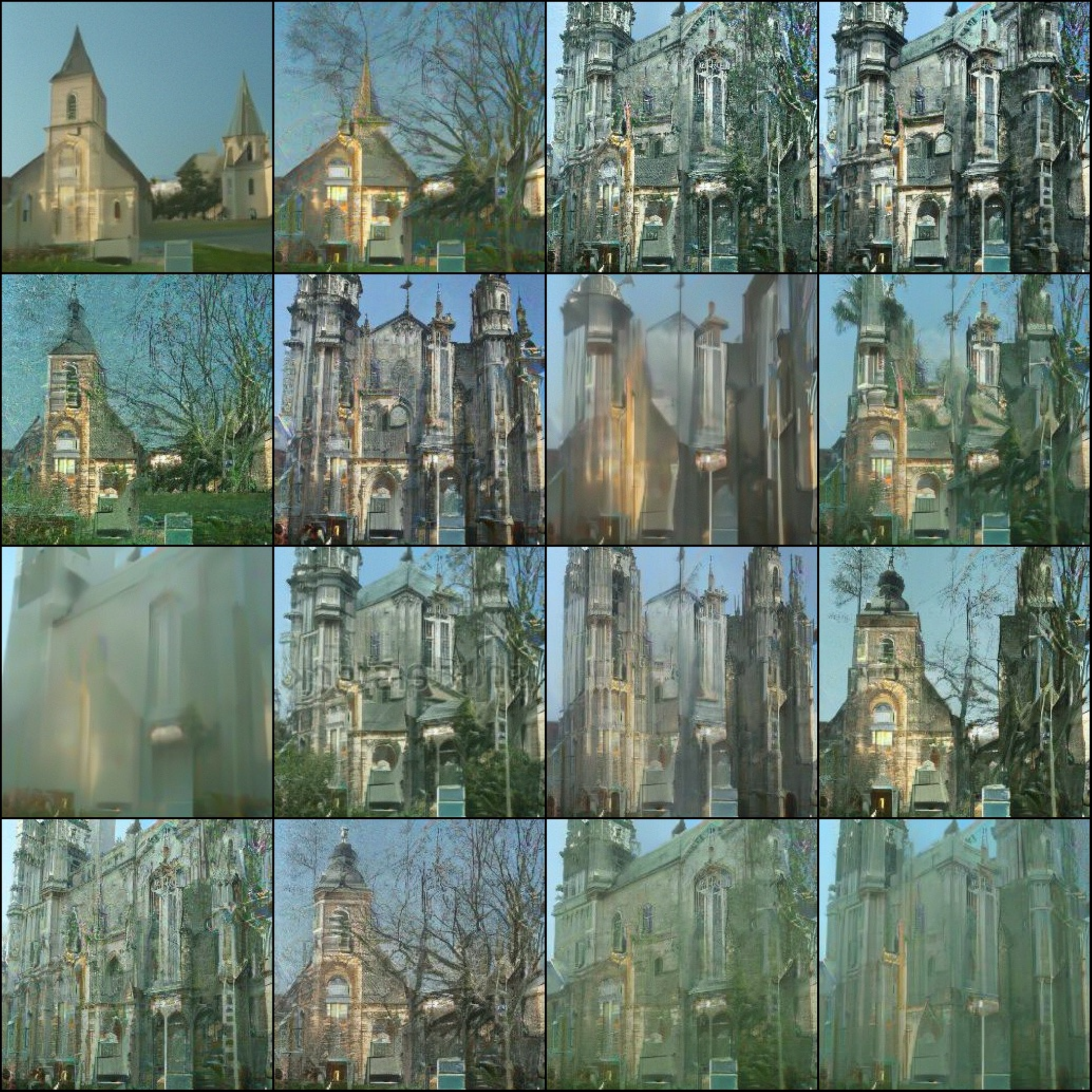}
        & \includegraphics[width=\linewidth]{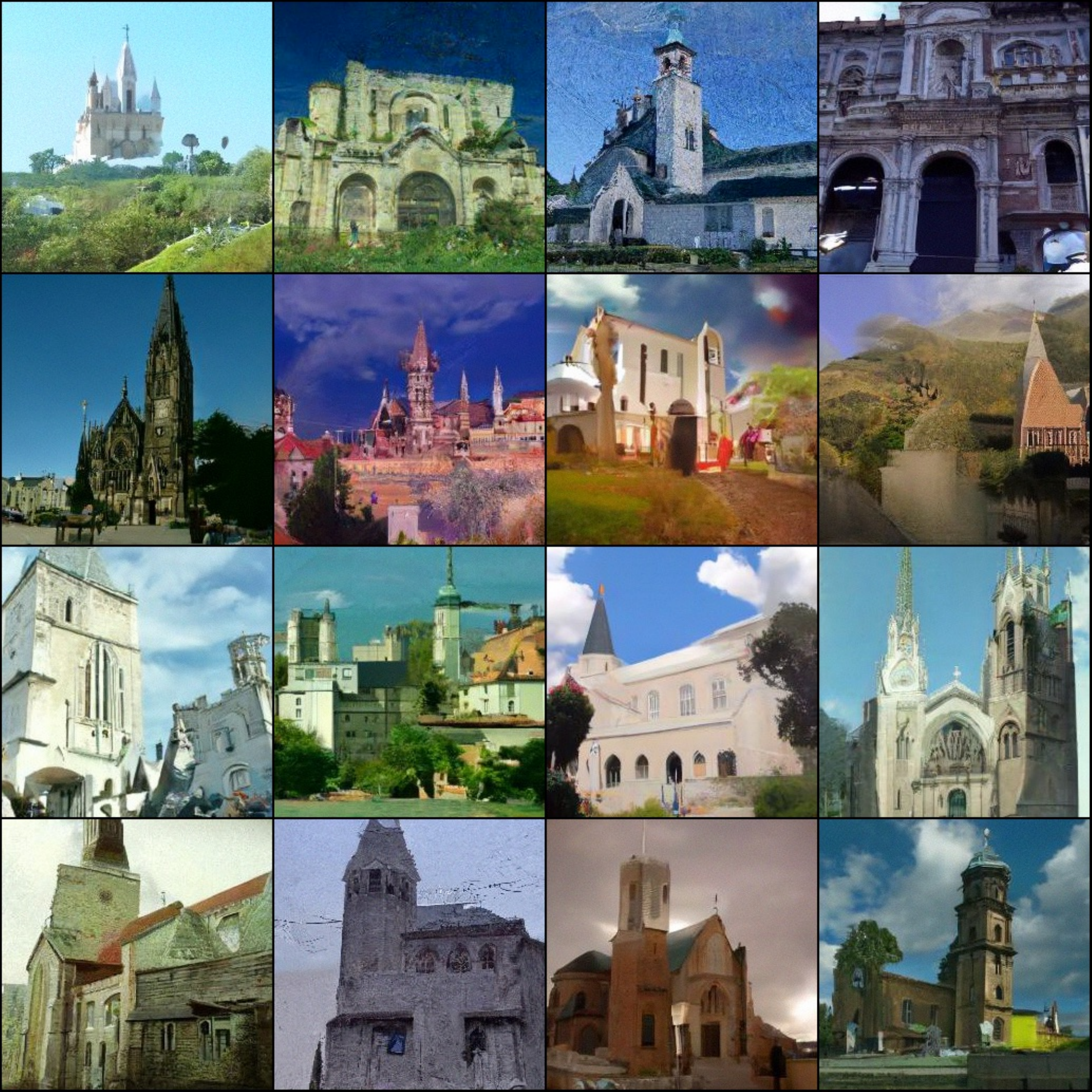}
    \end{tabular}

    \caption{Unconditional generation samples with the concentrated initialization setting EPS on CelebAHQ, LSUN Bedroom, and LSUN Church.}
    \label{fig:eps-uncond-generation-samples}
\end{figure*}

\subsection{Unconditional Generation}

To evaluate whether the proposed method can generate diverse high-fidelity samples under limited sampling budgets, we conduct experiments on CelebAHQ and LSUN at a resolution of $256 \times 256$.
In these experiments, we measure distributional fidelity using FID and MMD in Inception and DINO feature spaces, where lower values indicate better performance.
To further examine sample fidelity and diversity under limited sampling budgets, we adapt \textit{precision}, \textit{recall}, \textit{density}, and \textit{coverage} \cite{stein2023exposing} to samples generated \textit{within a single batch}.
\textit{Precision} is mainly associated with sample fidelity, while \textit{recall} and \textit{coverage} reflect distributional coverage and diversity.
\textit{Density} is interpreted jointly with coverage, since high density without sufficient coverage may indicate concentration around limited modes.
In addition, we compute \textit{diversity} as the average pairwise cosine distance between DINOv2 features \cite{oquab2024dinov} and \textit{Vendi score} \cite{friedman2023vendi} as a complementary diversity measure, where higher values indicate greater in-batch diversity.
The experiments are conducted across multiple batches with a batch size of 16 for all datasets.
We employ the pre-trained score-based variance-preserving diffusion model introduced in the work of \cite{Song2021}, making the proposed sampler \textit{training-free}.

We consider two different initialization settings for the samples within each batch at time $t=0$.
In the first setting, denoted by $\mathcal{N}(0,\rm{I})$, the initial samples are independently drawn from a standard Gaussian distribution to evaluate the overall fidelity and diversity of the generated samples.
As shown in Table~\ref{tab:gen-metrics-celebahq-lsun-combined}, KD outperforms the competing samplers on most evaluation metrics across all three datasets.
The simultaneous improvements in both sample quality and in-batch sample diversity suggest that the proposed KD enables a limited batch of particles to represent a broader range of the learned data distribution while retaining sample fidelity. 
The qualitative results in Figure~\ref{fig:init-uncond-generation-samples} further illustrate that KD produces high-quality samples with varied appearances and compositions.

In the second setting, denoted by EPS, we randomly select a single point and generate the initial samples from a Gaussian distribution centered at this point with an extremely small variance.
We then normalize the samples so that each sample marginally follows $\mathcal{N}(0,\rm{I})$ while the samples remain tightly concentrated within each batch.
This setting is designed to examine whether the sampling methods can generate diverse high-fidelity samples despite limited diversity at initialization.
The advantages of KD become more pronounced under the EPS initialization, where KD outperforms the competing samplers on nearly all evaluation metrics.
While the competing samplers exhibit substantial reductions in sample diversity compared to the standard initialization, KD largely maintains both sample quality and diversity.
This is due to the proposed kernel-based particle interactions, which allow particles to evolve along distinct denoising trajectories by leveraging even small differences among the initial values. 
The qualitative results in Figure~\ref{fig:eps-uncond-generation-samples} further support these observations, showing that KD produces substantially more diverse images than the other samplers.
The results on the extreme case suggest that the proposed KD can effectively approximate the target marginal distribution even when the initial particles are tightly concentrated within each batch.

\begin{figure*}[!tp]
    \centering
    \newcommand{\imgheight}{3.5cm}
    \newcommand{\contentheight}{8.0cm}
    \newcommand{\rowgap}{0.4em}
    \newcommand{\capgap}{0.15em}
    \begin{minipage}[t]{0.41\textwidth}
        \centering
        \subfloat[]{
            \begin{minipage}[c][\contentheight][c]{\linewidth}
                \centering
                \includegraphics[width=\linewidth,height=3.6cm,keepaspectratio]{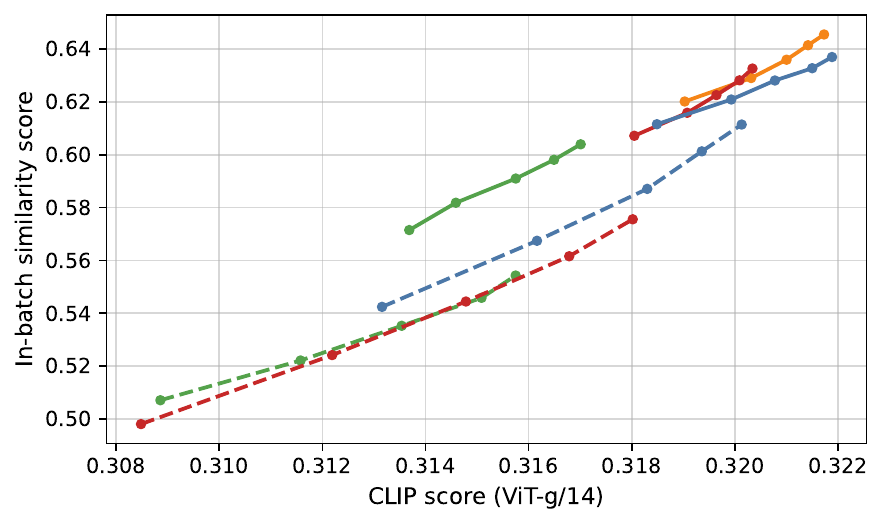}
                \vfill
                \includegraphics[width=\linewidth,height=3.6cm,keepaspectratio]{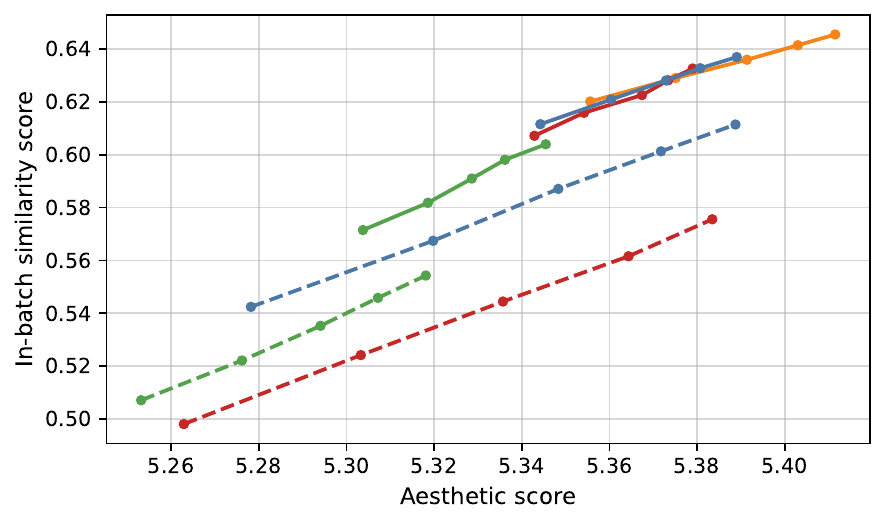}
                \includegraphics[width=\linewidth,height=0.8cm,keepaspectratio]{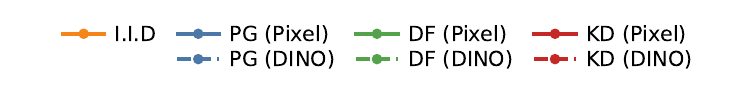}
            \end{minipage}}
    \end{minipage}%
    \hfill
    \begin{minipage}[t]{0.58\textwidth}
        \centering
        \subfloat[]{
            \begin{minipage}[c][\contentheight][c]{\linewidth}
                \centering
                \begin{minipage}[t]{0.325\linewidth}
                    \centering
                    \includegraphics[width=\linewidth,height=\imgheight,keepaspectratio]{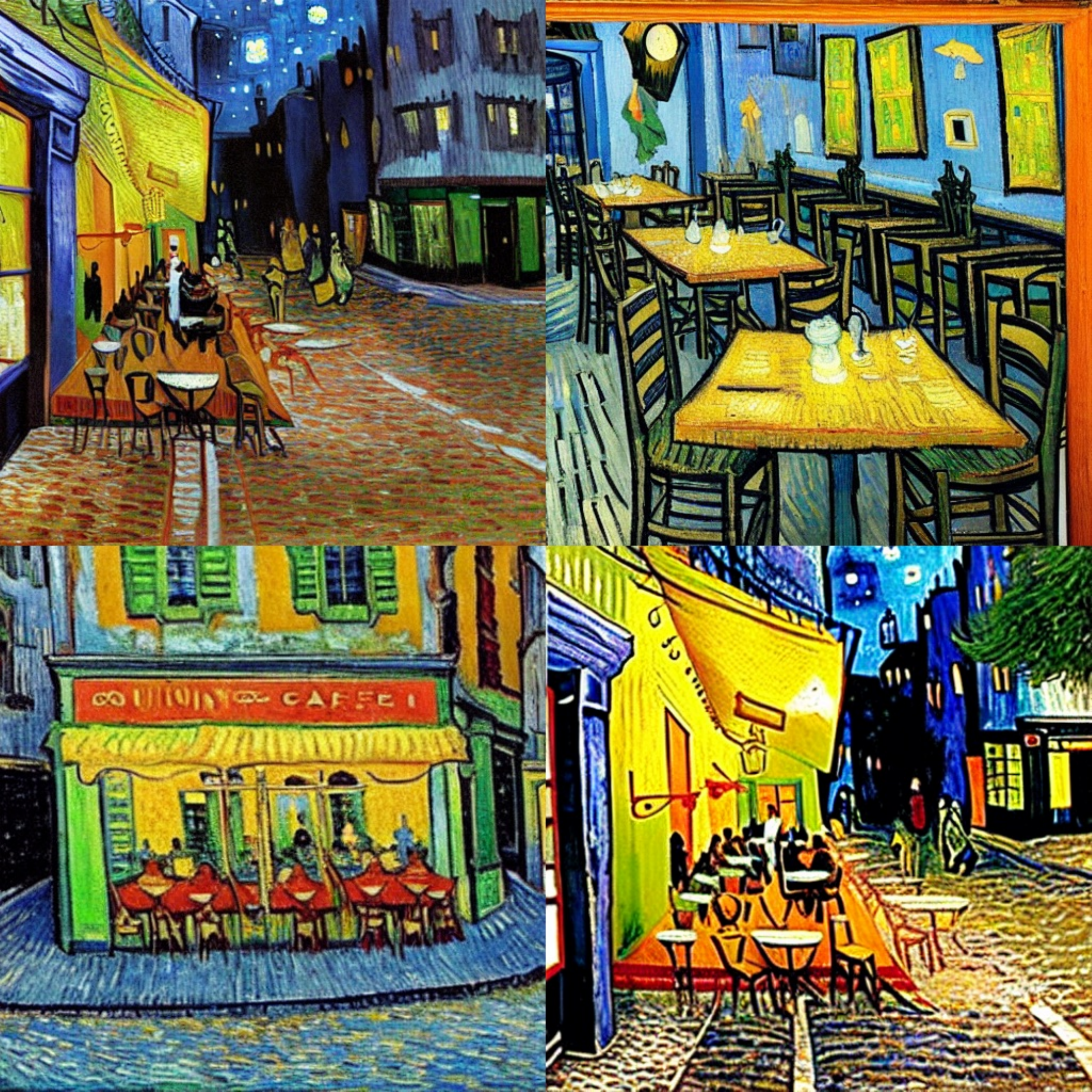}
                    \par\vspace{\capgap}
                    PG (Pixel)
                \end{minipage}%
                \hspace{0.001\linewidth}
                \begin{minipage}[t]{0.325\linewidth}
                    \centering
                    \includegraphics[width=\linewidth,height=\imgheight,keepaspectratio]{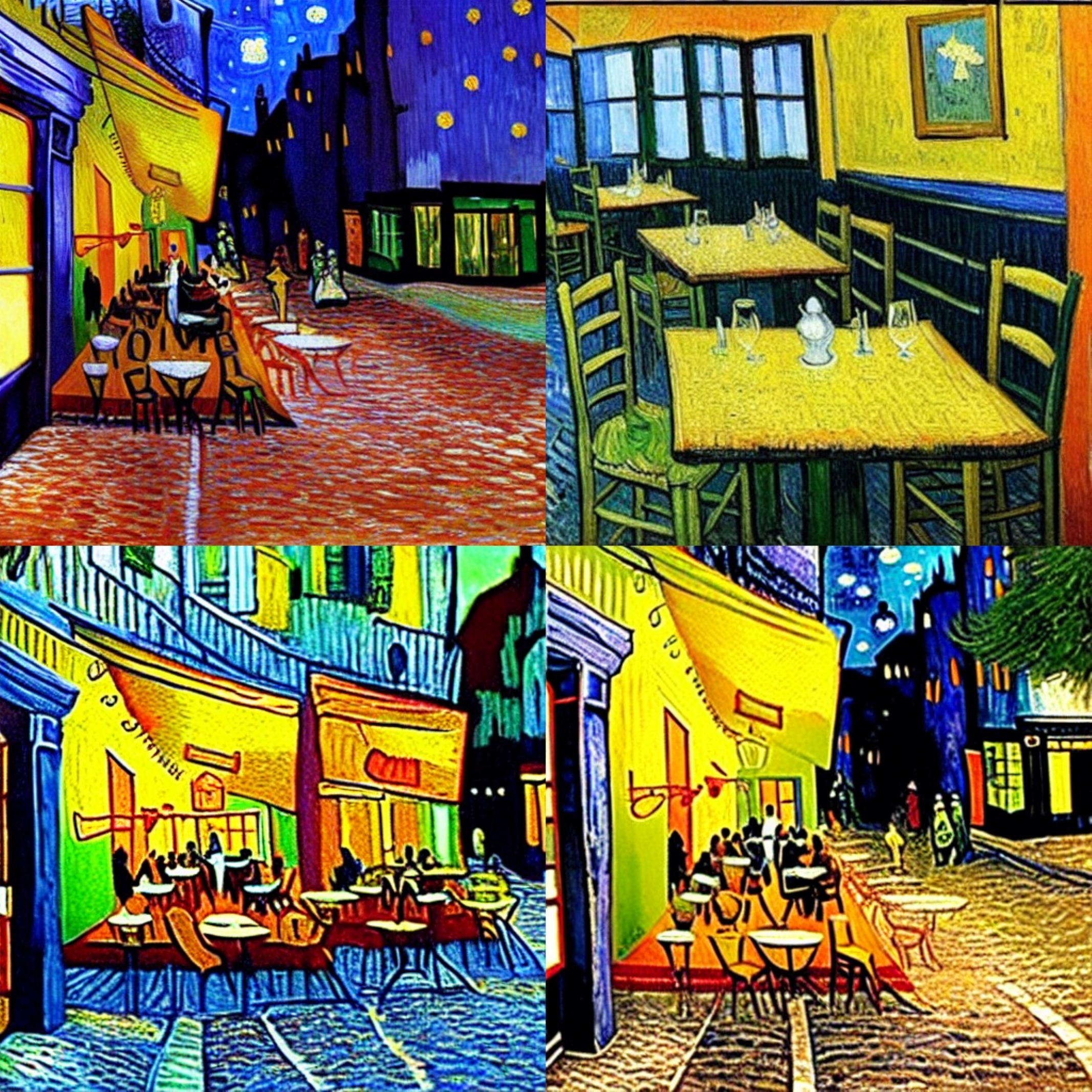}
                    \par\vspace{\capgap}
                    DF (Pixel)
                \end{minipage}%
                \hspace{0.001\linewidth}
                \begin{minipage}[t]{0.325\linewidth}
                    \centering
                    \includegraphics[width=\linewidth,height=\imgheight,keepaspectratio]{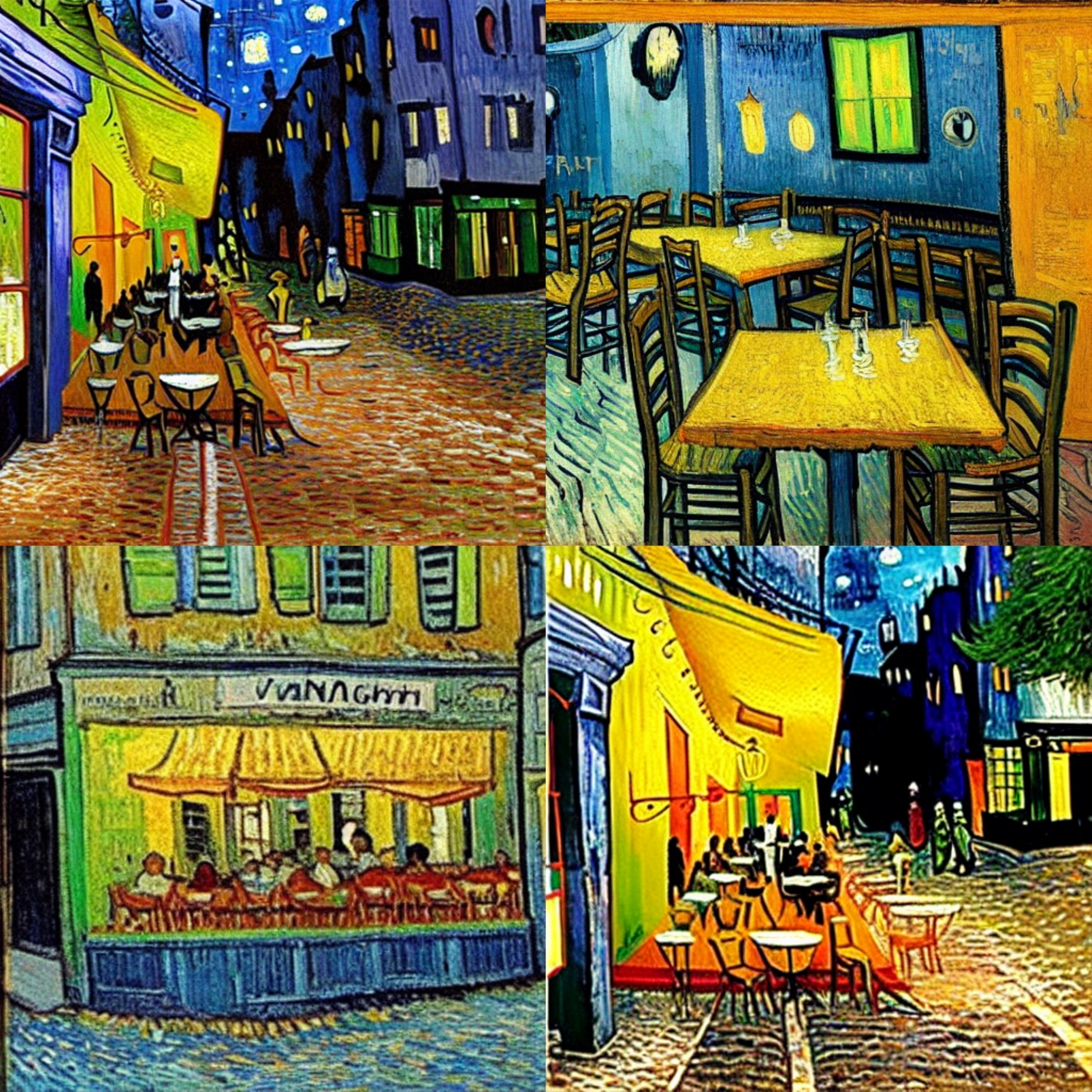}
                    \par\vspace{\capgap}
                    KD (Pixel)
                \end{minipage}
                \vfill
                \begin{minipage}[t]{0.325\linewidth}
                    \centering
                    \includegraphics[width=\linewidth,height=\imgheight,keepaspectratio]{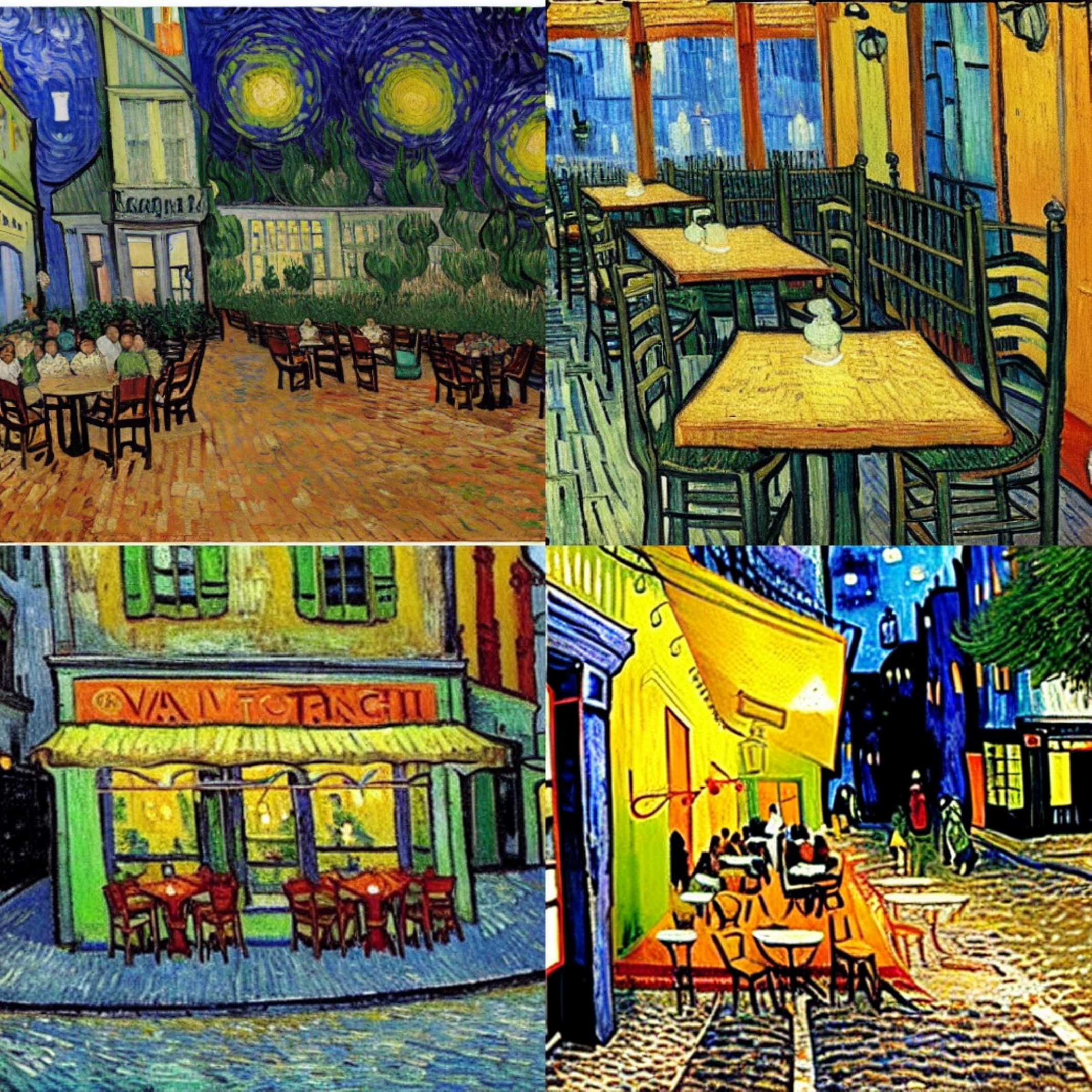}
                    \par\vspace{\capgap}
                    PG (DINO)
                \end{minipage}%
                \hspace{0.001\linewidth}
                \begin{minipage}[t]{0.325\linewidth}
                    \centering
                    \includegraphics[width=\linewidth,height=\imgheight,keepaspectratio]{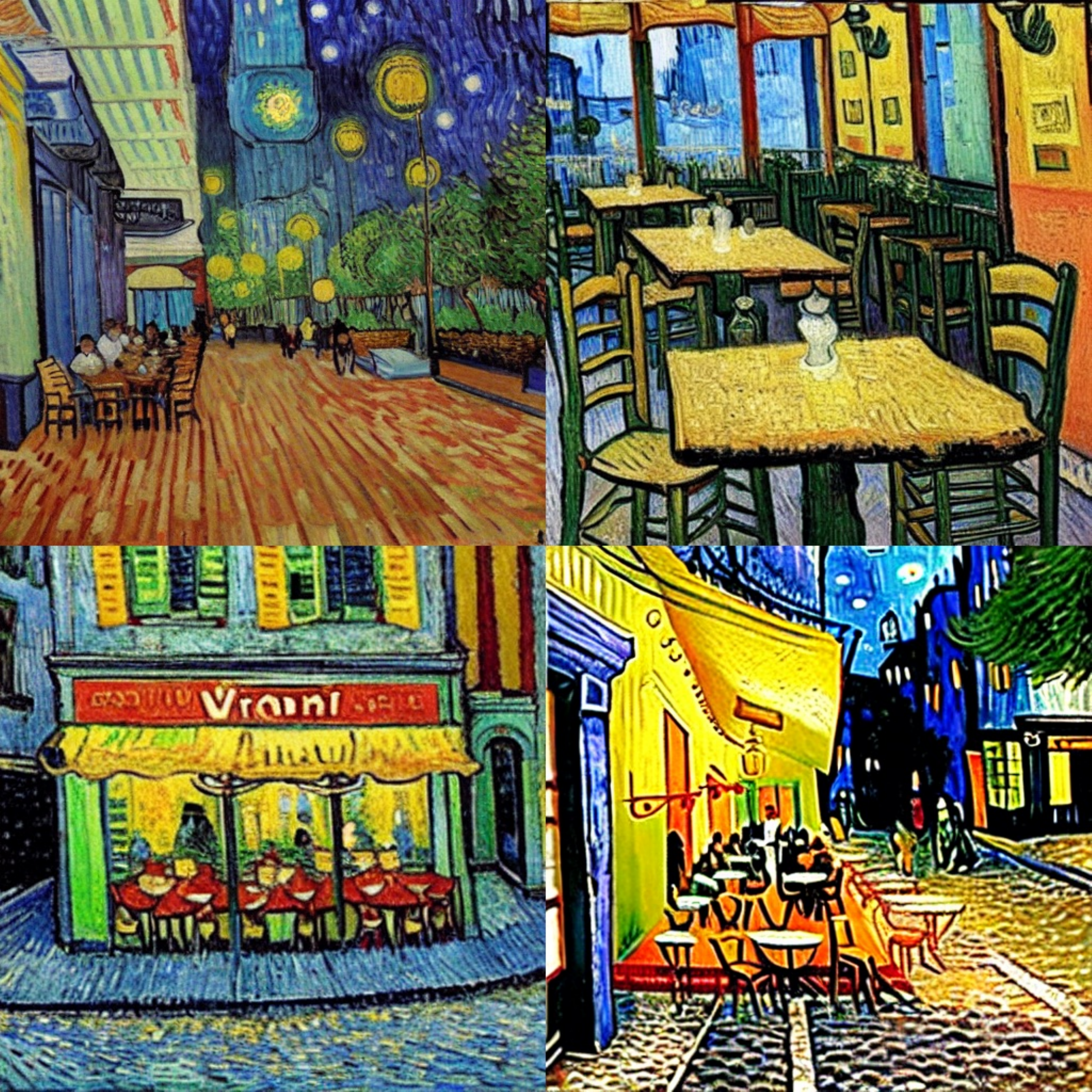}
                    \par\vspace{\capgap}
                    DF (DINO)
                \end{minipage}%
                \hspace{0.001\linewidth}
                \begin{minipage}[t]{0.325\linewidth}
                    \centering
                    \includegraphics[width=\linewidth,height=\imgheight,keepaspectratio]{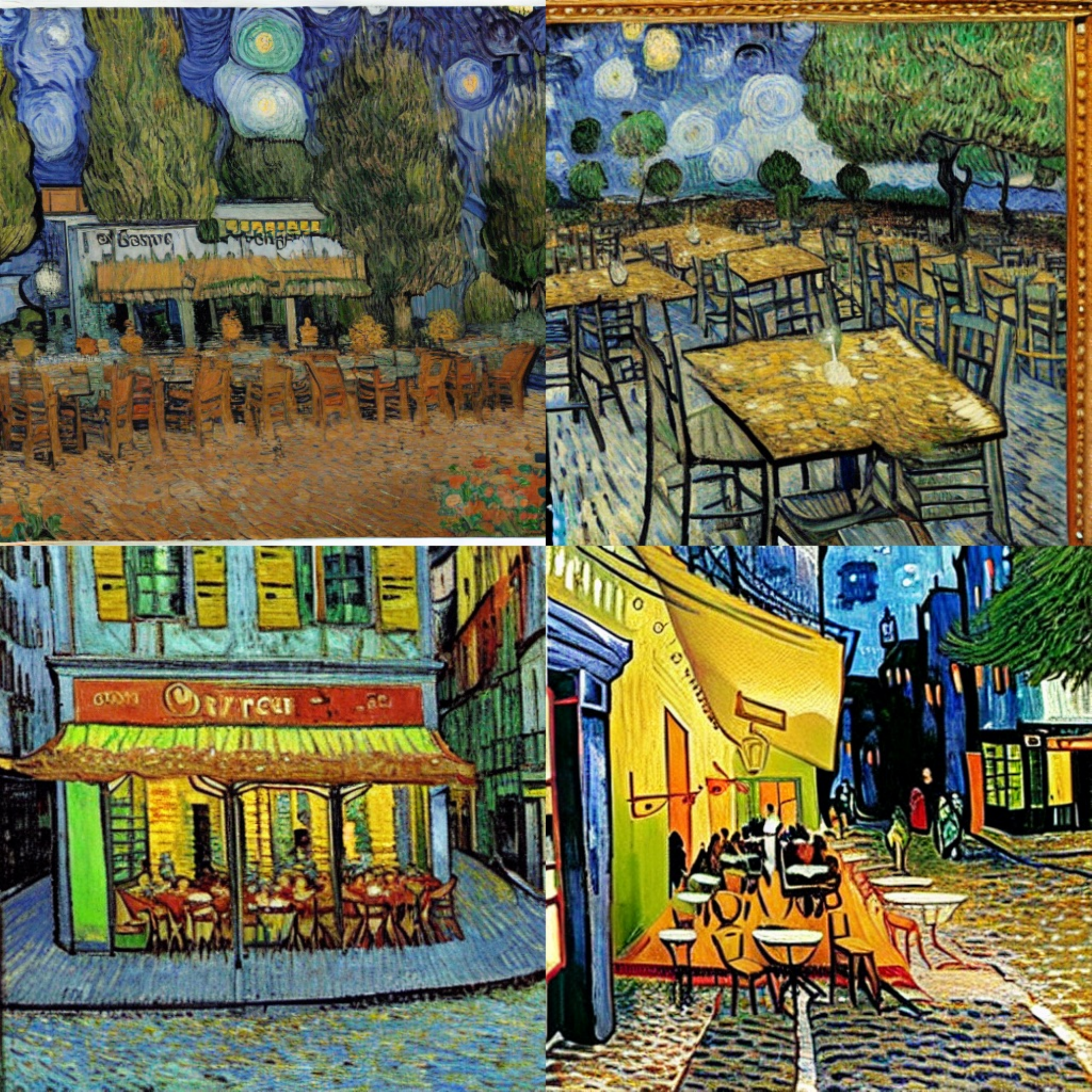}
                    \par\vspace{\capgap}
                    KD (DINO)
                \end{minipage}
            \end{minipage}
        }
    \end{minipage}
    \caption{T2I generation results with Stable Diffusion v1.5. (a) In-batch similarity versus CLIP and aesthetic scores, where the lower-right region indicates a more favorable trade-off. (b) Images generated within a single batch conditioned on the prompt ''VAN GOGH CAFE TERASSE copy.jpg''.}
    \label{fig:t2i-samples-gogh}
\end{figure*}

\subsection{Text-to-Image Conditional Generation}

To further evaluate sample diversity under conditional generation, we conduct text-to-image (T2I) generation experiments following previous works \cite{ICLR2024_612a7948} and \cite{morshed2025diverseflow}.
Specifically, we apply each sampling method to Stable Diffusion v1.5 \cite{rombach2022high}, a pre-trained text-to-image diffusion model, and generate multiple images conditioned on the same text prompt within a single mini-batch.
This setting allows us to examine whether the proposed kernel-dispersing mechanism can improve intra-prompt diversity while preserving consistency with the given textual condition under a fixed sampling budget.
In these experiments, we use text prompts from the MSCOCO \cite{lin2014microsoft} dataset.
For the particle-based sampling methods, we consider kernels defined in both pixel space and DINO feature space.

Figure~\ref{fig:t2i-samples-gogh} presents the quantitative and qualitative results of T2I generation.
We employ the \textit{CLIP score} \cite{hessel2021clipscore} and \textit{aesthetic score} \cite{laion2022aesthetic} to evaluate text-image alignment and aesthetic quality, respectively, along with the \textit{in-batch similarity score} \cite{ICLR2024_612a7948} to quantify intra-prompt diversity.
We evaluate each sampling method with classifier-free guidance scales ranging from 6 to 10.
As the guidance scale increases, the curves generally progress from the lower-left to the upper-right, reflecting a trade-off between conditional generation quality and intra-prompt diversity.
The quantitative results show that DINO-based particle interactions generally lead to greater intra-prompt diversity than their pixel-based counterparts.
In particular, KD with the DINO-based kernel provides a favorable trade-off between intra-prompt diversity and text-image alignment, with a more pronounced advantage in terms of aesthetic quality at comparable levels of diversity.
The ablation studies in Appendix B further highlight the importance of balancing the effects of kernel smoothing and particle repulsion to achieve diverse high-quality samples. 
These results suggest that the proposed particle interactions can improve intra-prompt diversity while retaining conditional generation quality under limited sampling budgets.
The qualitative comparison further supports these findings, showing that KD produces diverse images with variations in scene composition and viewpoint while remaining consistent with the given textual condition.
Appendix B also provides extensive qualitative comparisons between KD and the competing samplers across a wide range of text prompts.

\section{Conclusion}\label{sec:conclusion}

This paper proposes a novel diffusion sampling method, termed kernel dispersing diffusion sampling, which integrates particle-based density approximation into diffusion sampling. 
Building on the stochastic differential equation formulation of standard diffusion models, we derive a kernelized version that incorporates particle interactions. 
We theoretically characterize the reverse-diffusion marginal evolution as a time-dependent Wasserstein gradient flow and derive a finite-particle estimator of the resulting RKHS-restricted population vector field.
Experiments demonstrate that the resulting interacting-particle sampler achieves improved mode coverage and sample-efficient diversity under limited sampling budgets.
In synthetic experiments, the proposed method effectively captures multiple modes while keeping the generated samples close to the corresponding target modes.
Real-world settings, including the unconditional and T2I generations, demonstrate that the proposed method generates high-fidelity and diverse samples with improved sample efficiency.
With the theoretical grounding and empirical validation, we expect that the proposed approach can contribute to sample-efficient generative modeling under limited sampling budgets.

\bibliographystyle{IEEEtran}
\bibliography{reference}

\end{document}